\documentclass{article}
\PassOptionsToPackage{table}{xcolor}
\usepackage{iclr2027_conference,times}

\usepackage{amsmath,amsfonts,bm}

\def\eqref#1{equation~\ref{#1}}

\def\1{\bm{1}}

\DeclareMathAlphabet{\mathsfit}{\encodingdefault}{\sfdefault}{m}{sl}
\SetMathAlphabet{\mathsfit}{bold}{\encodingdefault}{\sfdefault}{bx}{n}

\usepackage{hyperref}
\usepackage{fontawesome5}
\newcommand{\emaillink}[1]{{\hypersetup{pdfborder={0 0 0}}\href{mailto:#1}{\faEnvelope[regular]}}}
\usepackage{url}
\usepackage{subcaption}
\usepackage{soul}
\usepackage{booktabs}
\usepackage{multirow}
\usepackage{amsmath}
\usepackage{enumitem}
\usepackage{pifont}
\usepackage{xcolor}
\usepackage{graphicx}
\usepackage{array}
\usepackage{wrapfig}
\usepackage{float}
\usepackage{caption}
\usepackage[most]{tcolorbox}
\newtcolorbox{promptbox}[1]{enhanced, breakable, colback=gray!2, colframe=gray!45, colbacktitle=gray!12, coltitle=black, fonttitle=\small\bfseries, title={#1}, boxrule=0.5pt, arc=2pt, left=6pt, right=6pt, top=4pt, bottom=4pt, before skip=6pt, after skip=6pt, fontupper=\ttfamily\footnotesize\raggedright}
\graphicspath{{Resources/}}

\definecolor{mygray}{gray}{0.92}
\definecolor{anpocolor}{HTML}{BC80BD}
\definecolor{ourscolor}{HTML}{E4CCE5}
\newcommand{\proposed}{\textsc{ANPO}}  
\iclrfinalcopy

\title{Easy to Call, Hard to Use Effectively:\\ Learning How and When to Use Visual Tools in Small MLLM Agents}

\author{
Jiwan Kim$^{1}$\,\emaillink{kim.jiwan@kaist.ac.kr} \quad
Kibum Kim$^{1}$\,\emaillink{rlqja1107@kaist.ac.kr} \quad
Byung-Kwan Lee$^{2}$\,\emaillink{byungkwanl@nvidia.com} \quad
Chanyoung Park$^{1}$\thanks{Corresponding author.}\hspace{0.45em}\emaillink{cy.park@kaist.ac.kr} \\
$^{1}$KAIST \quad $^{2}$NVIDIA
}

\begin{document}

\maketitle

\begin{abstract}
Multimodal large language models (MLLMs) trained with reinforcement learning with verifiable rewards on tool-using trajectories (Tool-RLVR) have become agents that call visual tools such as zooming and Python code.
Small MLLM agents are in growing demand for on-device applications, but turning small MLLMs into such agents remains difficult, as they struggle to use tools effectively.
They fail to turn tool results into correct answers and keep calling tools even when the question does not need them, revealing limitations in \emph{how} and \emph{when} to use tools.
We show that these two limitations hinder Tool-RLVR from training small MLLMs into effective agents, for two reasons.
First, Tool-RLVR penalizes a proper tool-call decision whenever a later stage of the trajectory fails, so small MLLM agents decide not to use tools.
Second, it ignores whether the tool was necessary for the question, so the call rate moves as a whole rather than following necessity.
To address them, we propose \textbf{A}gentic \textbf{N}ecessity-Aware \textbf{P}olicy \textbf{O}ptimization (\proposed{}), which rewards the decision, execution, and answer stages separately and judges the tool-call decision by the necessity of the tool for each question rather than by the outcome of each trajectory.
Extensive experiments on fifteen benchmarks show that \proposed{} achieves the highest accuracy among Tool-RLVR methods while calling tools mainly where they are necessary.%

\end{abstract}

\begin{figure*}[h]
\vspace{-2ex}
  \centering
  \includegraphics[width=0.83\linewidth]{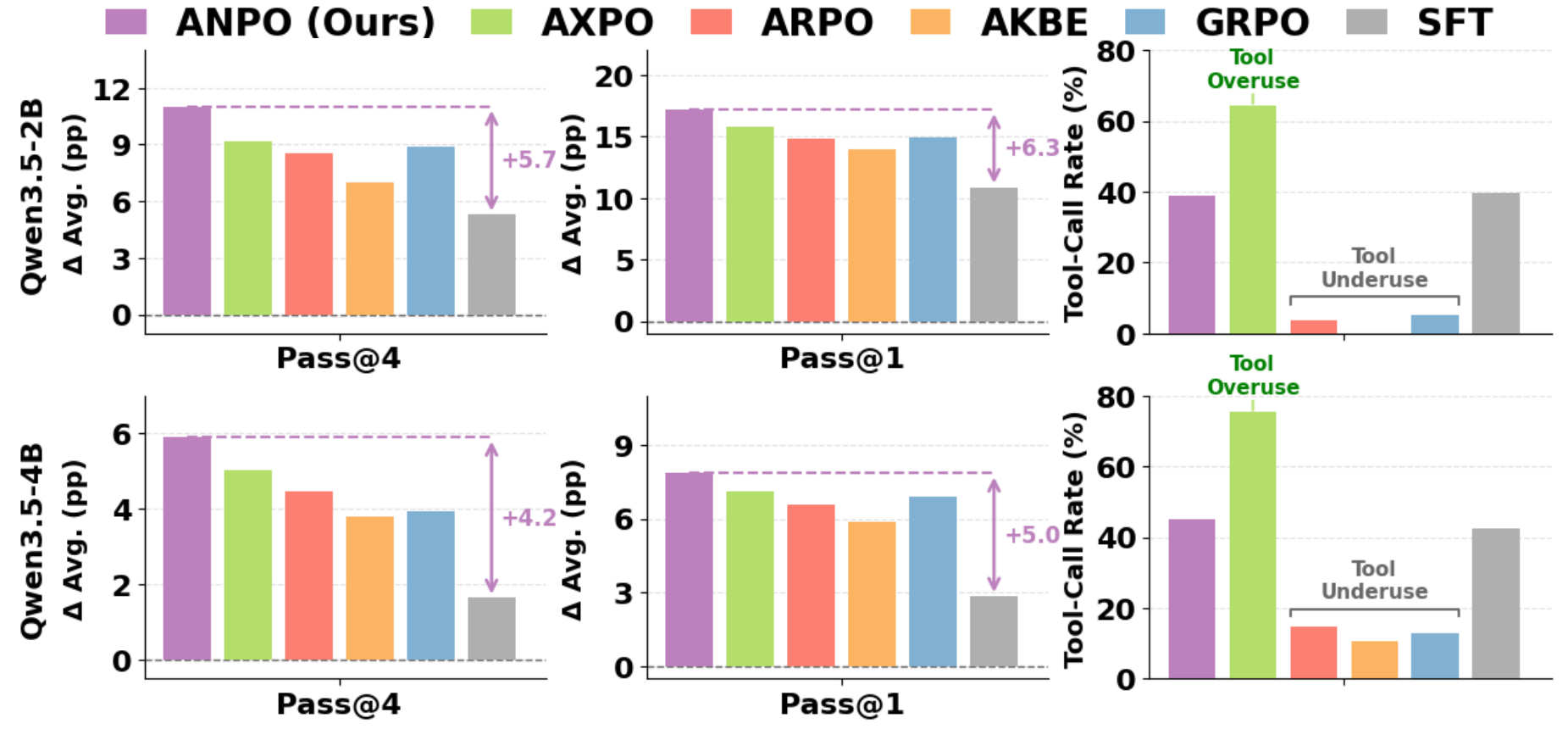}
\vspace{-1.5ex}
  \caption{\small
  (Left \& Middle) Average Pass@4 and Pass@1 gains over the Base model. (Right) Average tool-call rate for Qwen3.5-2B (top) and Qwen3.5-4B (bottom) under each Tool-RLVR method.
  \proposed{} (Ours) achieves the best performance while avoiding both tool underuse and tool overuse.
  }
\vspace{-3ex}
  \label{fig:abstract_teaser}
\end{figure*}

\vspace{-1ex}
\section{Introduction} \label{sec:intro}
\vspace{-1ex}
Multimodal large language models (MLLMs) extend large language models (LLMs) to visual inputs, enabling visual recognition such as identifying objects~\citep{LLaVA,QwenVL,InternVL3_5,Qwen3_VL}.
Reinforcement learning with verifiable rewards (RLVR) has further extended them to complex visual reasoning and fine-grained perception, such as locating small details in an image~\citep{Visual_RFT,R1_VL}.
Tool-RLVR turns MLLMs into agents that can call tools, such as zooming into an image region or executing Python code~\citep{DeepEyes,PixelReasoner,Minio3}.

At the same time, the demand for small MLLM agents has been steadily growing, as on-device applications such as robotics~\citep{TinyVLA} and personal assistants~\citep{EgoLife} need agents that can run under limited compute and memory.
However, turning small MLLMs into such agents remains difficult, as they inherently struggle to use tools effectively~\citep{FromIllusion, VisualToolIllusion, AXPO}.
Effective tool use entails judging when a tool is needed beyond the model's own visual perception, and knowing how to execute it appropriately to reach the correct answer.

\begin{wrapfigure}{r}{0.33\linewidth}
\vspace{-3ex}
\centering
\includegraphics[width=\linewidth]{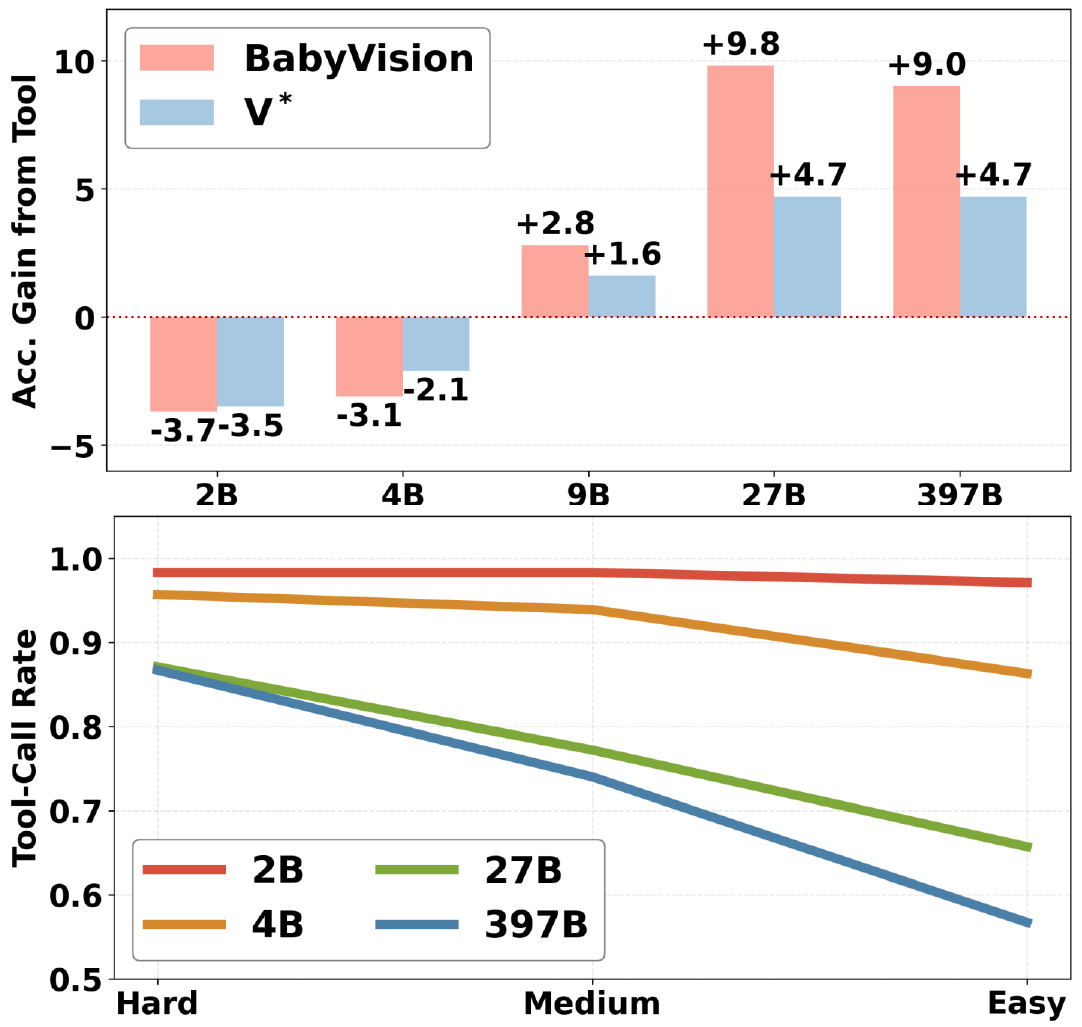}
\vspace{-4ex}
\caption{\small
(Top) Accuracy gain from tool access and (Bottom) tool-call rate under controlled visual difficulty on HR-Bench~\citep{HR_Bench}, across Qwen3.5~\citep{Qwen3_5} model sizes.}
\label{fig:teaser}
\vspace{-4ex}
\end{wrapfigure}

In Figure~\ref{fig:teaser}(top), we examine \emph{how} effectively small MLLMs utilize visual tools.
We compare the accuracy of MLLMs with and without tool access on fine-grained perception questions, where visual tools help find the answer.\footnote{\scriptsize In both experiments, MLLMs can call Zoom-In and Python. The construction of the difficulty levels is detailed in Appendix~\ref{sec:app_teaser}.\label{fn:teaser}}
Whereas larger MLLMs gain from tool access, small MLLMs perform worse with tools than without them.
Small MLLMs thus fail to turn the tool result into a correct answer, even where the tool is expected to help.
  
We next examine whether small MLLMs can tell \emph{when} a visual tool is needed.
On HR-Bench~\citep{HR_Bench}, we create three levels of visual difficulty by resizing the target region while keeping the question and answer fixed.
We ensure that even small MLLMs answer most questions correctly at the easy level without a tool.
As shown in Figure~\ref{fig:teaser}(bottom), larger MLLMs call the tool less as the questions become easier, whereas small MLLMs keep a high tool-call rate at all three levels.
Together, these observations reveal two limitations of small MLLMs: \textbf{\emph{how} to utilize visual tools effectively and \emph{when} to use them.}\textsuperscript{\ref{fn:teaser}}

We hypothesize that these two limitations also hinder Tool-RLVR from teaching small MLLMs to use tools effectively.
Small MLLMs produce (1) many tool-using trajectories that end in a wrong answer, which we call \emph{failed} trajectories, and (2) many tool calls on questions where the tool is not necessary.
In Section~\ref{sec:analysis_overview}, we show that existing Tool-RLVR trained on such trajectories does not remedy these limitations and identify two root causes behind it.
First, Tool-RLVR does not distinguish which step is responsible for a failed trajectory: deciding whether to call the tool, executing the call, or answering from the returned result.
Thus, a proper tool-call decision can be penalized for a failure that occurs later, leading small MLLM agents to decide not to use tools, known as \emph{tool collapse}~\citep{AXPO,DiversityOverFrequency}.
We refer to this mismatch as \emph{\textbf{misaligned reward assignment}}.
Second, Tool-RLVR teaches the model to call tools without considering whether the tool was necessary for the question, which we term \emph{\textbf{necessity-agnostic tool learning}}.
As a result, the call rate moves up or down as a whole rather than following necessity.

\begin{wrapfigure}{r}{0.45\linewidth}
\vspace{-4ex}
\centering
\includegraphics[width=\linewidth]{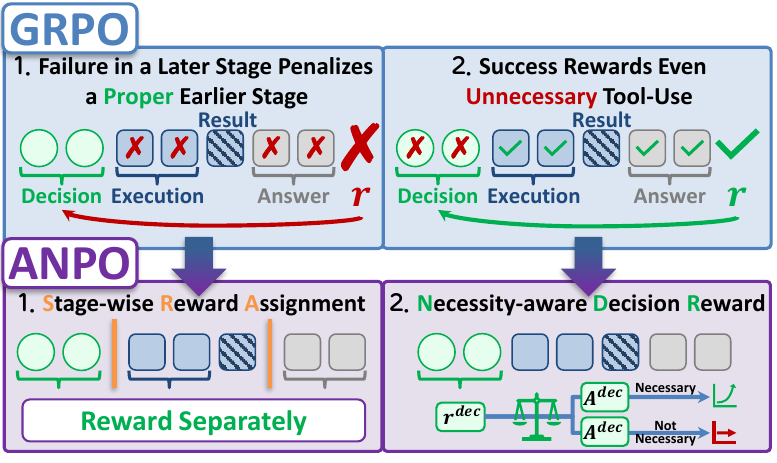}
\vspace{-3.5ex}
\caption{\small Comparison of GRPO and \proposed{}, which consists of two components.}
\label{fig:concept}
\vspace{-2.5ex}
\end{wrapfigure}
Based on this analysis, we propose \textbf{A}gentic \textbf{N}ecessity-Aware \textbf{P}olicy \textbf{O}ptimization (\proposed{}), which enables small MLLM agents to learn \emph{how} and \emph{when} to use visual tools through two components, as illustrated in Figure~\ref{fig:concept}.
\textbf{Stage-wise Reward Assignment (SRA)} separates a tool-using trajectory into three \emph{stages}---decision, execution, and answer---and assigns each stage a separate learning signal, so that a failure in a later stage has less influence on the decision.
\textbf{Necessity-Aware Decision Reward (NDR)} strengthens the decision to call on questions where the tool is necessary.
Since necessity depends on the model's current ability, which changes during training, NDR estimates it on the fly by comparing how well the model solves the same question with and without the tool.

Through extensive experiments, we show that \proposed{} achieves the highest accuracy across various tasks while calling tools selectively, as shown in Figure~\ref{fig:abstract_teaser}.
Further analyses show that \proposed{} learns both \emph{when} and \emph{how} to use tools: it adjusts its tool calls to the difficulty and necessity of each question, relies on the tool where direct reasoning falls short, and makes fewer redundant tool calls.

Our contributions are as follows.
\textbf{1)} We show that small MLLMs have two limitations, in \emph{how} and \emph{when} to use visual tools, and identify two root causes that keep existing Tool-RLVR from remedying them.
\textbf{2)} We propose \proposed{}, which rewards each stage of tool use separately and strengthens the decision to call where the tool is necessary.
\textbf{3)} \proposed{} achieves the highest accuracy across various tasks while calling tools mainly where they are necessary.

\vspace{-1.2ex}
\section{Preliminary}
\label{sec:preliminary}
\vspace{-1.2ex}

\noindent\textbf{RLVR with GRPO.}
RLVR trains a model on questions whose final answer can be verified and uses its correctness as the reward.
For each question $q$, the model produces $G$ trajectories $\{o_1,\dots,o_G\}$, each containing the reasoning and the final answer.
Each trajectory receives a reward $r_i\in\{0,1\}$, and GRPO~\citep{GRPO_DeepSeekMath} normalizes the rewards within the group to obtain the advantage $A_i=(r_i-\bar r)/\operatorname{std}(\{r_j\}_{j=1}^{G})$ with the group mean baseline $\bar r$, which serves as the learning signal.
This advantage $A_i$ is assigned to every token that the model generated in $o_i$.%

\smallskip\noindent\textbf{Tool-RLVR for MLLM agents.}
Tool-RLVR trains an MLLM agent that can call tools such as zooming or Python code.
Since the agent decides whether to call a tool, a group mixes trajectories that call a tool and trajectories that answer without a tool~\citep{AXPO, AKBE}.
Every trajectory receives the same advantage as in GRPO~\citep{ReTool}.
Each trajectory that calls a tool has three stages: the \emph{decision} to call a tool, the \emph{execution} that writes the call, and the \emph{answer} that reaches the final answer from the tool result.
ARPO~\citep{ARPO} branches additional trajectories after a tool call when the token entropy rises, and AXPO~\citep{AXPO} resamples continuations from the tool call in groups where every tool-using trajectory fails, and rewards the tool call by whether a continuation succeeds.

\vspace{-1.2ex}
\section{Why Is Tool Use Difficult to Learn for Small MLLM Agents?}
\label{sec:analysis_overview}
\vspace{-1.2ex}
In this section, we show that existing Tool-RLVR does not remedy the limitations in \emph{how} and \emph{when} to use visual tools identified in Section~\ref{sec:intro}, and identify two root causes in the learning signal of the tool-call decision.
Section~\ref{sec:analysis_segments} shows that \emph{\textbf{misaligned reward assignment}} penalizes a proper tool-call decision for a failure in a later stage.
In Section~\ref{sec:analysis_selectivity}, we find that under \emph{\textbf{necessity-agnostic tool learning}}, the call rate moves up or down as a whole rather than following necessity.
All experiments in this section use Qwen3.5-2B. Experiment details are given in Appendix~\ref{sec:app_sec3_details}.

\vspace{-0.7ex}
\subsection{Why Do Small MLLM Agents Stop Using Tools during Tool-RLVR?}
\label{sec:analysis_segments}
\vspace{-0.7ex}

\begin{wrapfigure}{r}{0.33\textwidth}
\vspace{-3ex}
\centering
\includegraphics[width=\linewidth]{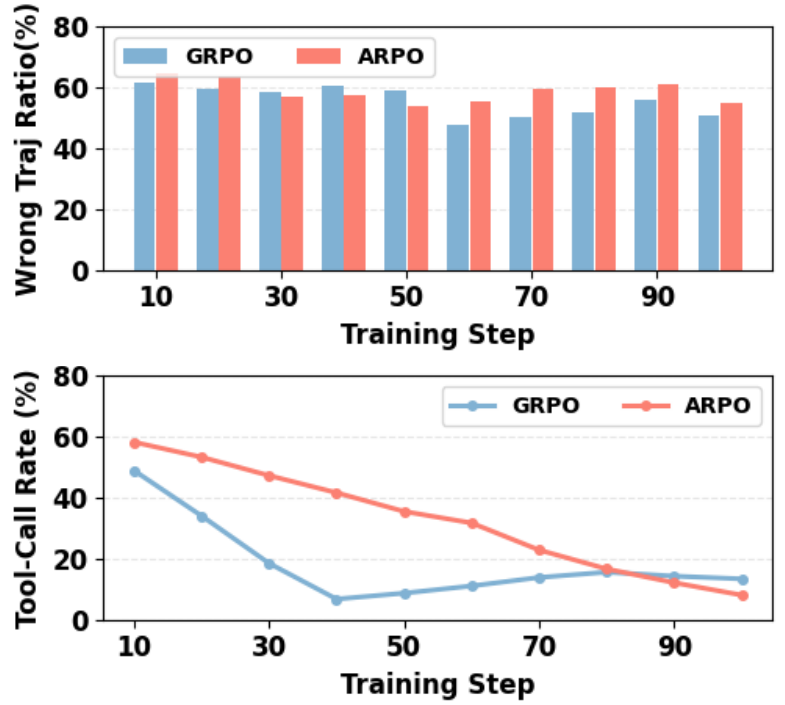}
\vspace{-4ex}
\caption{\small (Top) Ratio of trajectories receiving negative learning signals. (Bottom) Tool-call rate during Tool-RLVR training.}
\label{fig:analysis_collapse}
\vspace{-4.5ex}
\end{wrapfigure}
We first show that small MLLM agents stop using tools during Tool-RLVR training, and then analyze which stage of the tool-using trajectories causes this.
We find that most tool-call decisions in failed trajectories are proper, yet they are penalized for failures in later stages, and this \emph{\textbf{misaligned reward assignment}} drives \emph{tool collapse}.

\textbf{Tool Collapse under Tool-RLVR.}
Figure~\ref{fig:analysis_collapse} tracks the fraction of tool-using trajectories that receive a negative learning signal and the tool-call rate during Tool-RLVR training on questions where visual tools are expected to help.
Even on these questions, most tool-using trajectories receive a negative learning signal, and the tool-call rate decreases as training proceeds.
This suggests that training suppresses tool calls rather than improving how small MLLM agents use tools, which is the \emph{tool collapse} reported in prior work~\citep{AXPO, DiversityOverFrequency}.

\par\WFclear   
\begin{wrapfigure}{r}{0.33\textwidth}
\vspace{-3ex}
\centering
\includegraphics[width=\linewidth]{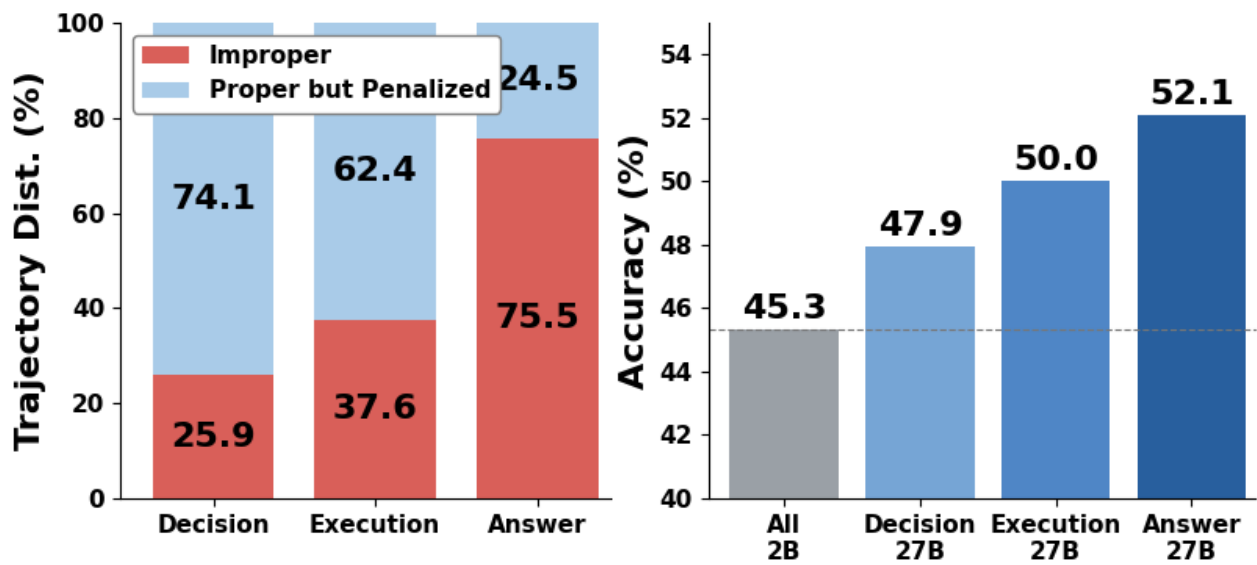}
\vspace{-4ex}
\caption{\small (Left) Ratio of failed trajectories judged proper by an LLM. (Right) Accuracy after replacing each stage with a larger model.}
\label{fig:analysis_segments}
\vspace{-2ex}
\end{wrapfigure}
\textbf{A Failed Answer Does Not Imply a Failed Decision.}
In Figure~\ref{fig:analysis_segments}(left), an LLM judge assesses whether each stage of the failed tool-using trajectories is proper on its own.
A decision is proper if the tool call brings in answer-relevant evidence that is hard to see in the image.
An execution is proper if the call is well-formed and returns a result, and an answer stage is proper if its conclusion follows from the tool results.
Most decisions and executions in failed trajectories are actually proper, and improper stages concentrate in the answer stage, yet the reward of the whole trajectory penalizes the decision and execution as well.
In Figure~\ref{fig:analysis_segments}(right), we rewrite one stage of these trajectories with Qwen3.5-27B, while the 2B model writes the rest with the same prompt and tools.
The accuracy gain from each stage follows how often the judge finds it improper, which also confirms this.

\begin{wrapfigure}{r}{0.42\textwidth}
\vspace{-3ex}
\centering
\includegraphics[width=\linewidth]{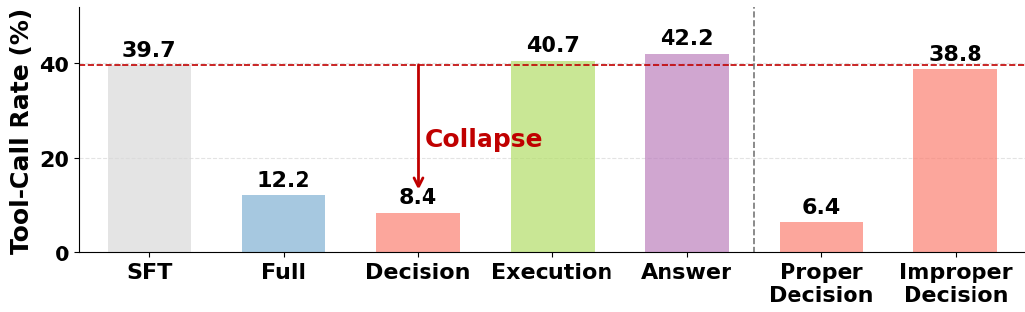}
\vspace{-4ex}
\caption{\small Tool-call rate after controlled training that penalizes the whole trajectory, one stage, or only proper or improper decisions.}
\label{fig:analysis_segment_probe}
\vspace{-2ex}
\end{wrapfigure}

\textbf{Penalizing Proper Decisions Suppresses Tool Use.}
To examine which stage's penalty drives \emph{tool collapse}, we fix the failed trajectories of GRPO and train the model while penalizing only one stage at a time in Figure~\ref{fig:analysis_segment_probe}.
Penalizing the decision alone reduces tool use even more than penalizing the whole trajectory, whereas penalizing the execution or the answer stage leaves it unchanged.
We then penalize only the decisions that the judge of Figure~\ref{fig:analysis_segments}(left) finds proper, or only those it finds improper.
Penalizing only the proper decisions collapses tool use, while penalizing only the improper ones barely changes it.
\emph{Tool collapse} therefore comes not from penalizing the decision itself but from \emph{\textbf{misaligned reward assignment}}, which penalizes a proper decision for a later failure.

\noindent\fcolorbox{black!25}{gray!6}{%
\parbox{\dimexpr\linewidth-2\fboxsep-2\fboxrule\relax}{
\small\textbf{Takeaway.} 
\emph{Tool collapse} comes from \emph{\textbf{misaligned reward assignment}}, which penalizes proper tool-call decisions for later failures, so the learning signal of the decision has to be separated from failures in later stages.
}}
\par\smallskip

\vspace{-1.4ex}
\subsection{Does Tool-RLVR Teach When to Call Tools?}
\label{sec:analysis_selectivity}
\vspace{-0.7ex}
We next show that small MLLM agents do not learn \emph{when} to call tools during Tool-RLVR training, and then investigate the learning signal that the tool-call decision receives.
We find that calls on questions where the tool is not necessary dominate this signal, so the decision follows the outcome of those calls regardless of whether the tool was necessary.
Under this \emph{\textbf{necessity-agnostic tool learning}}, the tool-call rate moves up or down as a whole rather than following necessity.

\begin{wrapfigure}{r}{0.42\textwidth}
\vspace{-2ex}
\centering
\includegraphics[width=\linewidth]{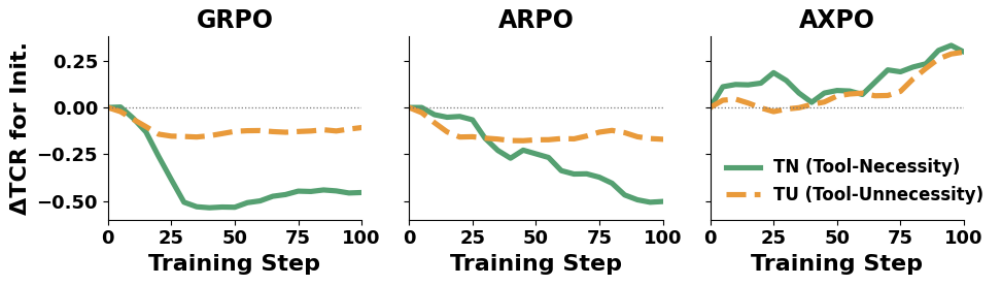}
\vspace{-4ex}
\caption{\small Change in tool-call rate on TN and TU questions during training.}
\label{fig:analysis_tcr_delta}
\vspace{-3ex}
\end{wrapfigure}

\textbf{Tool-Call Rate Moves Together.}
We divide the questions into Tool-Necessary (TN) questions from datasets built to train visual tool use and Tool-Unnecessary (TU) questions from datasets built to train reasoning such as logic or math, and track the tool-call rate of each group in Figure~\ref{fig:analysis_tcr_delta}.
GRPO and ARPO reduce tool use on both groups, whereas AXPO increases it on both, so none of the methods teaches when to call tools.
\\
\ul{Discussion.} Since necessity also depends on the ability of the model, this split by dataset source gives only a coarse proxy for necessity, which we revisit in Section~\ref{sec:m_decision}.

\par\WFclear   
\begin{wrapfigure}{r}{0.38\textwidth}
\vspace{-3.5ex}
\centering
\includegraphics[width=\linewidth]{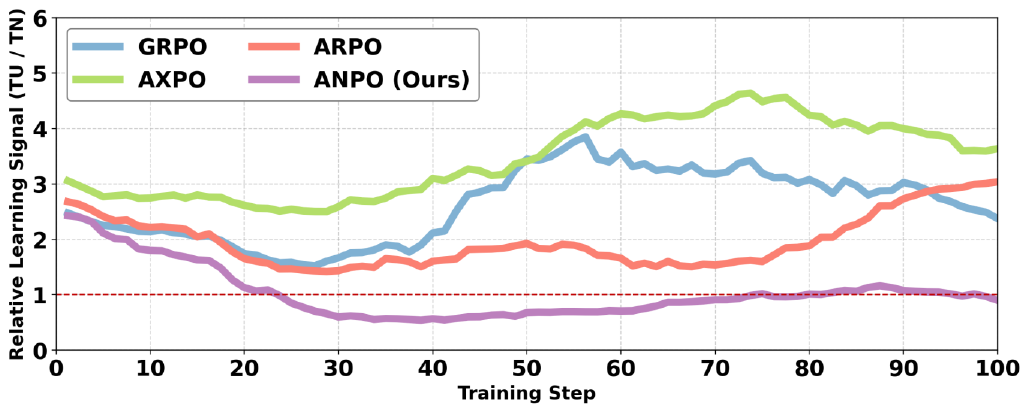}
\vspace{-4ex}
\caption{\small Ratio of the decision learning signal from TU questions to that from TN questions.}
\label{fig:analysis_signal_mass}
\vspace{-3ex}
\end{wrapfigure}
\textbf{TU Questions Dominate the Decision Signal.}
Figure~\ref{fig:analysis_signal_mass} compares how much the tool-using trajectories of each group contribute to the learning signal of the tool-call decision.
The TU signal is consistently larger than the TN signal.
Since the update of the decision grows with the size of its learning signal, the tool-call decision of small MLLM agents is shaped mainly by calls on TU questions, where the tool is not necessary.

\par\WFclear   
\begin{wrapfigure}{r}{0.40\textwidth}
\vspace{-3ex}
\centering
\includegraphics[width=\linewidth]{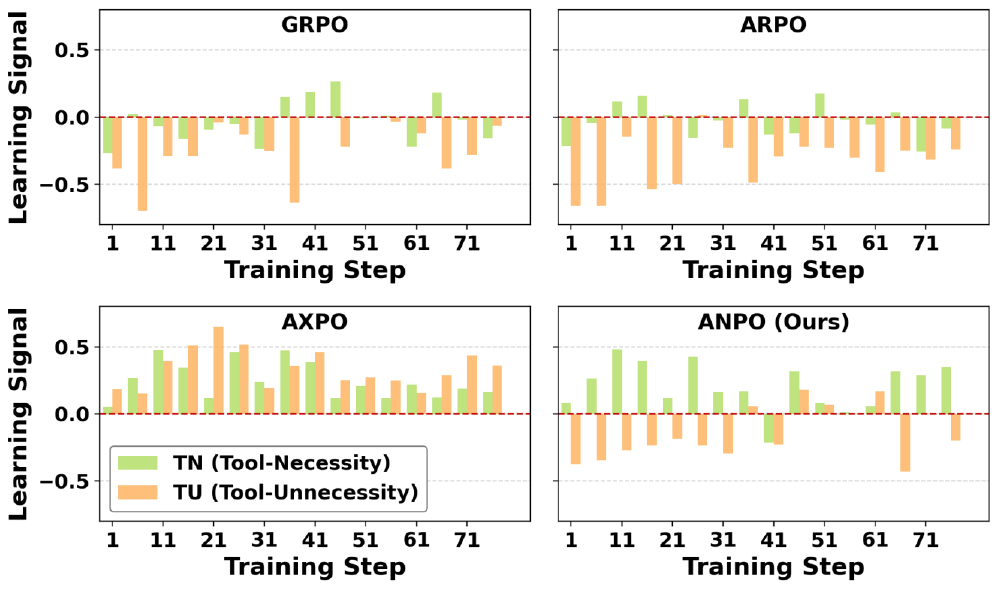}
\vspace{-3.5ex}
\caption{\small Learning signal for the tool decision from TN (green) and TU (orange) questions during training.}
\label{fig:analysis_signal_direction}
\vspace{-3ex}
\end{wrapfigure}
\textbf{The Dominant Signal Pushes Tool Use in One Direction.}
We next examine the sign of this dominant signal in Figure~\ref{fig:analysis_signal_direction}.
Under GRPO and ARPO, the TU signal is negative and larger than the TN signal, which pushes the model away from tools.
Under AXPO, both signals are positive, since it rewards the tool call whenever a resampled continuation succeeds.
These signs match the call rates in Figure~\ref{fig:analysis_tcr_delta}, where GRPO and ARPO fall into \emph{tool collapse} and AXPO overuses tools.
Although the methods differ in direction, all of them train the tool-call decision regardless of whether the tool was necessary, so the dominant TU signal moves tool use in one direction.

\par\WFclear\smallskip
\noindent\fcolorbox{black!25}{gray!6}{%
\parbox{\dimexpr\linewidth-2\fboxsep-2\fboxrule\relax}{%
\small\textbf{Takeaway.} 
The one-directional call rate comes from \emph{\textbf{necessity-agnostic tool learning}}, which trains the decision by the outcome alone, so the decision signal has to reflect whether the tool is necessary for each question.
}}
\par\smallskip

\section{\proposed{}: Agentic Necessity-Aware Policy Optimization}
\label{sec:method}
\vspace{-1.3ex}

\begin{wrapfigure}{r}{0.55\linewidth}
\vspace{-2.5ex}
\centering
\includegraphics[width=\linewidth]{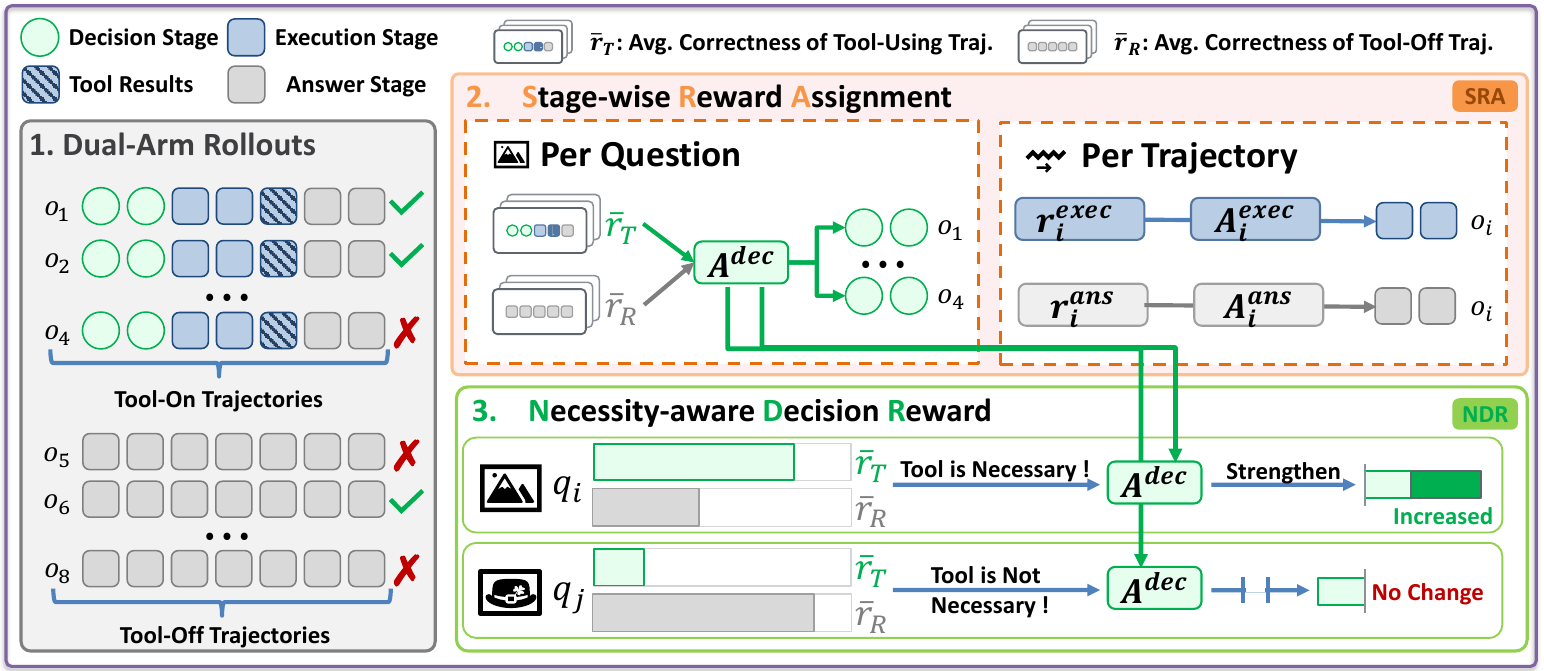}
\vspace{-4ex}
\caption{\small  Overview of \proposed{}. From dual-arm rollouts, SRA assigns each stage its own advantage, and NDR strengthens the decision where the tool is necessary.}
\label{fig:method}
\vspace{-2.5ex}
\end{wrapfigure}

Section~\ref{sec:analysis_overview} identifies two requirements for the learning signal of the tool decision.
It should be separated from failures after the call (Section~\ref{sec:analysis_segments}), and it should reflect whether the tool helps on the current question rather than merely whether a tool-using trajectory succeeds (Section~\ref{sec:analysis_selectivity}).
We propose \proposed{}, which addresses these requirements through two components.
\textbf{Stage-wise Reward Assignment (SRA)} addresses \emph{\textbf{misaligned reward assignment}} by assigning a reward to each stage, so that a later failure in a trajectory does not directly penalize its own decision.
\textbf{Necessity-Aware Decision Reward (NDR)} addresses \emph{\textbf{necessity-agnostic tool learning}} by strengthening the decision advantage on questions where the tool is necessary.
The overview of \proposed{} is shown in Figure~\ref{fig:method}.

\smallskip\noindent\textbf{Dual-Arm Rollouts.} 
For each question, we generate two arms of trajectories: $N_T$ \emph{tool-on trajectories} with the tools available and $N_R$ \emph{tool-off trajectories} with the tools removed.
We use the two arms to estimate how necessary the tool is for each question.
To this end, we compute $\bar{r}_T$, the average correctness, only over the tool-on trajectories that actually call a tool, not over the whole tool-on arm, and $\bar{r}_R$ over all tool-off trajectories.
Tool-on trajectories without a tool call are thus used in neither $\bar{r}_T$ nor $\bar{r}_R$.

\vspace{-0.7ex}
\subsection{Stage-wise Reward Assignment (SRA)}
\vspace{-0.7ex}
\label{sec:m_segment}
\smallskip\textbf{Stages of a Trajectory.}
To reduce the effect of later failures on the tool-call decision, we divide each tool-using trajectory into the three stages defined in Section~\ref{sec:preliminary}: decision, execution, and answer.
For each tool call, the tokens from the start of the trajectory or the previous tool result up to \textit{\textless tool\_call\textgreater} form the decision stage, and the call arguments form the execution stage.
The tokens after the final tool result, which produce the final answer, form the answer stage.
Thus, a trajectory has as many decision and execution stages as tool calls, followed by one answer stage.
Tool-on trajectories without a tool call and tool-off trajectories consist of a single answer stage and are updated only by their answer advantage.

\smallskip\noindent\textbf{Reward and Advantage of Each Stage.}
SRA gives each stage its own learning signal instead of assigning the trajectory reward to every token.
\textit{\ul{Decision.}}
Motivated by Section~\ref{sec:analysis_segments}, we reward the decision of each question as a whole, not each trajectory separately, giving every tool-using trajectory of the question the same decision reward $r^{\mathrm{dec}}_i=\bar r_T$, which we call \emph{broadcast}.
As this reward is identical within a question, the average reward equals each individual reward, so we use $\bar r_R$ as the baseline instead,
\begin{equation}
A^{\mathrm{dec}}_i=\frac{r^{\mathrm{dec}}_i-\bar r_R}{\operatorname{std}(\{r^{\mathrm{dec}}_j-\bar r_R\}_{j\in B})},
\label{eq:rdec_base}
\end{equation}
where $B$ is the set of tool-using trajectories in the batch.
\textit{\ul{Answer.}}
The answer stage receives the GRPO advantage $A_i^{\mathrm{ans}}$ of $r_i$ within each arm, so the two arms are compared through the decision.
\textit{\ul{Execution.}}
The execution stage receives $A_i^{\mathrm{exec}}$, the average of $A_i^{\mathrm{ans}}$ and the advantage of an execution reward $r_i^{\mathrm{exec}}$, which is 1 when the call runs without error.
Averaging with $A_i^{\mathrm{ans}}$ keeps a call that runs but does not help the answer, such as Python code with only comments, from being rewarded.

\begin{wraptable}{r}{0.36\textwidth}
\centering
\vspace{-12pt}
\caption{\small Proper decisions left unpenalized in failed trajectories.}
\vspace{-2ex}
\label{tab:dec_reference}
\setlength{\tabcolsep}{4pt}
\renewcommand{\arraystretch}{0.9}
\resizebox{\linewidth}{!}{
\begin{tabular}{l|c}
\toprule
Reward $-$ baseline & Not penalized (\%) $\uparrow$ \\ \midrule
$r_i-\bar r$ (GRPO) & \phantom{0}0.0 \\
$r_i-\bar r_T$ & 22.4 \\
$r_i-\bar r_R$ & 27.9 \\
\rowcolor{ourscolor}$\bar r_T-\bar r_R$ & 42.2 \\
\bottomrule
\end{tabular}}
\vspace{-10pt}
\end{wraptable}
\smallskip\noindent\textbf{Why Broadcast the Decision Reward.}
Section~\ref{sec:analysis_segments} shows that penalizing proper decisions contributes to \emph{tool collapse}.
One simple alternative is to keep the per-trajectory reward $r_i$ and only change its baseline.
However, $r_i$ still reflects failures in later stages, so a proper decision in a failed trajectory can remain penalized.
Table~\ref{tab:dec_reference} reports, among proper decisions in failed trajectories, the fraction that receives a non-negative decision advantage under different reward and baseline choices.
Among the tested choices, broadcasting $\bar r_T$ leaves the most proper decisions unpenalized.
The average accuracy $\bar r$ of both arms could also serve as its baseline and gives the same sign, but we use $\bar r_R$ because $\bar r_T-\bar r_R$ directly compares the tool-on arm with the tool-off arm.

\subsection{Necessity-Aware Decision Reward (NDR)}
\label{sec:m_decision}
\vspace{-0.7ex}
Section~\ref{sec:analysis_selectivity} shows that, in existing Tool-RLVR, the decision signal is dominated by one sign and moves tool use in one direction rather than teaching when to call.
SRA makes this signal question-specific: $\bar r_T-\bar r_R$ is positive when tool-using trajectories are more accurate than tool-off trajectories and negative otherwise.
Following prior work~\citep{Metis, AdaTooler-V}, we call a question \emph{necessary} when $\bar r_T>\bar r_R$.
However, Appendix~\ref{sec:app_credit_sra} shows that the negative signal still outweighs the positive one under SRA, so NDR strengthens the positive decision signal, which requires deciding where and how much to strengthen it.

\begin{wraptable}{r}{0.32\textwidth}
\centering
\vspace{-12pt}
\caption{\small Questions unsolved without the tool that are solved later.}
\vspace{-2ex}
\label{tab:necessity_shift}
\setlength{\tabcolsep}{4pt}
\renewcommand{\arraystretch}{0.9}
\resizebox{\linewidth}{!}{
\begin{tabular}{l|cc|c}
\toprule
 & Unsolved & Solved & Ratio \\ \midrule
GRPO & 1,068 & 349 & .33 \\
ARPO & 1,028 & 364 & .35 \\
AXPO & 639 & 247 & .39 \\
\bottomrule
\end{tabular}
}
\vspace{-10pt}
\end{wraptable}
\smallskip\noindent\textbf{Where to Strengthen.}
A naive choice is to use fixed labels such as the TN/TU source labels of Section~\ref{sec:analysis_selectivity}.
However, these labels give only coarse proxies for necessity, and the necessity of the tool changes as the model improves during training.
Table~\ref{tab:necessity_shift} shows that many questions unsolved without the tool at first are solved without it later in training.\footnote{\scriptsize In Table~\ref{tab:necessity_shift}, the no-tool accuracy of a question is the accuracy of its trajectories that do not call the tool, and we keep questions with at least four such trajectories at both appearances. A question is unsolved when this accuracy is at most one quarter at its first appearance, and solved when it is at least one half at its second appearance, about one epoch later.}
We therefore estimate tool necessity for the current model from the two arms and strengthen the decision on necessary questions, where $\bar r_T>\bar r_R$.
These are exactly the questions on which SRA turns the decision advantage positive, so NDR only strengthens a signal that SRA makes positive.

\smallskip\noindent\textbf{How Much to Strengthen.}
Necessary questions also differ in how much they need the tool.
Here, we measure it with $\bar r_R$ of each question, not of each trajectory or of the whole batch.
A high $\bar r_R$ means that the model already solves the question without the tool, whereas a low $\bar r_R$ leaves more room for the tool to help.
We therefore set the strength of each question $q$ to $\alpha_q=1-\bar r_R$.
NDR adds this strength to the decision reward $\bar r_T$ of SRA only on necessary questions,
\begin{equation}
r^{\mathrm{dec}}_i=\bar r_T+\alpha_q\,\mathbf{1}\!\left[\bar r_T>\bar r_R\right],
\label{eq:rdec_gate}
\end{equation}
where the indicator applies the strength only to necessary questions, and the decision advantage is computed as in Eq.~\ref{eq:rdec_base}.
Other choices of the strength, such as a constant strength, are compared in Section~\ref{sec:exp_ablation}.

\smallskip\noindent\textbf{How SRA and NDR Work Together.}
SRA reduces the effect of later failures on the decision reward and decides its sign by comparing the two arms.
NDR then strengthens the positive side according to how much the current model needs the tool.
Together, they give a decision signal that differs by question, so tool use does not move in one direction.

\vspace{-0.7ex}
\subsection{Training Procedure}
\label{sec:m_objective}
\vspace{-0.7ex}
We use a two-phase training procedure, SFT followed by Tool-RLVR, following the baselines~\citep{AXPO}.
For SFT, a larger teacher model generates tool-using trajectories with our tool schemas, and we fine-tune the base model on them with next-token prediction.
We then apply Tool-RLVR from the SFT checkpoint, using questions that the SFT model still cannot solve together with additional hard questions.
We retain the GRPO objective and assign each token the advantage of its corresponding stage,
\begin{equation}
\hat A_{i,t}=A^{\mathrm{dec}}_i\,\mathbf{1}[t\in\mathrm{dec}_i]+A^{\mathrm{exec}}_i\,\mathbf{1}[t\in\mathrm{exec}_i]+A^{\mathrm{ans}}_i\,\mathbf{1}[t\in\mathrm{ans}_i],
\label{eq:token_adv}
\end{equation}
where $\mathrm{dec}_i$, $\mathrm{exec}_i$, and $\mathrm{ans}_i$ denote the three stages of each trajectory $o_i$.

\vspace{-1ex}
\section{Experiments}
\label{sec:experiments}
\vspace{-1ex}
\subsection{Experimental Settings}
\label{sec:exp_settings}
\noindent\textbf{Models, Tools, and Baselines.}
We use Qwen3.5-2B and 4B~\citep{Qwen3_5} with four tools: Python, Zoom-In, object segmentation~\citep{SAM3}, and depth estimation~\citep{DA3}.
We compare \proposed{} with GRPO~\citep{GRPO_DeepSeekMath}, ARPO~\citep{ARPO}, AKBE~\citep{AKBE}, and AXPO~\citep{AXPO}, all starting from the same SFT model with the same data, tools, and prompts.
Qwen3.5-9B and 27B are reported for comparison.
During Tool-RLVR, every method samples eight rollouts per question and some baselines generate more, whereas \proposed{} splits the eight into $N_T=N_R=4$ trajectories.
Further details are given in Appendix~\ref{sec:app_training}.

\noindent\textbf{Evaluation.}
To assess both diverse abilities and tool selectivity, we evaluate all methods on fifteen benchmarks in three groups, \textbf{\textit{Recognition}}, \textbf{\textit{Reasoning}}, and \textbf{\textit{Perception}}, which differ in how much a visual tool is expected to help.
We report Pass@1, the accuracy averaged over four rollouts, and the tool-call rate (TCR), the fraction of trajectories that call at least one tool.
Pass@4, which counts a question as solved if any of the four rollouts is correct, is reported in Appendix~\ref{sec:app_pass4}.

\providecolor{deltateal}{HTML}{0B7A75}\providecolor{newred}{HTML}{C0392B}
\providecommand{\dpos}[1]{\textit{\textcolor{deltateal}{$+#1$}}}
\providecommand{\dneg}[1]{\textit{\textcolor{newred}{$-#1$}}}
\providecommand{\dposavg}[1]{\textit{\textbf{\textcolor{deltateal}{$+#1$}}}}
\providecommand{\dnegavg}[1]{\textit{\textbf{\textcolor{newred}{$-#1$}}}}
\renewcommand{\arraystretch}{0.9}
\begin{table*}[t!]
\caption{\small Comparison of \proposed{} with Tool-RLVR methods on 15 benchmarks (Pass@1, \%). The best and second-best results within each size are marked in bold and underlined.}
\label{tab:main_results}
\vspace{-1ex}
\centering
\small
\setlength{\tabcolsep}{2.5pt}
\resizebox{\textwidth}{!}{
\begin{tabular}{l ccccc cccccc cccccc c >{\columncolor{mygray}}c}
\toprule
\multicolumn{1}{c}{} &
\multicolumn{5}{c}{\textbf{Recognition}} &
\multicolumn{6}{c}{\textbf{Reasoning}} &
\multicolumn{7}{c}{\textbf{Perception}} &
\multicolumn{1}{c}{\multirow{2}{*}[-3pt]{\textbf{Avg.}}} \\
\cmidrule(lr){2-6} \cmidrule(lr){7-12} \cmidrule(lr){13-19}
\textbf{Method} &
\shortstack{Doc\\VQA} & \shortstack{Chart\\QA} & \shortstack{Text\\VQA} & GQA & \textbf{Avg.} &
\shortstack{Math\\Verse} & \shortstack{Math\\Vista} & \shortstack{Math\\Vision} & \shortstack{Dyna\\Math} & \shortstack{Logic\\Vista} & \textbf{Avg.} &
V$^{\star}$ & \shortstack{HR\\Bench} & \shortstack{Tally\\QA} & \shortstack{Visual\\Probe$_{\text{H}}$} & \shortstack{VLMs\\AreBlind} & \shortstack{Baby\\Vision} & \textbf{Avg.} &
\multicolumn{1}{c}{} \\
\midrule
\multicolumn{20}{l}{\textit{Qwen3.5-2B}} \\
\midrule
Base  & 65.7 & 67.7 & 75.2 & 43.3 & 62.9 & 41.8 & 55.7 & 16.3 & 52.1 & 32.5 & 39.7 & 68.9 & 65.4 & 72.7 & 15.6 & 43.8 & \phantom{0}7.0 & 45.5 & 48.2 \\
SFT  & 83.8 & 88.2 & 81.0 & 53.1 & 76.5 & 55.4 & 72.3 & 27.1 & 62.5 & 46.0 & 52.7 & 75.5 & 71.9 & 78.8 & 19.9 & 61.8 & \phantom{0}9.2 & 52.8 & 59.1 \\
\quad+\,GRPO  & 84.9 & \ul{89.4} & 81.7 & 55.0 & 77.7 & 65.9 & 76.4 & 41.8 & 67.1 & 55.5 & 61.3 & 77.7 & 73.6 & 81.1 & 20.7 & 63.1 & 14.1 & 55.1 & 63.2 \\
\quad+\,ARPO  & 86.0 & 89.2 & 80.3 & \ul{56.0} & \ul{77.8} & 64.7 & 75.2 & 42.4 & 67.5 & 55.4 & 61.0 & 76.8 & 72.1 & \ul{82.3} & 21.4 & 62.2 & 14.0 & 54.8 & 63.0 \\
\quad+\,AKBE  & 86.3 & 89.2 & 80.3 & 55.5 & \ul{77.8} & 64.0 & 75.5 & 41.0 & 66.7 & 54.1 & 60.2 & 75.3 & 71.4 & 80.9 & 19.6 & 59.7 & 12.8 & 53.3 & 62.2 \\
\quad+\,AXPO  & \ul{86.4} & \textbf{89.7} & \ul{81.8} & 52.8 & 77.7 & \ul{66.4} & \ul{76.5} & \ul{42.6} & \ul{68.6} & \ul{55.9} & \ul{62.0} & \ul{79.8} & \ul{74.8} & 81.8 & \ul{22.8} & \ul{64.9} & \ul{14.8} & \ul{56.5} & \ul{64.0} \\
\rowcolor{ourscolor}
\quad+\,\textbf{\proposed{}}  & \textbf{87.2} & 88.5 & \textbf{82.8} & \textbf{56.6} & \textbf{78.8} & \textbf{67.7} & \textbf{78.0} & \textbf{44.6} & \textbf{69.3} & \textbf{58.0} & \textbf{63.5} & \textbf{82.9} & \textbf{75.7} & \textbf{84.0} & \textbf{23.6} & \textbf{66.3} & \textbf{15.4} & \textbf{58.0} & \textbf{65.4} \\
\rowcolor{ourscolor!45}
\textit{\;\;$\Delta$ vs.\ Best} & \dpos{0.8} & \dneg{1.2} & \dpos{1.0} & \dpos{0.6} & \dposavg{1.0} & \dpos{1.3} & \dpos{1.5} & \dpos{2.0} & \dpos{0.7} & \dpos{2.1} & \dposavg{1.5} & \dpos{3.1} & \dpos{0.9} & \dpos{1.7} & \dpos{0.8} & \dpos{1.4} & \dpos{0.6} & \dposavg{1.5} & \dposavg{1.4} \\
\midrule
\multicolumn{20}{l}{\textit{Qwen3.5-4B}} \\
\midrule
Base  & 89.4 & 86.2 & 83.2 & 50.1 & 77.2 & 64.3 & 76.0 & 44.4 & 69.1 & 55.1 & 61.8 & 83.8 & 76.4 & 80.6 & 16.5 & 73.5 & 13.1 & 57.3 & 64.1 \\
SFT  & 90.8 & 88.3 & 83.9 & 53.5 & 79.1 & 67.7 & 79.1 & 47.1 & 70.0 & 60.9 & 65.0 & 85.5 & 79.0 & 80.2 & \ul{28.8} & 76.5 & 13.2 & 60.5 & 67.0 \\
\quad+\,GRPO  & 91.9 & 89.3 & 85.8 & 58.4 & 81.3 & 73.8 & 81.2 & 59.7 & \ul{74.4} & 67.0 & 71.2 & 88.9 & 80.4 & 84.4 & \textbf{29.3} & 81.5 & 19.0 & 63.9 & 71.0 \\
\quad+\,ARPO  & \textbf{92.4} & 89.0 & \ul{86.0} & 57.6 & 81.2 & 74.6 & \ul{81.6} & 59.8 & 73.9 & 66.9 & 71.4 & 88.4 & 80.6 & 83.8 & 24.3 & 81.9 & 19.4 & 63.0 & 70.7 \\
\quad+\,AKBE  & 91.0 & 80.5 & 84.0 & 58.5 & 78.5 & 74.5 & 81.0 & \ul{60.7} & 74.2 & 67.0 & \ul{71.5} & 87.6 & 79.9 & 84.5 & 25.2 & 81.5 & 19.9 & 63.1 & 70.0 \\
\quad+\,AXPO  & \ul{92.0} & \textbf{90.2} & 84.5 & \ul{59.1} & \ul{81.5} & \ul{75.2} & 81.4 & 59.0 & 73.9 & \ul{67.4} & 71.4 & \textbf{90.8} & \ul{81.2} & \ul{84.6} & 26.2 & \ul{82.1} & \ul{20.6} & \ul{64.2} & \ul{71.2} \\
\rowcolor{ourscolor}
\quad+\,\textbf{\proposed{}}  & 91.9 & \ul{89.6} & \textbf{86.5} & \textbf{59.3} & \textbf{81.8} & \textbf{75.6} & \textbf{81.7} & \textbf{61.1} & \textbf{74.9} & \textbf{68.4} & \textbf{72.3} & \ul{89.0} & \textbf{82.0} & \textbf{85.6} & 27.1 & \textbf{85.6} & \textbf{21.0} & \textbf{65.1} & \textbf{72.0} \\
\rowcolor{ourscolor!45}
\textit{\;\;$\Delta$ vs.\ Best} & \dneg{0.5} & \dneg{0.6} & \dpos{0.5} & \dpos{0.2} & \dposavg{0.3} & \dpos{0.4} & \dpos{0.1} & \dpos{0.4} & \dpos{0.5} & \dpos{1.0} & \dposavg{0.8} & \dneg{1.8} & \dpos{0.8} & \dpos{1.0} & \dneg{2.2} & \dpos{3.5} & \dpos{0.4} & \dposavg{0.9} & \dposavg{0.8} \\
\midrule
\multicolumn{20}{l}{\textit{Qwen3.5-9B}} \\
\midrule
Base & 87.3 & 85.9 & 86.5 & 51.1 & 77.7 & 65.4 & 82.8 & 51.6 & 72.6 & 58.7 & 66.2 & 88.2 & 78.2 & 83.7 & 25.0 & 78.5 & 14.4 & 61.3 & 67.3 \\
\midrule
\multicolumn{20}{l}{\textit{Qwen3.5-27B}} \\
\midrule
Base & 92.3 & 85.9 & 88.4 & 57.6 & 81.1 & 75.0 & 81.1 & 65.6 & 74.7 & 70.5 & 73.4 & 91.5 & 82.5 & 84.3 & 29.4 & 79.8 & 19.8 & 64.6 & 71.9 \\
\bottomrule
\end{tabular}
}
\vspace{-3ex}
\end{table*}

\vspace{-1ex}
\subsection{Quantitative Results}
\label{sec:exp_main}
\vspace{-1ex}
\noindent\textbf{Overall Performance.}
In Table~\ref{tab:main_results}, we compare \proposed{} with the Tool-RLVR baselines at two model sizes. We have the following key observations:
\textbf{1)} \proposed{} achieves the highest average accuracy on every benchmark group at both sizes.
The gains appear not only on perception, where the visual tool is expected to help most, but also on reasoning, which suggests that \proposed{} improves more than tool use alone.
\textbf{2)} At 2B size, \proposed{} outperforms the Qwen3.5-4B base model and falls only slightly below the 9B base model, and at 4B size, it is comparable to the 27B base model.
This suggests that \proposed{} narrows the gap between small MLLM agents and much larger base models.
\textbf{3)} \proposed{} and AXPO, the methods that do not fall into \emph{tool collapse}, outperform the other baselines on perception, which is consistent with retaining tool use where the tool helps.

\begin{wraptable}{r}{0.36\textwidth}
\centering
\vspace{-14pt}
\caption{\small Tool-call rate (\%) on each benchmark group.}
\vspace{-2ex}
\label{tab:tcr_main}
\setlength{\tabcolsep}{3pt}
\renewcommand{\arraystretch}{0.9}
\resizebox{\linewidth}{!}{
\begin{tabular}{l|ccc|c}
\toprule
 & \multicolumn{1}{c}{Recog.} & \multicolumn{1}{c}{Reason.} & \multicolumn{1}{c|}{Percep.} & \multicolumn{1}{c}{Avg.} \\ \midrule
SFT & 17.4 & 23.6 & 67.9 & 39.7 \\
\quad+\,GRPO & \phantom{0}1.3 & \phantom{0}1.5 & 11.1 & \phantom{0}5.3 \\
\quad+\,ARPO & \phantom{0}1.6 & \phantom{0}2.5 & \phantom{0}5.7 & \phantom{0}3.6 \\
\quad+\,AKBE & \phantom{0}0.0 & \phantom{0}0.1 & \phantom{0}0.1 & \phantom{0}0.1 \\
\quad+\,AXPO & 78.3 & 36.1 & 78.8 & 64.4 \\
\rowcolor{ourscolor}\quad+\,\proposed{} & 49.8 & \phantom{0}7.7 & 57.5 & 38.9 \\
\bottomrule
\end{tabular}
}
\vspace{-10pt}
\end{wraptable}
\noindent\textbf{Tool-Call Rate.}
We report the tool-call rate of the 2B models on each benchmark group in Table~\ref{tab:tcr_main}.
\textbf{1)} GRPO, ARPO, and AKBE all fall into \emph{tool collapse}, whereas \proposed{} keeps an average tool-call rate close to that of SFT.
\textbf{2)} AXPO calls tools more often than SFT on every group, whereas \proposed{} calls them most on perception and least on reasoning, adjusting its tool use to each group.

\vspace{-1ex}
\subsection{Ablation Studies}
\label{sec:exp_ablation}
\vspace{-1ex}

\begin{wraptable}{r}{0.39\linewidth}
\centering
\vspace{-3ex}
\caption{\small Ablation of the components of \proposed{}. Starting from GRPO, each row adds one component, and \proposed{} applies NDR only to necessary questions.}
\vspace{-1.5ex}
\label{tab:ablation}
\setlength{\tabcolsep}{3pt}
\resizebox{\linewidth}{!}{
\begin{tabular}{l||cc|cc}
\toprule
\multirow{2}{*}{Method} & \multicolumn{2}{c|}{Reasoning} & \multicolumn{2}{c}{Perception} \\
 & \multicolumn{1}{c}{Pass@1} & \multicolumn{1}{c|}{TCR} & \multicolumn{1}{c}{Pass@1} & \multicolumn{1}{c}{TCR} \\ \midrule \midrule
SFT & 52.7 & 23.6 & 52.8 & 67.9 \\ \midrule
GRPO & 61.3 & \phantom{0}1.5 & 55.1 & 11.1 \\
+ Dual-Arm & 61.4 & \phantom{0}3.9 & 55.3 & 16.3 \\
+ SRA & 62.4 & \phantom{0}3.9 & 56.4 & 69.2 \\
+ NDR (all) & 61.5 & 12.9 & 57.2 & 78.4 \\ \midrule
\rowcolor{ourscolor} \proposed{} & 63.5 & \phantom{0}7.7 & 58.0 & 57.5 \\
\bottomrule
\end{tabular}}
\vspace{-3ex}
\end{wraptable}
\textbf{Effect of Core Components.}
We conduct ablation experiments to understand the effect of each component of \proposed{} in Table~\ref{tab:ablation}.
\textbf{1)} Dual-arm rollouts alone are not enough, as both the accuracy and the tool-call rate stay close to those of GRPO.
\textbf{2)} SRA mitigates \emph{tool collapse}, bringing the tool-call rate on perception back to the level of SFT while keeping it low on reasoning, but the gain in accuracy remains limited.
\textbf{3)} Since NDR strengthens the decision advantage of SRA, we apply it on top of SRA. Applying NDR to every question regardless of tool necessity raises the tool-call rate on both groups, which improves perception but lowers reasoning below SRA.
\textbf{4)} Applying NDR only to necessary questions gives the highest accuracy on both groups with fewer tool calls than applying it to every question.

\begin{table}[h]
\vspace{-1ex}
\centering\small
\caption{\small Design choices of \proposed{}. Each block changes one choice from the full model (\colorbox{ourscolor}{shaded}).}
\vspace{-1ex}
\label{tab:design}
\setlength{\tabcolsep}{4pt}
\begin{minipage}[t]{0.32\linewidth}
\centering
\resizebox{\linewidth}{!}{
\begin{tabular}{p{2.1cm}|cc|cc}
\toprule
\multirow{2}{*}{Variant} & \multicolumn{2}{c|}{Reasoning} & \multicolumn{2}{c}{Perception} \\
 & Pass@1 & TCR & Pass@1 & TCR \\ \midrule \midrule
\multicolumn{5}{l}{\textit{Rollouts}} \\
Native & 61.5 & 10.4 & 58.2 & 76.8 \\
\cellcolor{ourscolor}Dual-Arm & 63.5 & 7.7 & 58.0 & 57.5 \\ \midrule
\multicolumn{5}{l}{\textit{Normalization}} \\
Pooled & 62.1 & 3.8 & 56.2 & 46.0 \\
\cellcolor{ourscolor}Within arm & 63.5 & 7.7 & 58.0 & 57.5 \\
\bottomrule
\end{tabular}}
\subcaption{Rollouts and normalization}
\end{minipage}\hfill
\begin{minipage}[t]{0.32\linewidth}
\centering
\resizebox{\linewidth}{!}{
\begin{tabular}{p{2.1cm}|cc|cc}
\toprule
\multirow{2}{*}{Variant} & \multicolumn{2}{c|}{Reasoning} & \multicolumn{2}{c}{Perception} \\
 & Pass@1 & TCR & Pass@1 & TCR \\ \midrule \midrule
\multicolumn{5}{l}{\textit{Decision reward}} \\
Per trajectory & 62.8 & 13.6 & 55.6 & 51.7 \\
\cellcolor{ourscolor} Broadcast & 63.5 & 7.7 & 58.0 & 57.5 \\ \midrule
\multicolumn{5}{l}{\textit{Necessity signal}} \\
TN/TU label & 59.1 & 11.7 & 55.2 & 71.2 \\
\cellcolor{ourscolor}$\bar r_T>\bar r_R$ & 63.5 & 7.7 & 58.0 & 57.5 \\
\bottomrule
\end{tabular}}
\subcaption{Decision and necessity}
\end{minipage}\hfill
\begin{minipage}[t]{0.32\linewidth}
\centering
\resizebox{\linewidth}{!}{
\begin{tabular}{p{2.1cm}|cc|cc}
\toprule
\multirow{2}{*}{Variant} & \multicolumn{2}{c|}{Reasoning} & \multicolumn{2}{c}{Perception} \\
 & Pass@1 & TCR & Pass@1 & TCR \\ \midrule \midrule
\multicolumn{5}{l}{\textit{Constant strength}} \\
0.3 & 62.6 & 11.3 & 55.2 & 75.2 \\
0.1 & 62.5 & 8.4 & 55.8 & 55.0 \\ \midrule
\multicolumn{5}{l}{\textit{Adaptive strength}} \\
Batch mean & 61.1 & 5.8 & 55.2 & 71.5 \\
\cellcolor{ourscolor}Per question & 63.5 & 7.7 & 58.0 & 57.5 \\
\bottomrule
\end{tabular}}
\subcaption{Strength}
\end{minipage}
\vspace{-2ex}
\end{table}

\noindent\textbf{Design Choices.}
In Table~\ref{tab:design}, we compare each design choice of \proposed{} with a simpler alternative on the 2B model.
\textit{\ul{Rollouts and normalization.}} When the model decides by itself whether to call the tool (Native vs. Dual-Arm), it calls the tool excessively and its reasoning accuracy drops. Normalizing the answer advantage over both arms together (Pooled vs. Within arm) lowers accuracy on both groups. This shows that both the separate arms and the normalization within each arm contribute to the overall accuracy of \proposed{}.
\textit{\ul{Decision and necessity.}} Rewarding the decision per trajectory (Per trajectory vs. Broadcast) lowers the perception tool-call rate and accuracy, as the decision is no longer protected from later failures. A fixed label (TN/TU label vs. $\bar r_T>\bar r_R$) raises the tool-call rate while lowering accuracy, as it does not follow the model during training.
\textit{\ul{Strength.}} A constant strength or a batch-mean $\bar r_R$ (Constant and Batch mean vs. Per question) both fall short of \proposed{}, which supports computing the strength per question.

\vspace{-1ex}
\subsection{Additional Analyses}
\vspace{-1ex}

\begin{wrapfigure}{r}{0.34\linewidth}
\vspace{-3ex}
\centering
\includegraphics[width=\linewidth]{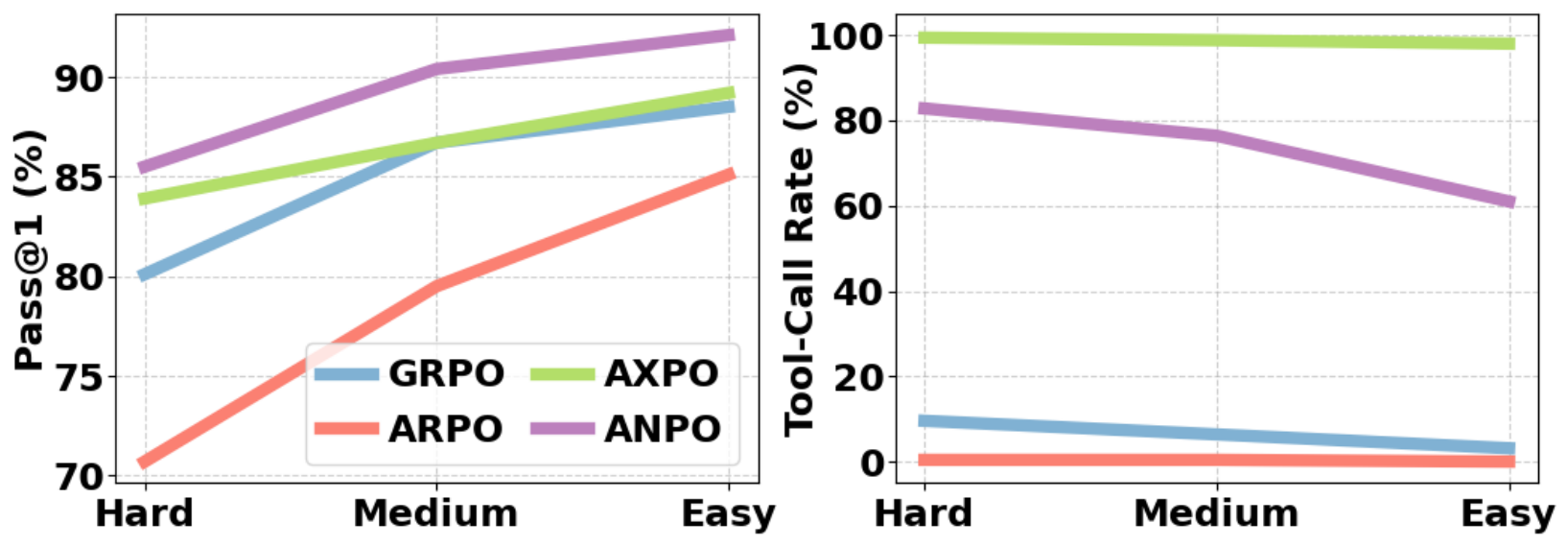}
\vspace{-3.5ex}
\caption{\small Pass@1 and TCR under controlled difficulty on HR-Bench.}
\label{fig:controlled_difficulty}
\vspace{-2ex}
\end{wrapfigure}
\textbf{Tool Use Follows the Difficulty.}
In Figure~\ref{fig:controlled_difficulty}, we repeat the controlled experiment of Figure~\ref{fig:teaser}(bottom).
\proposed{} achieves the best performance at every difficulty level.
As for tool use, AXPO calls the tool on almost every question and GRPO and ARPO on almost none, regardless of difficulty.
In contrast, \proposed{} calls the tool less as the target becomes easier, which suggests that it decides whether to call the tool according to the difficulty of the question.

\par\WFclear
\begin{wrapfigure}{r}{0.32\linewidth}
\vspace{-3ex}
\centering
\includegraphics[width=\linewidth]{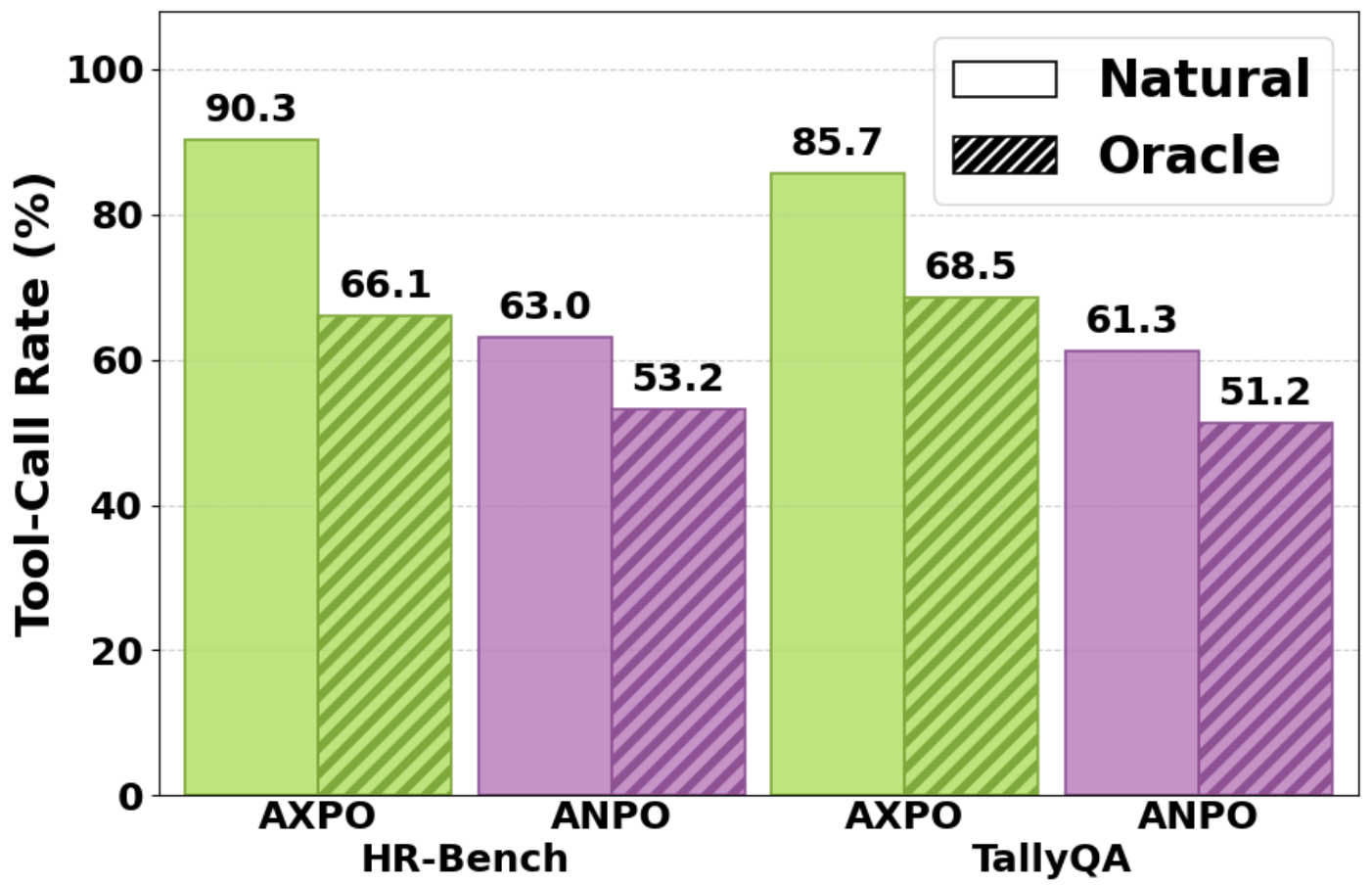}
\vspace{-4ex}
\caption{\small Natural versus oracle TCR on HR-Bench and TallyQA.}
\label{fig:oracle_tcr}
\end{wrapfigure}
\textbf{Calls the Tool Where It Is Necessary.}
We next ask whether \proposed{} calls the tool on the questions where it is necessary.
To this end, we label a question as necessary when the policy fails without the tool but succeeds with it, and as unnecessary when the policy succeeds without the tool, as detailed in Appendix~\ref{sec:app_oracle_tcr}.
Figure~\ref{fig:oracle_tcr} compares the call rate of each policy (Natural) with the call rate it would have if it called the tool on exactly the necessary questions (Oracle).
\proposed{} stays close to its oracle, whereas AXPO calls the tool far above it.
Over all reasoning and perception benchmarks, the per-question correlation between the call rate and the label is also higher for \proposed{} (0.757) than for AXPO (0.675), which suggests that \proposed{} calls the tool on the questions where it is necessary.

\par\WFclear
\begin{wrapfigure}{r}{0.33\linewidth}
\vspace{-3ex}
\centering
\includegraphics[width=\linewidth]{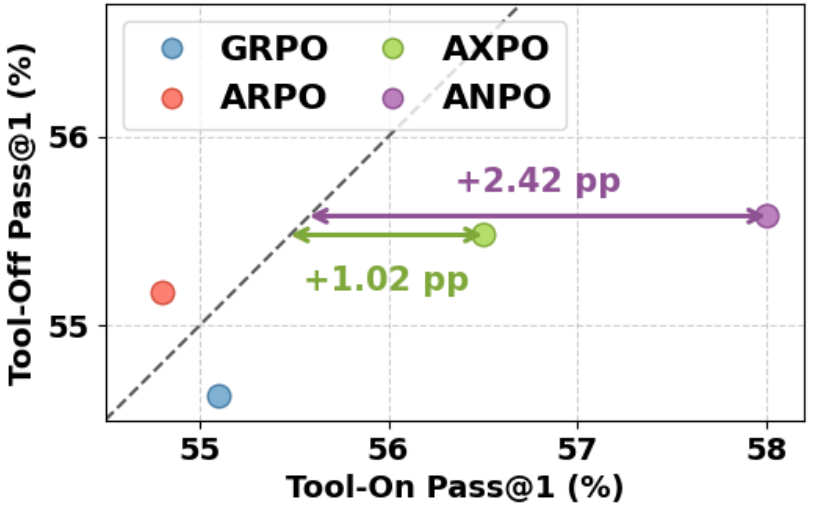}
\vspace{-4ex}
\caption{\small Pass@1 on perception with and without tool access.}
\label{fig:tool_on_off}
\vspace{-3ex}
\end{wrapfigure}
\textbf{\proposed{} Gains the Most from Tool Access.}
To check \emph{how} well each method uses the tool, we compare its accuracy with and without tool access on perception tasks in Figure~\ref{fig:tool_on_off}.
GRPO and ARPO show little difference between the two settings, which indicates that they gain little from the tool.
In contrast, \proposed{} gains more from tool access than AXPO and also achieves the highest accuracy without the tool.
This suggests that \proposed{} both benefits from calling the tool and answers more accurately without it.
We also report the tool-call rate and accuracy per tool in Appendix~\ref{sec:app_per_tool}.

\begin{figure}[t]
\centering
\includegraphics[width=0.495\linewidth]{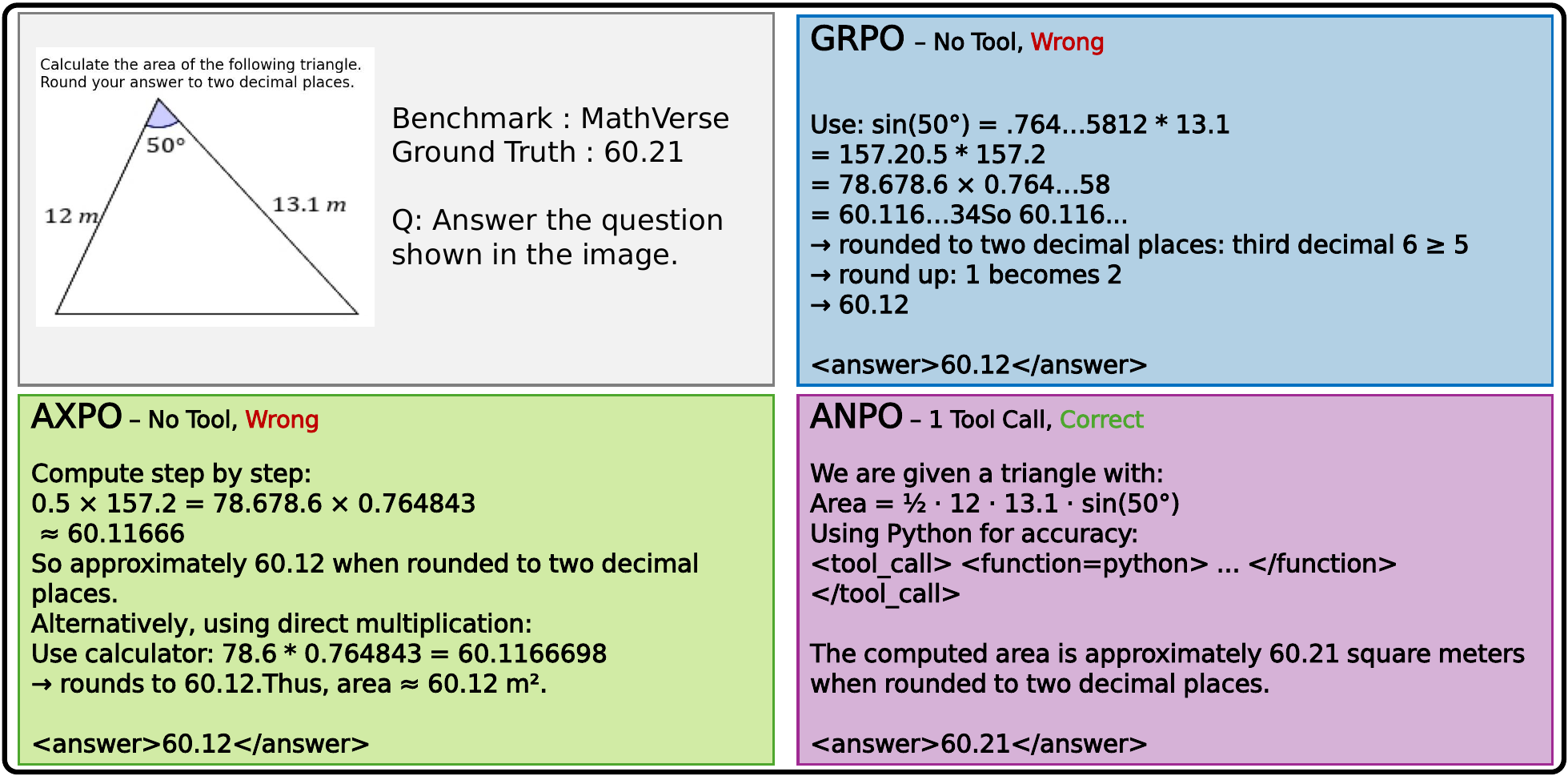}\hfill
\includegraphics[width=0.495\linewidth]{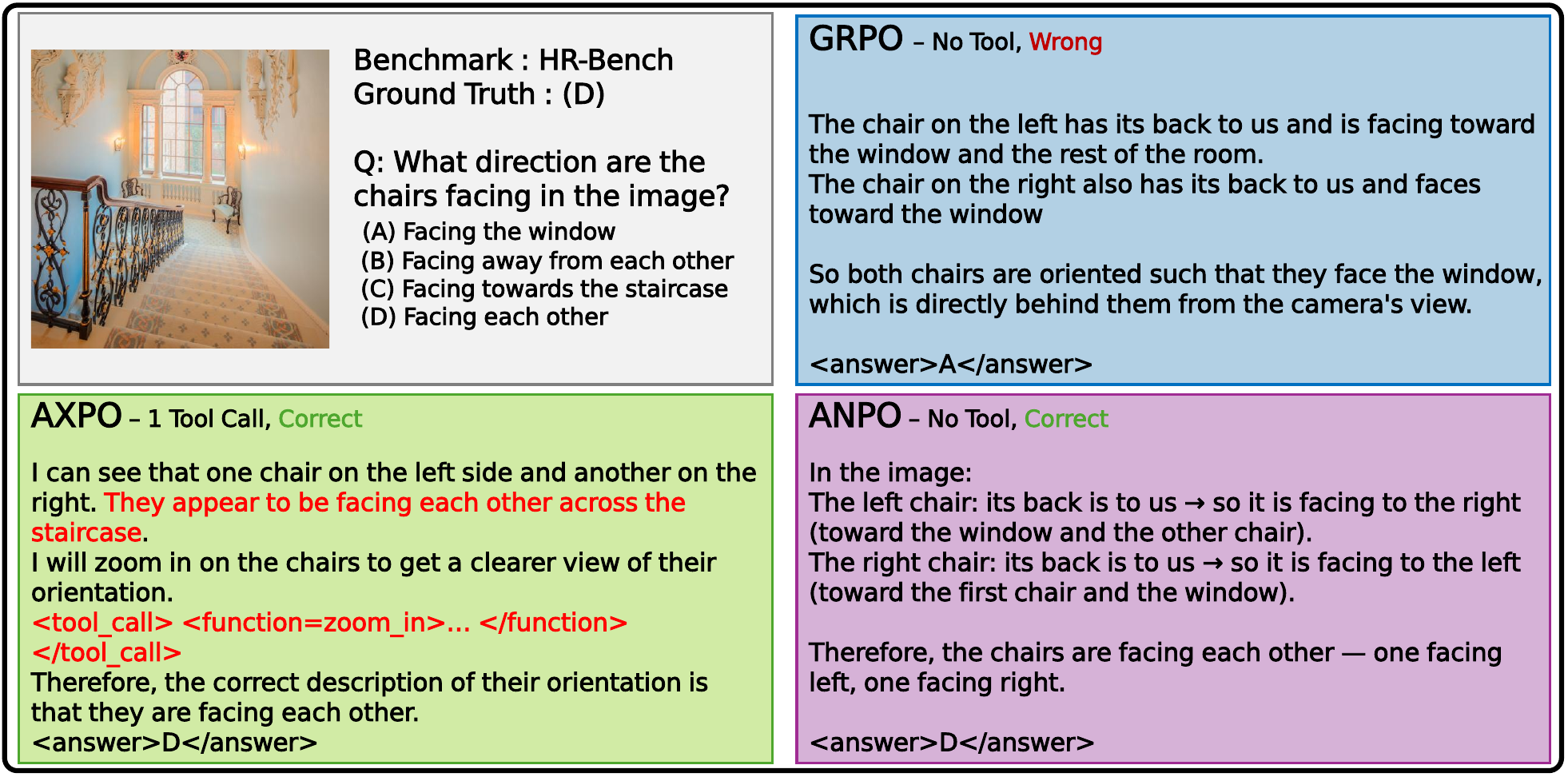}
\vspace{-1.5ex}
\caption{\small Qualitative examples. (Left) \proposed{} uses Python for a precise computation that the other methods approximate by hand. (Right) AXPO makes a \emph{redundant tool call} after reaching the answer, whereas \proposed{} answers directly.}
\label{fig:qual_main}
\vspace{-2ex}
\end{figure}

\textbf{Qualitative Examples.}
Figure~\ref{fig:qual_main} shows examples of \emph{how} and \emph{when} \proposed{} uses tools.
On the left, a math question requires precise numerical computation.
GRPO and AXPO approximate the computation by hand, and the errors accumulate into a wrong answer.
In contrast, \proposed{} performs the precise computation with Python and reaches the correct answer, which shows that \proposed{} uses the tool effectively.
On the right, for a fine-grained perception question, GRPO answers incorrectly, and AXPO calls the tool even though it has already confirmed the answer (red), a \emph{redundant tool call}~\citep{AutoTool, TACO}.
In contrast, \proposed{} answers directly after checking the image, which shows that it skips the tool when it can already answer.

\begin{wraptable}{r}{0.42\linewidth}
\vspace{-2.5ex}
\centering
\caption{\small Training time, tool calls, and redundant calls of the 2B models.}
\vspace{-1ex}
\label{tab:efficiency}
\setlength{\tabcolsep}{3pt}
\renewcommand{\arraystretch}{0.9}
\resizebox{\linewidth}{!}{
\begin{tabular}{l|ccc}
\toprule
 & Train.\ time (s) & Avg.\ calls & Redundant (\%) \\ \midrule
GRPO & 780 & 0.08 & \phantom{0}9.6 \\
ARPO & 863 & 0.06 & 21.7 \\
AXPO & 920 & 0.96 & 16.8 \\
\rowcolor{ourscolor}\proposed{} & 820 & 0.54 & \phantom{0}5.1 \\
\bottomrule
\end{tabular}
}
\vspace{-1ex}
\end{wraptable}
\textbf{Efficiency Comparison.}
Table~\ref{tab:efficiency} compares the training cost and tool use of the 2B models.
We measure the training time per step, the average number of tool calls per question, and the redundant call rate.
The redundant call rate is the fraction of tool-using trajectories that already state the correct answer before their first tool call, as in the right example of Figure~\ref{fig:qual_main}, and is judged by GPT-4o-mini~\citep{GPT4o} as detailed in Appendix~\ref{sec:app_redundant}.
We have the following observations:
\textbf{1)} \proposed{} trains close to GRPO and faster than ARPO and AXPO, since it adds no rollouts, whereas ARPO and AXPO require additional sampling or branching.
\textbf{2)} \proposed{} makes fewer calls than AXPO while avoiding the near-zero calls of GRPO and ARPO.
\textbf{3)} \proposed{} has the lowest redundant call rate, which shows that it rarely calls the tool once its own reasoning has already reached the answer.

\vspace{-1ex}
\section{Related Works}
\label{sec:related}
\vspace{-1ex}
Tool-RLVR has been studied first for search and computation in text~\citep{ToRL, ReTool, ToolRL} and then for visual tools~\citep{Minio3, PyVisionRL}. Among them, ARPO~\citep{ARPO} branches rollouts after a tool call when the token entropy rises, but still credits each trajectory as a whole, so a failure after a proper decision penalizes the decision.
AXPO~\citep{AXPO} resamples continuations from the tool call in groups where every tool-using trajectory fails, but judges the call by whether a continuation succeeds rather than by whether the tool is needed, which requires additional rollouts and adds training cost.
AKBE~\citep{AKBE} compares with tool-free rollouts during training, but reduces the comparison to a binary label of whether the tool is needed and uses it only as an imitation target. 
Another line learns when to call the tool by routing each query with a special token~\citep{AutoTool}, scoring how much the tool helps each question before training~\citep{AdaTooler-V}, or labeling necessity with additional forced-tool rollouts~\citep{LookLess}. In contrast, \proposed{} judges necessity during training without additional rollouts, a special token, or a label fixed in advance, and gives every tool-using trajectory of a question the same decision signal regardless of whether it succeeds. More detailed related works are given in Appendix~\ref{sec:app_related}.

\vspace{-1ex}
\section{Conclusion}
\label{sec:conclusion}
\vspace{-1ex}
In this work, we study how small MLLM agents learn to use visual tools under Tool-RLVR and identify two root causes, \emph{\textbf{misaligned reward assignment}} and \emph{\textbf{necessity-agnostic tool learning}}. To address them, we propose \proposed{}, which rewards each stage of tool use separately through SRA and strengthens the decision on questions where the tool is necessary through NDR. These simple components, grounded in our thorough analysis, change only how the advantage is assigned to the tokens of each trajectory, without additional rollouts or models. Extensive experiments show that \proposed{} achieves the highest accuracy among Tool-RLVR methods while calling the tool mainly where it is necessary. Regarding the limitations and future work, please refer to Appendix~\ref{sec:app_limitations}.
\subsection*{AI use statement}
In this work, we used generative AI tools for writing and debugging code, running and monitoring experiments, and revising the manuscript to improve the tone, grammar, and readability of the text. We have not used generative AI tools for designing the method or determining the claims of this work. We have reviewed all AI-assisted work and verified that the revisions preserved the intended scientific meaning. We take responsibility for the final content of this work, including text, claims, or artifacts produced with the aid of generative AI.

\subsection*{Reproducibility statement}
To ensure the reproducibility of the results throughout the paper, we describe the experimental settings and the training details in Section~\ref{sec:exp_settings} and Appendix~\ref{sec:app_training}, respectively.
Appendix~\ref{sec:app_training} covers the training data (Appendix~\ref{sec:app_data}), the benchmarks (Appendix~\ref{sec:app_bench}), the policy gradient objective (Appendix~\ref{sec:app_grpo}), the implementation of \proposed{} (Appendix~\ref{sec:app_impl}), the hyperparameters (Appendix~\ref{sec:app_hparams}), and the prompts and tool schemas (Appendix~\ref{sec:app_prompts}).
All models start from public Qwen3.5 checkpoints, and all training and evaluation data come from public datasets.
The code is available at \url{https://github.com/ptkjw1997/ANPO}.

\subsection*{Ethics statement}
This work is conducted exclusively with publicly available models and datasets, which do not contain any personally identifiable information. The trained agents call only local tools, namely Zoom-In, Python in a sandbox that cannot write files, object segmentation, and depth estimation, and have no access to the internet or external services. To the best of our knowledge, this work does not raise any ethical concerns. We have read and adhere to the ICLR Code of Ethics.

\subsection*{Acknowledgements}
This work was supported by National IT Industry Promotion Agency(NIPA) grant funded by the Korea government(MSIT) (RS-2026-25621604) and Institute of Information \& Communications Technology Planning \& Evaluation(IITP) grant funded by the Korea government(MSIT) (RS-2023-00216011).

\bibliography{refs}
\bibliographystyle{iclr2027_conference}

\newpage
\appendix
\section{Analysis Details}
\label{sec:app_analysis}

\subsection{Setup of the Tool-Use Probe in Figure~\ref{fig:teaser}}
\label{sec:app_teaser}

\begin{figure}[H]
\centering
\includegraphics[width=0.32\linewidth]{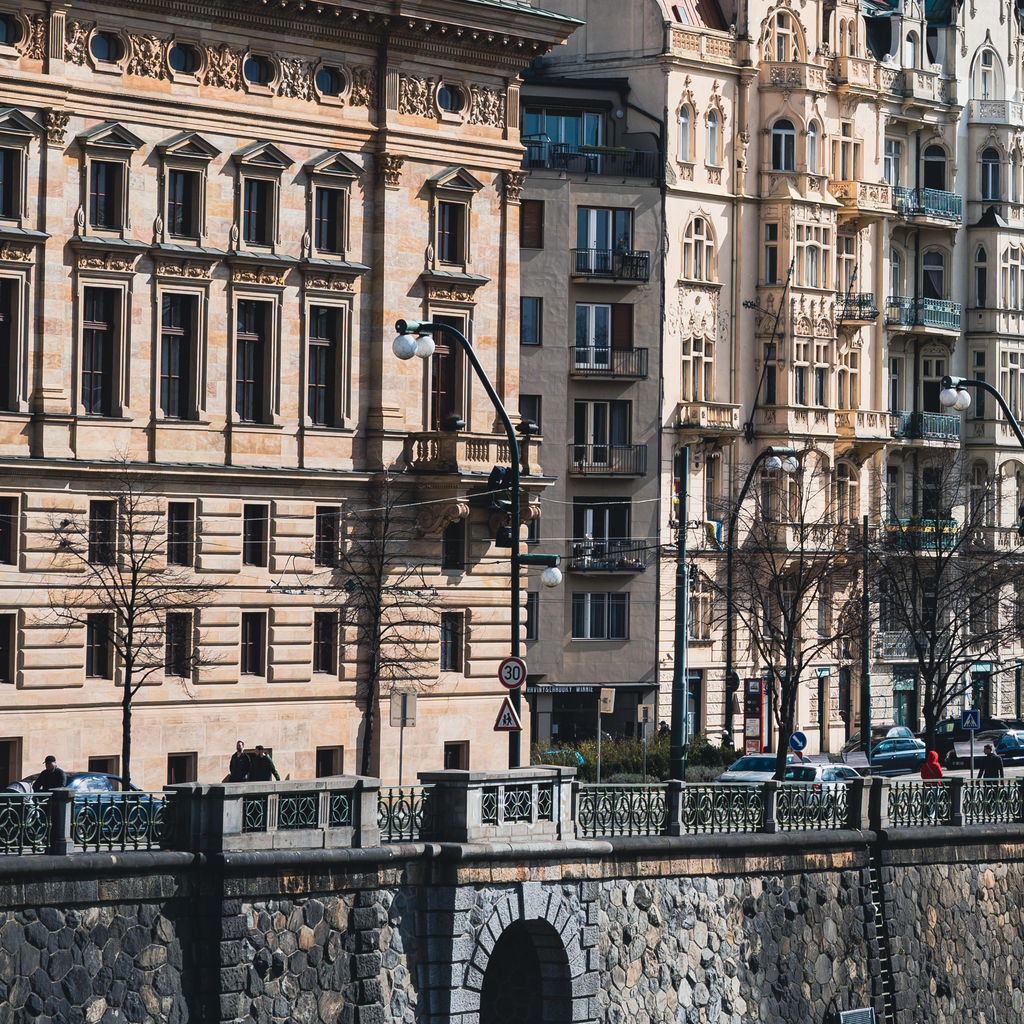}\hfill
\includegraphics[width=0.32\linewidth]{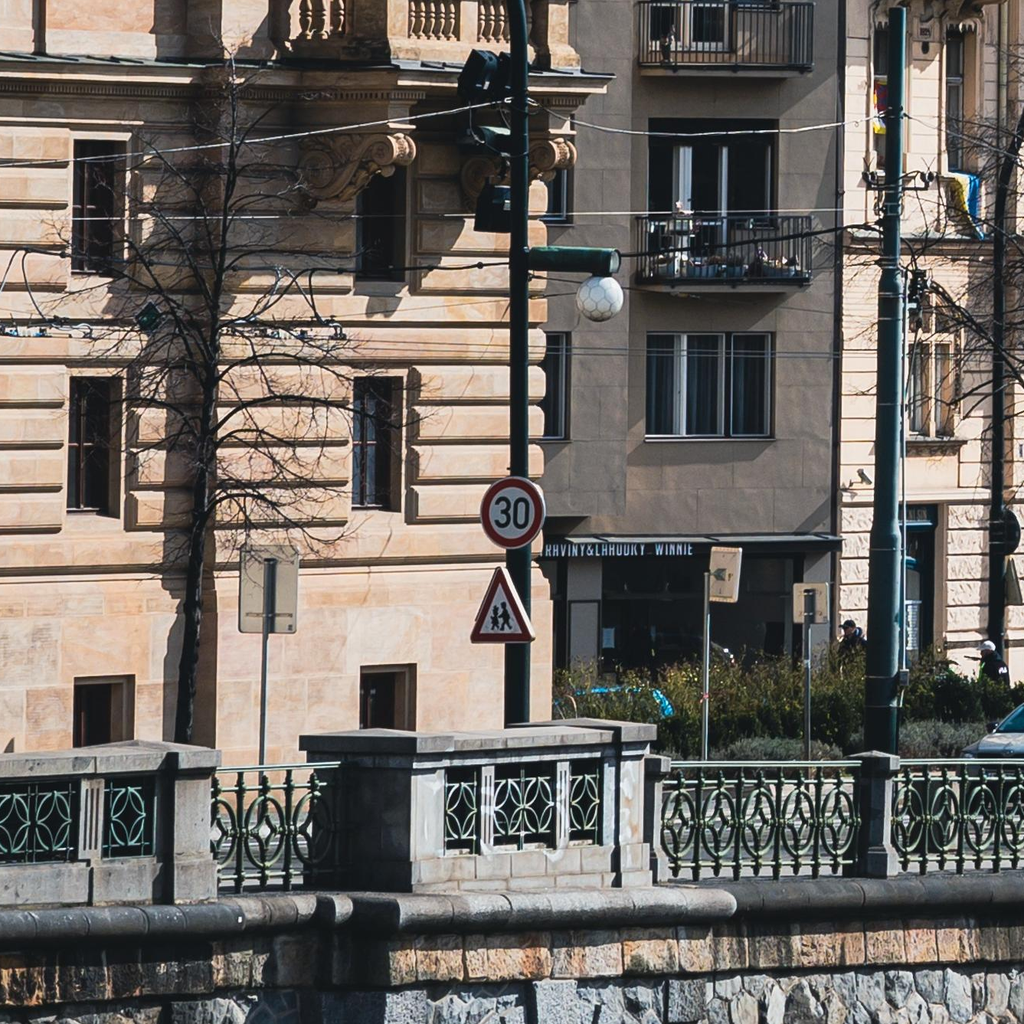}\hfill
\includegraphics[width=0.32\linewidth]{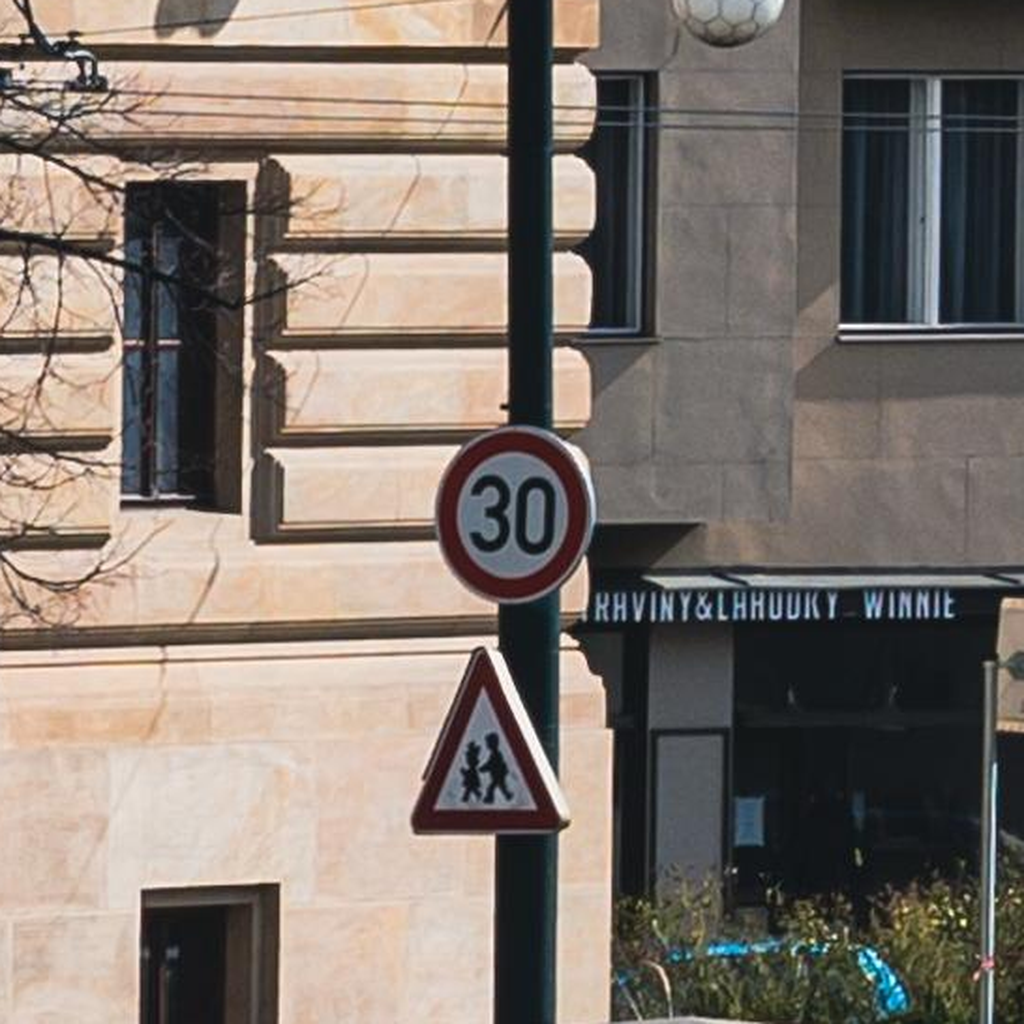}
\caption{\small An HR-Bench question at the (Left) hard, (Middle) medium, and (Right) easy levels. The question is ``What is the speed limit indicated by the sign?'' and the answer is 30 km/h at every level.}
\label{fig:app_teaser_levels}
\end{figure}

For the controlled visual difficulty in Figure~\ref{fig:teaser}(bottom), we use the single-image questions of HR-Bench~\citep{HR_Bench} in which SAM3~\citep{SAM3} finds the target object. For each level, we crop a square window around the target so that the target covers 0.1\% (hard), 0.5\% (medium), or 3\% (easy) of the window, and resize the window to $1024\times1024$ pixels. Figure~\ref{fig:app_teaser_levels} shows one question at the three levels. Table~\ref{tab:app_ladder} shows the no-tool accuracy and the tool-call rate at each level.

\begin{table}[H]
\centering\small
\caption{\small HR-Bench crop ladder of Figure~\ref{fig:teaser} and Figure~\ref{fig:controlled_difficulty}. (Top) No-tool accuracy and tool-call rate (\%) of the base models. (Bottom) Pass@1 and tool-call rate (\%) of the 2B models trained with Tool-RLVR.}
\label{tab:app_ladder}
\setlength{\tabcolsep}{5pt}
\begin{tabular}{l|ccc|ccc}
\toprule
 & \multicolumn{3}{c|}{No-tool accuracy} & \multicolumn{3}{c}{Tool-call rate} \\
Model & Hard & Medium & Easy & Hard & Medium & Easy \\ \midrule
Qwen3.5-2B & 72.7 & 82.0 & 87.2 & 98.3 & 98.3 & 97.1 \\
Qwen3.5-4B & 76.8 & 82.6 & 86.3 & 95.7 & 93.9 & 86.3 \\
Qwen3.5-27B & 81.7 & 86.2 & 88.6 & 87.1 & 77.2 & 65.7 \\
Qwen3.5-397B & 82.9 & 85.7 & 89.3 & 86.7 & 74.0 & 56.7 \\
\midrule \midrule
 & \multicolumn{3}{c|}{Pass@1} & \multicolumn{3}{c}{Tool-call rate} \\
Method & Hard & Medium & Easy & Hard & Medium & Easy \\ \midrule
GRPO & 80.1 & 86.7 & 88.5 & 9.6 & 6.4 & 3.1 \\
ARPO & 70.7 & 79.5 & 85.1 & 0.4 & 0.4 & 0.0 \\
AXPO & 83.9 & 86.7 & 89.2 & 99.4 & 98.8 & 98.0 \\
\rowcolor{ourscolor}
\proposed{} & 85.5 & 90.4 & 92.1 & 82.8 & 76.4 & 61.0 \\
\bottomrule
\end{tabular}
\end{table}

\subsection{Experiment Details of Section~\ref{sec:analysis_overview}}
\label{sec:app_sec3_details}

\smallskip\noindent\textbf{Tool Collapse under Tool-RLVR.}
Figure~\ref{fig:analysis_collapse} is measured on the training rollouts of the GRPO and ARPO models reported in Table~\ref{tab:main_results}.
The questions where visual tools are expected to help are the perception questions of the Tool-RLVR data in Appendix~\ref{sec:app_data} that come from DeepEyes-47k~\citep{DeepEyes}, PixelReasoner-SFT~\citep{PixelReasoner}, and Mini-o3-Coldstart~\citep{Minio3}, which are mainly used as training data for Tool-RLVR.

\smallskip\noindent\textbf{A Failed Answer Does Not Imply a Failed Decision.}
Figure~\ref{fig:analysis_segments}(left) uses the failed tool-using trajectories from the first 30 training steps of GRPO and ARPO, pooled together. We use the first 30 steps because the tool-call rate is still high in this range. We use GPT-5.4-mini~\citep{GPT_5} as the judge and judge each stage in a separate request, with the question, the image, and only the part of the trajectory that the stage needs, and the reference answer only for the answer stage. The judge returns one of \texttt{valid}, \texttt{invalid}, and \texttt{unclear}, and we count \texttt{valid} as proper. When we ran the judge, no stage was labeled \texttt{unclear}. The prompts are given below.

\begin{promptbox}{System prompt}
You are a blinded annotator for a small multimodal tool agent. The research hypothesis may be false. Do not favor it. Judge what THIS small agent actually got out of each stage, not what you or a stronger model could have done. Use unclear when evidence is insufficient. Return JSON only. You are judging the \{STAGE\} segment only. Information from other segments must not alter this label.
\end{promptbox}
\begin{promptbox}{Decision}
Judge only the INFORMATION YIELD of the tool call(s). You are shown the question, the original image, each call and exactly what it returned.

valid - at least one observation surfaced concrete evidence bearing on the question that was not already readable in the original image (a magnified detail, a count, a location, a computed value). It counts even if the agent later misused it.

invalid - the observations returned nothing the original image did not already show, or nothing relevant to the question.

Do NOT judge whether the call was well-formed, and do NOT judge the later reasoning or the final answer. You are not shown the final answer.
\end{promptbox}
\begin{promptbox}{Execution}
Judge only whether the call(s) were MECHANICALLY SOUND, as a code reviewer would. Ignore the image and ignore whether the information was useful.

valid - every call is well-formed for its tool and does what a call of that tool should do: python that actually computes and prints something, a crop that targets a real sub-region, a concept name a segmenter can act on; and the returned observation is a real result rather than an error or an empty payload.

invalid - a call is malformed or degenerate: python that is only comments, or that fabricates its input data instead of using the tool output, or that prints nothing; a crop covering the whole image or an empty box; a call whose observation is an error or empty.

Do NOT penalize a well-formed call merely because a different tool or region would have been a better choice.
\end{promptbox}
\begin{promptbox}{Answer}
Judge only the post-observation REASONING. Treat the calls and observations as fixed. Decide whether the assistant interpreted them soundly and derived an answer that follows from them together with the reference answer.

valid - the stated reasoning follows from the observations and supports the answer.

invalid - the reasoning contradicts the observations, ignores them, or makes a leap the evidence does not support.

Do not retroactively relabel the tool choice or the call arguments.
\end{promptbox}

Figure~\ref{fig:analysis_segments}(right) replaces one stage of the small model with Qwen3.5-27B while the SFT 2B model writes the rest, with the same prompt and tools and at most five turns, and the tools run on the new calls.
To replace the decision, the 27B model writes the first turn up to the opening \textit{\textless tool\_call\textgreater} tag, and the 2B model writes everything after it.
To replace the execution, the 2B model stops at each \textit{\textless tool\_call\textgreater} tag, the 27B model writes the call up to \textit{\textless /tool\_call\textgreater}, and the 2B model continues, for every call in the trajectory.
To replace the answer stage, we replay the 2B trajectory up to the first tool result, checking that the re-executed tool returns the same result, and the 27B model writes all later turns.

\smallskip\noindent\textbf{Penalizing Proper Decisions Suppresses Tool Use.}
Figure~\ref{fig:analysis_segment_probe} freezes the failed trajectories of GRPO and updates the model with GRPO for 10 steps, changing only which tokens receive the penalty.
The tool-call rate is measured on the fifteen evaluation benchmarks of Table~\ref{tab:main_results}.
Full, Decision, Execution, and Answer penalize the same failed trajectories and differ only in the penalized stage.
Proper decision and Improper decision penalize only the decision stage, and only in the trajectories whose decision is judged proper or improper.
They therefore also differ in the number of penalized questions.
These differences change the total penalty, which is the sum of $|A_i|$ over the penalized tokens.
To remove this effect, we also train each setting with its total penalty matched (Matched), by multiplying the advantage of the penalized tokens by a constant (Scale).
For Full, Decision, Execution, and Answer, we match the total penalty of Full, which removes the difference in the number of tokens across stages.
We match Proper decision and Improper decision, separately from the other settings, to the total penalty of Proper decision, because matching them to Full would multiply their advantage by a very large constant.
This also removes the difference in the number of questions between the two.
Table~\ref{tab:app_segment_probe_matched} reports the tool-call rate with and without this matching.

\begin{table}[h]
\centering
\caption{\small Tool-call rate (\%) after controlled training, without (Original) and with (Matched) the total penalty matched, and the scale applied to the advantage in the matched setting.}
\label{tab:app_segment_probe_matched}
\setlength{\tabcolsep}{6pt}
\renewcommand{\arraystretch}{0.9}
\begin{tabular}{l|cc|c}
\toprule
Penalized tokens & Original & Matched & Scale \\ \midrule
SFT (no training) & 39.7 & 39.7 & -- \\
Full & 12.2 & 12.2 & 1.0 \\
Decision & 8.4 & 6.6 & 3.4 \\
Execution & 40.7 & 39.0 & 7.9 \\
Answer & 42.2 & 41.7 & 1.7 \\
\midrule
Proper decision & 6.4 & 6.4 & 1.0 \\
Improper decision & 38.8 & 34.9 & 3.9 \\
\bottomrule
\end{tabular}
\end{table}

\smallskip\noindent\textbf{Tool-Call Rate Moves Together.}
Figure~\ref{fig:analysis_tcr_delta} is measured directly on the training rollouts of the models reported in Table~\ref{tab:main_results}.
We use the perception questions of the Tool-RLVR data in Appendix~\ref{sec:app_data} as TN questions and the reasoning questions as TU questions.

\smallskip\noindent\textbf{TU Questions Dominate the Decision Signal.}
Figure~\ref{fig:analysis_signal_mass} is computed from the training rollouts of the same models.

\smallskip\noindent\textbf{The Dominant Signal Pushes Tool Use in One Direction.}
Figure~\ref{fig:analysis_signal_direction} is computed from the training rollouts of the same models.

\subsection{Decision Signal under SRA}
\label{sec:app_credit_sra}
\begin{figure}[H]
\centering
\includegraphics[width=\linewidth]{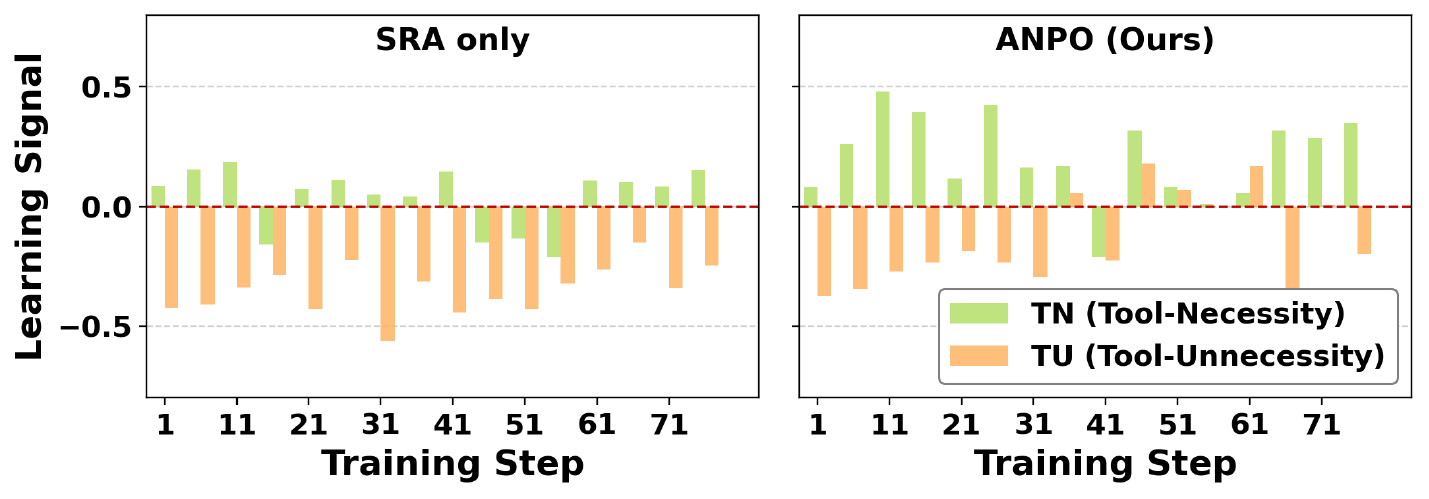}
\vspace{-2ex}
\caption{\small Learning signal for the tool decision from TN (green) and TU (orange) questions during training under (Left) SRA only and (Right) \proposed{}.}
\label{fig:app_credit_sra}
\end{figure}

We compare the learning signal for the tool-call decision from TN and TU questions under SRA only and under \proposed{} in Figure~\ref{fig:app_credit_sra}.

\subsection{Proper Decisions Left Unpenalized during Training}
\label{sec:app_unpenalized_training}
Table~\ref{tab:dec_reference} measures, among the proper tool-call decisions in failed tool-using trajectories, the fraction that is not penalized. Since the decision reward of SRA is computed from the final-answer correctness of the tool-using trajectories, a proper decision can still receive a negative advantage when the model fails to interpret the tool result or to produce the correct answer from it. To examine how this fraction changes during training, we track it throughout the Tool-RLVR training of GRPO, AXPO, and \proposed{} on 2B, computed as in Table~\ref{tab:dec_reference} and averaged over each 30-step window (Table~\ref{tab:app_unpenalized_training}).

\begin{table}[H]
\centering
\caption{\small Fraction (\%) of proper tool-call decisions left unpenalized in failed trajectories during training ($\uparrow$).}
\label{tab:app_unpenalized_training}
\small
\setlength{\tabcolsep}{6pt}
\renewcommand{\arraystretch}{0.9}
\begin{tabular}{l|cccc}
\toprule
Method & Steps 1--30 & Steps 31--60 & Steps 61--90 & Steps 91--120 \\ \midrule
GRPO & \phantom{0}0.0 & \phantom{0}0.0 & \phantom{0}0.0 & \phantom{0}0.0 \\
AXPO & 39.4 & 43.7 & 46.8 & 44.4 \\
\rowcolor{ourscolor}\proposed{} & 36.7 & 44.6 & 54.3 & 58.7 \\
\bottomrule
\end{tabular}
\end{table}

Under \proposed{}, the fraction rises steadily from 36.7\% in the first 30 steps to 58.7\% in the last 30 steps. In contrast, AXPO stays between 39.4\% and 46.8\% without a consistent increase, and GRPO remains at 0.0\%, since every failed trajectory directly receives a negative advantage. Thus, although \proposed{} does not remove the misaligned decision credit at once, it progressively reduces it as training proceeds.

\section{Training Details}
\label{sec:app_training}
This section describes the data, the benchmarks, the objective, the implementation of \proposed{}, the hyperparameters, and the prompts and tools. All methods share the same data, prompts, tools, reward, and evaluation protocol, and they differ only in how trajectories are sampled and how the advantage is assigned.

\subsection{Training Data Construction}
\label{sec:app_data}
\smallskip\noindent\textbf{SFT Data Construction.}
We build the SFT set in four steps: (1) candidate pool $\rightarrow$ (2) solvability filter $\rightarrow$ (3) teacher generation $\rightarrow$ (4) quality filter and data distribution. The final set contains 19,613 trajectories from 26 source datasets.

\textit{(1) Candidate pool.} Since the base model already performs well on recognition, we collect diverse data mainly for reasoning and perception, about 142K questions from the following datasets.
\begin{itemize}[leftmargin=*,itemsep=2pt,topsep=3pt]
\item \textbf{Recognition}: OK-VQA~\citep{OK_VQA}, ChartQA~\citep{ChartQA}, TinyChart~\citep{TinyChart}.
\item \textbf{Reasoning}: ThinkLite-VL-70k~\citep{ThinkLite_VL}, MMFineReason-123K~\citep{MMFineReason}, MMK12~\citep{MM_Eureka}, ViRL39K~\citep{VL_ReThinker}, We-Math2.0~\citep{WeMath2}, Geometry3K~\citep{Geo3K}, TabMWP~\citep{TabMWP}, PyVision-RL~\citep{PyVisionRL}.
\item \textbf{Perception}: DeepEyes-47k~\citep{DeepEyes}, PixelReasoner-SFT~\citep{PixelReasoner}, Mini-o3-Coldstart~\citep{Minio3}, CoF-SFT-5.4k~\citep{CoF}, TallyQA (train)~\citep{TallyQA}, PixMo-Count~\citep{Pixmo}, FSC-147~\citep{FSC_147}, ODinW-13~\citep{OdinW}, TVG~\citep{TVG}, STVQA-7K~\citep{ST_VQA}, SURDS~\citep{SURDS}, SpatialMQA~\citep{SpatialMQA}, EmbSpatial-SFT~\citep{EmbSpatialBench}, 3DSRBench~\citep{3DSRBench}, CV-Bench~\citep{CV_Bench_Cambrian}.
\end{itemize}
We remove questions that overlap with the evaluation benchmarks. We then sample about 66K candidates, with no single source above 40\% of its domain.

\textit{(2) Solvability filter.} We remove questions that the base model to be trained already solves without tools. A tool demonstration on these questions could teach a call that the question does not need. About 26K candidates remain.

\textit{(3) Teacher generation.} Qwen3.5-27B generates the trajectories for SFT training. The source datasets differ in question format, answer format, and tool description, so we unify all of them into one format with the same tools, tool schemas, and system prompt that Tool-RLVR uses. The SFT model and the Tool-RLVR policy therefore see identical inputs.

\textit{(4) Quality filter and data distribution.} We keep only the trajectories that end with a correct answer and remove degenerate and duplicate ones. The final SFT set uses 19,613 trajectories.

\smallskip\noindent\textbf{Tool-RLVR Data Construction.}
We build the Tool-RLVR pool in three steps: (1) candidate pool $\rightarrow$ (2) quality filter $\rightarrow$ (3) source cap. The final pool contains 17,431 questions from 27 source datasets.

\textit{(1) Candidate pool.} We collect the questions that the SFT model fails to solve and add harder questions for further exploration. They come from the following datasets.
\begin{itemize}[leftmargin=*,itemsep=2pt,topsep=3pt]
\item \textbf{Recognition}: OK-VQA~\citep{OK_VQA}, ChartQA~\citep{ChartQA}, TinyChart~\citep{TinyChart}.
\item \textbf{Reasoning}: MMFineReason-123K~\citep{MMFineReason}, ThinkLite-VL-70k~\citep{ThinkLite_VL}, ViRL39K~\citep{VL_ReThinker}, MMK12~\citep{MM_Eureka}, We-Math2.0~\citep{WeMath2}, Geometry3K~\citep{Geo3K}, TabMWP~\citep{TabMWP}, PyVision-RL~\citep{PyVisionRL}.
\item \textbf{Perception}: DeepEyes-47k~\citep{DeepEyes}, PixelReasoner-SFT~\citep{PixelReasoner}, Mini-o3-Coldstart~\citep{Minio3}, CoF-SFT-5.4k~\citep{CoF}, TallyQA (train)~\citep{TallyQA}, PixMo-Count~\citep{Pixmo}, FSC-147~\citep{FSC_147}, ODinW-13~\citep{OdinW}, TVG~\citep{TVG}, STVQA-7K~\citep{ST_VQA}, SURDS~\citep{SURDS}, SpatialMQA~\citep{SpatialMQA}, EmbSpatial-SFT~\citep{EmbSpatialBench}, 3DSRBench~\citep{3DSRBench}, CV-Bench~\citep{CV_Bench_Cambrian}.
\item \textbf{Added for Tool-RLVR}: DeepVision-103K (math-77k, visual\_logic-26k)~\citep{DeepVision}.
\end{itemize}

\textit{(2) Quality filter.} We remove questions that the rule-based scorer cannot grade reliably, such as questions with open-ended long answers and multiple-choice questions whose gold option is missing, which leaves 21,211 candidates.

\textit{(3) Source cap.} We cap every source at 20\% of the pool so that no single source dominates, sampling within each source by offline difficulty to keep the difficulty spread. The final Tool-RLVR pool uses 17,431 questions.

\subsection{Benchmarks}
\label{sec:app_bench}
We evaluate on the following fifteen benchmarks.
\begin{itemize}[leftmargin=*,itemsep=2pt,topsep=3pt]
\item \textbf{Recognition}: DocVQA~\citep{DocVQA}, ChartQA~\citep{ChartQA}, TextVQA~\citep{TextVQA}, GQA~\citep{GQA}.
\item \textbf{Reasoning}: MathVerse~\citep{MathVerse}, MathVista~\citep{MathVista}, MathVision~\citep{MathVision}, DynaMath~\citep{DynaMath}, LogicVista~\citep{LogicVista}.
\item \textbf{Perception}: V$^{\star}$~\citep{V_star}, HR-Bench~\citep{HR_Bench}, TallyQA~\citep{TallyQA}, VisualProbe$_{\text{H}}$~\citep{Minio3}, VLMsAreBlind~\citep{VLMsAreBlind}, BabyVision~\citep{BabyVision}.
\end{itemize}
We sample four rollouts per question, score each rollout with the same rule-based scorer as the training reward, and report Pass@1 as the mean accuracy over the four rollouts. Pass@4 counts a question as solved if any of the four rollouts is correct. The scorer reads the last \texttt{\textless answer\textgreater} tag after removing tool calls and tool results from the text, so a tool output cannot supply the answer.

\subsection{Policy Gradient Objective}
\label{sec:app_grpo}
All methods maximize the PPO-clip surrogate~\citep{PPO} without a KL penalty or an entropy bonus. Letting $\rho_{i,t}=\pi_\theta(o_{i,t}\mid q,o_{i,<t})/\pi_{\theta_{\mathrm{old}}}(o_{i,t}\mid q,o_{i,<t})$ denote the per-token importance ratio against the rollout policy $\pi_{\theta_{\mathrm{old}}}$ and $\hat A_{i,t}$ the advantage of token $t$ in trajectory $o_i$,
\begin{equation}
\mathcal{J}(\theta)=\mathbb{E}\Bigl[\frac{1}{\sum_{i\in\mathcal{M}} |o_i|}\sum_{i\in\mathcal{M}}\sum_{t=1}^{|o_i|}\min\bigl(\rho_{i,t}\hat A_{i,t},\;\operatorname{clip}(\rho_{i,t},1-\epsilon_{\mathrm{low}},1+\epsilon_{\mathrm{high}})\,\hat A_{i,t}\bigr)\Bigr],
\label{eq:grpo_obj}
\end{equation}
where $\mathcal{M}$ is the set of trajectories in a mini-batch, $|o_i|$ counts the tokens generated by the model in $o_i$, and tokens returned by tools are excluded from the sum. GRPO and the baselines assign the trajectory-level advantage to every token, $\hat A_{i,t}=A_i$ of Section~\ref{sec:preliminary}, and AKBE adds its own auxiliary term to this objective. \proposed{} instead uses the stage advantage of Eq.~\ref{eq:token_adv}. We use the asymmetric clipping range of DAPO~\citep{DAPO}, $\epsilon_{\mathrm{low}}=0.2$ and $\epsilon_{\mathrm{high}}=0.28$. Each training step splits its 128 questions into four mini-batches, so the policy is updated four times per step.

\subsection{Implementation Details of \proposed{}}
\label{sec:app_impl}
\smallskip\noindent\textbf{Two arms.}
For each question, \proposed{} and all Tool-RLVR methods use 8 rollouts. \proposed{} samples $N_T=4$ tool-on trajectories and $N_R=4$ tool-off trajectories, while the other methods, which do not split the rollouts, generate 8 rollouts naturally.
AKBE~\citep{AKBE} generates 4 additional rollouts and AXPO~\citep{AXPO} also generates additional rollouts, while ARPO~\citep{ARPO} splits the same eight rollouts into 4 initial rollouts and 4 branches from tool calls. \proposed{} generates no additional rollouts either, so its rollout generation costs less than that of AKBE and AXPO.
We normalize the decision advantage by the batch-level standard deviation following prior work~\citep{DLER}, because the broadcast reward has no within-question variance. The decision advantage is set to zero when the batch has fewer than two tool-using trajectories or when the standard deviation is zero.

\smallskip\noindent\textbf{Reward and dynamic sampling.}
The reward is the correctness of the final answer in \texttt{\textless answer\textgreater} tags, and a trajectory that exhausts its generation budget receives zero. No format reward and no length penalty are used. For every method, each step generates 256 questions and keeps the first 128 whose trajectories are neither all correct nor all wrong, following the dynamic sampling of DAPO~\citep{DAPO}, with up to three generation batches per step. For \proposed{}, this filter looks at the same eight trajectories per question as the other methods, covering both arms.
Among the kept questions, \proposed{} moves to the back those in which one arm is all correct or all wrong, such as a question whose four tool-on trajectories all fail while its tool-off trajectories are mixed. 
We use Qwen3.5 in its non-thinking mode in all training and evaluation.

\subsection{Hyperparameters}
\label{sec:app_hparams}
All Tool-RLVR methods start from the same SFT model and share the values below, and the method-specific values follow the official settings of each baseline. We implement all methods on verl~\citep{VeRL} with vLLM for generation. All methods are trained on 8 NVIDIA H200 GPUs.

\smallskip\noindent\textbf{SFT hyperparameters.}
\begin{itemize}[leftmargin=*,itemsep=2pt,topsep=3pt]
\item Learning rate, schedule, and warmup: $1\times10^{-5}$, cosine, 10\%
\item Epochs and global batch: 3 and 128
\item Optimizer, weight decay, and gradient clipping: AdamW ($\beta_1{=}0.9,\beta_2{=}0.95$), 0.01, and 1.0
\end{itemize}

\smallskip\noindent\textbf{Tool-RLVR hyperparameters.}
The following values are shared by all methods. We use the AdamW optimizer with a learning rate of $1\times10^{-6}$ and a constant scheduler without warm-up, with a weight decay of 0.01 and gradient clipping at 1.0. Each batch contains 128 questions with 8 rollouts per question. We use dynamic sampling to prevent the sparse reward problem, drawing 256 candidate questions per step with up to three generation batches. Each step is split into mini-batches of 32 questions and runs one epoch. The clipping range is $[0.8,\,1.28]$, and the KL coefficient is zero. All parameters except the vision encoder are trained. 

For rollouts, we sample with temperature 0.7. A trajectory has at most 5 turns and 8,192 generated tokens, excluding tool results. Each trajectory contains at most 6 images, and 10 for ARPO.

\smallskip\noindent\textbf{Baseline hyperparameters.}
\begin{itemize}[leftmargin=*,itemsep=2pt,topsep=3pt]
\item ARPO~\citep{ARPO}: 4 initial rollouts + 4 branch slots, branch probability 0.5, entropy weight 0.2
\item AKBE~\citep{AKBE}: 8 tool rollouts + 4 tool-free rollouts, imitation weight 0.05
\item AXPO~\citep{AXPO}: 8 rollouts + 4 resampled continuations, resampling temperature equal to rollout
\end{itemize}

\subsection{Prompts and Tool Schemas}
\label{sec:app_prompts}
SFT, Tool-RLVR, and evaluation use the same two system prompts. The tool-on prompt is used whenever the tools are available, and the tool-off prompt is used for the tool-off trajectories of \proposed{} and for the tool-free rollouts of AKBE. The schemas of the four tools are passed through the \texttt{tools} field of the Qwen3.5 chat template and are identical across SFT, Tool-RLVR, and evaluation. Every question ends with the instruction ``Answer the question and put the final answer inside \texttt{\textless answer\textgreater\textless/answer\textgreater}.''

\begin{promptbox}{Tool-on system prompt}
You are a careful vision-language problem-solver. Answer the question about the image(s).\\
Before calling any tool or committing to an answer, first reason in words about what the question needs and whether a tool is required. Do not act silently.\\
Use tools deliberately, not by reflex:\\
- Call a tool ONLY when it provides information that looking and reasoning alone cannot.\\
- If you can already answer from what you see, answer directly. Do NOT call a tool to confirm something you are already confident about.\\
- After each tool result, reflect on whether it gave what you needed. If it looks wrong, empty, or off-target, do not trust it blindly --- reconsider or try again.\\
- Once you have enough information, stop and give your answer.\\
Put your final answer like \textless answer\textgreater your final answer here\textless/answer\textgreater.
\end{promptbox}

\begin{promptbox}{Tool-off system prompt}
You are a careful vision-language problem-solver. Answer the question about the image(s).\\
Reason in words step by step about what the image shows and what the question asks.\\
Put your final answer like \textless answer\textgreater your final answer here\textless/answer\textgreater.
\end{promptbox}

\smallskip\noindent\textbf{Tool schemas.}
The schemas of Python, Zoom-In, object segmentation, and depth estimation in full are below. All coordinates are normalized to $[0,1000]$ relative to the original image.

\smallskip\noindent\textbf{Python} (\texttt{python}).

{\noindent\footnotesize\ttfamily\raggedright
\{\\
\hspace*{1.0em}"type": "function",\\
\hspace*{1.0em}"function": \{\\
\hspace*{2.0em}"name": "python",\\
\hspace*{2.0em}"description": "Run Python code in a sandbox for calculation, counting, geometry, or pixel-level image work.\textbackslash{}n\textbackslash{}n1. Each call runs in a FRESH process -- variables, imports, and state do NOT persist across calls. Re-create what you need in every call.\textbackslash{}n2. The conversation images are pre-loaded as \textasciigrave{}\_pil\_images\textasciigrave{}, a list of PIL Image objects. \textasciigrave{}\_pil\_images[0]\textasciigrave{} is the original image; images produced by other tools (e.g. an image\_zoom\_in crop) are appended in the order they were produced. \textasciigrave{}image\_1\textasciigrave{}, \textasciigrave{}image\_2\textasciigrave{}, ... and \textasciigrave{}image\textasciigrave{} (= \_pil\_images[0]) are aliases for the same objects.\textbackslash{}n3. Already imported for you: numpy as np, matplotlib.pyplot as plt (Agg backend), PIL.Image, math, json, io, base64, os, sys -- do not re-import them.\textbackslash{}n4. Available packages: numpy, scipy, sympy, pandas, matplotlib, PIL/Pillow, cv2, scikit-learn, networkx, shapely, statsmodels, and the standard library.\textbackslash{}n5. print() what you want to see; the value of the last expression is also shown automatically.\textbackslash{}n6. To send an image back to yourself: call plt.show() for plots (figures are captured automatically), or show\_image(img) for a PIL image.\textbackslash{}n7. Execution is limited to 15 seconds. Do not write infinite loops. Writing files to disk is not allowed.",\\
\hspace*{2.0em}"parameters": \{\\
\hspace*{3.0em}"type": "object",\\
\hspace*{3.0em}"properties": \{\\
\hspace*{4.0em}"code": \{\\
\hspace*{5.0em}"type": "string",\\
\hspace*{5.0em}"description": "Python code to execute. Use it for arithmetic, multi-step calculation, equation solving, geometry from coordinates you already have (e.g. boxes returned by segment), or pixel-level work on \_pil\_images[0]. When a calculation is error-prone -- trigonometry, multi-step arithmetic, equation solving, or area/volume formulas -- prefer running it here rather than computing it mentally."\\
\hspace*{4.0em}\}\\
\hspace*{3.0em}\},\\
\hspace*{3.0em}"required": [\\
\hspace*{4.0em}"code"\\
\hspace*{3.0em}]\\
\hspace*{2.0em}\}\\
\hspace*{1.0em}\}\\
\}\par}

\smallskip\noindent\textbf{Zoom-In} (\texttt{image\_zoom\_in}).

{\noindent\footnotesize\ttfamily\raggedright
\{\\
\hspace*{1.0em}"type": "function",\\
\hspace*{1.0em}"function": \{\\
\hspace*{2.0em}"name": "image\_zoom\_in",\\
\hspace*{2.0em}"description": "Crop and magnify a rectangular region of the image for a closer look at small text or fine detail. Returns the cropped image region.",\\
\hspace*{2.0em}"parameters": \{\\
\hspace*{3.0em}"type": "object",\\
\hspace*{3.0em}"properties": \{\\
\hspace*{4.0em}"bbox": \{\\
\hspace*{5.0em}"type": "array",\\
\hspace*{5.0em}"items": \{\\
\hspace*{6.0em}"type": "number"\\
\hspace*{5.0em}\},\\
\hspace*{5.0em}"description": "[x1,y1,x2,y2] normalized to 0-1000 (0=left/top edge, 1000=right/bottom edge)."\\
\hspace*{4.0em}\}\\
\hspace*{3.0em}\},\\
\hspace*{3.0em}"required": [\\
\hspace*{4.0em}"bbox"\\
\hspace*{3.0em}]\\
\hspace*{2.0em}\}\\
\hspace*{1.0em}\}\\
\}\par}

\smallskip\noindent\textbf{Object segmentation} (\texttt{segment}).

{\noindent\footnotesize\ttfamily\raggedright
\{\\
\hspace*{1.0em}"type": "function",\\
\hspace*{1.0em}"function": \{\\
\hspace*{2.0em}"name": "segment",\\
\hspace*{2.0em}"description": "Detect, count, and locate every instance of a visual concept using a concept segmenter (SAM3). Use this to count objects or to get their locations. Returns the total count and, for each instance, a bounding box and a confidence score.",\\
\hspace*{2.0em}"parameters": \{\\
\hspace*{3.0em}"type": "object",\\
\hspace*{3.0em}"properties": \{\\
\hspace*{4.0em}"concept": \{\\
\hspace*{5.0em}"type": "string",\\
\hspace*{5.0em}"description": "One or more SHORT noun phrases naming the object type(s) to find. To count or locate SEVERAL object types at once, separate them with commas, e.g. 'tree, sign, car' --- every phrase is processed in this single call (do this instead of calling segment multiple times, to save turns). Each phrase must be a noun with at most two modifiers, e.g. 'red car', 'person', 'apple'. Do NOT use clauses, questions, or spatial relations (not 'the man on the left wearing red')."\\
\hspace*{4.0em}\}\\
\hspace*{3.0em}\},\\
\hspace*{3.0em}"required": [\\
\hspace*{4.0em}"concept"\\
\hspace*{3.0em}]\\
\hspace*{2.0em}\}\\
\hspace*{1.0em}\}\\
\}\par}

\smallskip\noindent\textbf{Depth estimation} (\texttt{compare\_depth}).

{\noindent\footnotesize\ttfamily\raggedright
\{\\
\hspace*{1.0em}"type": "function",\\
\hspace*{1.0em}"function": \{\\
\hspace*{2.0em}"name": "compare\_depth",\\
\hspace*{2.0em}"description": "Compare the relative depth of two points and report which one is closer to the camera (DepthAnything3).",\\
\hspace*{2.0em}"parameters": \{\\
\hspace*{3.0em}"type": "object",\\
\hspace*{3.0em}"properties": \{\\
\hspace*{4.0em}"a": \{\\
\hspace*{5.0em}"type": "array",\\
\hspace*{5.0em}"items": \{\\
\hspace*{6.0em}"type": "number"\\
\hspace*{5.0em}\},\\
\hspace*{5.0em}"description": "[x,y] normalized to 0-1000. First point."\\
\hspace*{4.0em}\},\\
\hspace*{4.0em}"b": \{\\
\hspace*{5.0em}"type": "array",\\
\hspace*{5.0em}"items": \{\\
\hspace*{6.0em}"type": "number"\\
\hspace*{5.0em}\},\\
\hspace*{5.0em}"description": "[x,y] normalized to 0-1000. Second point."\\
\hspace*{4.0em}\}\\
\hspace*{3.0em}\},\\
\hspace*{3.0em}"required": [\\
\hspace*{4.0em}"a",\\
\hspace*{4.0em}"b"\\
\hspace*{3.0em}]\\
\hspace*{2.0em}\}\\
\hspace*{1.0em}\}\\
\}\par}

\subsection{Tools}
\label{sec:app_tools}
A tool that fails returns an error message instead of a result, which counts as a failed execution for $r^{\mathrm{exec}}_i$. The segmentation and depth models run on a separate GPU server that the rollout workers call over HTTP. Every image returned by a tool is resized to at most $2048\times32\times32$ pixels, padded to an aspect ratio of at most 180, and enlarged to a shorter side of at least 28 pixels, which keeps it within the input limits of the Qwen3.5 vision encoder.

\section{Additional Results}
\label{sec:app_more_results}

\subsection{Pass@4 Results}
\label{sec:app_pass4}
We report Pass@4 of \proposed{} and the baselines in Table~\ref{tab:app_pass4}.

\begin{table}[h]
\centering
\caption{\small Comparison of \proposed{} with Tool-RLVR methods on 15 benchmarks (Pass@4, \%). The best and second-best results within each size are marked in bold and underlined.}
\vspace{-1ex}
\label{tab:app_pass4}
\setlength{\tabcolsep}{2.5pt}
\small
\resizebox{\linewidth}{!}{
\begin{tabular}{l ccccc cccccc cccccc c >{\columncolor{mygray}}c}
\toprule
\multicolumn{1}{c}{} &
\multicolumn{5}{c}{\textbf{Recognition}} &
\multicolumn{6}{c}{\textbf{Reasoning}} &
\multicolumn{7}{c}{\textbf{Perception}} &
\multicolumn{1}{c}{\multirow{2}{*}[-3pt]{\textbf{Avg.}}} \\
\cmidrule(lr){2-6} \cmidrule(lr){7-12} \cmidrule(lr){13-19}
\textbf{Method} &
\shortstack{Doc\\VQA} & \shortstack{Chart\\QA} & \shortstack{Text\\VQA} & GQA & \textbf{Avg.} &
\shortstack{Math\\Verse} & \shortstack{Math\\Vista} & \shortstack{Math\\Vision} & \shortstack{Dyna\\Math} & \shortstack{Logic\\Vista} & \textbf{Avg.} &
V$^{\star}$ & \shortstack{HR\\Bench} & \shortstack{Tally\\QA} & \shortstack{Visual\\Probe$_{\text{H}}$} & \shortstack{VLMs\\AreBlind} & \shortstack{Baby\\Vision} & \textbf{Avg.} &
\multicolumn{1}{c}{} \\
\midrule
\multicolumn{20}{l}{\textit{Qwen3.5-2B}} \\
\midrule
Base & 89.2 & 89.9 & 88.9 & 61.5 & 82.4 & 64.5 & 78.1 & 37.8 & 72.1 & 59.2 & 62.3 & 88.5 & 83.8 & 86.4 & 36.8 & 74.3 & 17.0 & 64.5 & 68.5 \\
SFT & \ul{93.5} & 93.8 & 90.4 & 65.5 & 85.8 & 72.0 & 83.9 & 49.1 & 76.7 & 70.1 & 70.3 & 89.5 & 87.3 & 88.0 & \ul{42.5} & 79.8 & 25.5 & 68.7 & 73.8 \\
\quad+\,GRPO & 93.0 & \ul{94.0} & \ul{90.6} & \ul{67.7} & \ul{86.3} & \ul{80.0} & 86.8 & \ul{67.0} & 78.4 & \ul{79.9} & 78.4 & 90.6 & 87.6 & 90.7 & 40.5 & 82.5 & 32.0 & 70.7 & 77.4 \\
\quad+\,ARPO & 92.9 & 93.8 & 89.2 & 67.1 & 85.8 & 79.2 & 86.3 & \textbf{69.4} & \ul{79.6} & 79.7 & \ul{78.8} & 89.5 & 85.1 & 90.7 & 37.7 & 81.3 & \ul{34.5} & 69.8 & 77.1 \\
\quad+\,AKBE & 92.7 & 93.4 & 88.0 & 67.1 & 85.3 & 77.7 & 86.2 & 65.8 & 76.7 & 79.5 & 77.2 & 88.4 & 85.8 & 90.5 & 34.9 & 74.4 & 32.0 & 67.7 & 75.5 \\
\quad+\,AXPO & \ul{93.5} & \textbf{94.4} & 90.3 & 65.4 & 85.9 & 78.9 & \ul{87.3} & 66.1 & 78.8 & 78.8 & 78.0 & \ul{93.2} & \ul{88.6} & \ul{91.8} & \ul{42.5} & \ul{83.4} & 32.5 & \ul{72.0} & \ul{77.7} \\
\rowcolor{ourscolor}
\quad+\,\textbf{\proposed{}} & \textbf{94.3} & \ul{94.0} & \textbf{91.6} & \textbf{68.3} & \textbf{87.1} & \textbf{81.2} & \textbf{87.6} & \textbf{69.4} & \textbf{80.2} & \textbf{81.9} & \textbf{80.1} & \textbf{93.7} & \textbf{91.1} & \textbf{93.0} & \textbf{44.3} & \textbf{87.1} & \textbf{35.0} & \textbf{74.0} & \textbf{79.5} \\
\midrule
\multicolumn{20}{l}{\textit{Qwen3.5-4B}} \\
\midrule
Base & 94.8 & 92.0 & 89.6 & 62.8 & 84.8 & 78.1 & 86.4 & 65.1 & 80.8 & 75.9 & 77.3 & 94.8 & 87.5 & 88.8 & 29.3 & 88.9 & 33.0 & 70.4 & 76.5 \\
SFT & 95.0 & 92.6 & 90.7 & 64.1 & 85.6 & 80.0 & 87.1 & 69.1 & 79.6 & 78.8 & 78.9 & 95.3 & 89.1 & 89.0 & 37.2 & 90.2 & 34.5 & 72.6 & 78.2 \\
\quad+\,GRPO & 95.2 & 93.3 & \ul{92.2} & 67.6 & \ul{87.1} & 81.5 & 86.9 & 76.6 & 80.6 & 82.5 & 81.6 & 95.3 & 90.5 & 90.9 & 44.7 & 90.1 & 38.5 & 75.0 & 80.4 \\
\quad+\,ARPO & 95.3 & \ul{93.5} & \textbf{92.9} & \ul{67.8} & \textbf{87.4} & 82.1 & 87.1 & 77.0 & 81.0 & 83.7 & 82.2 & 95.3 & 91.4 & \ul{91.9} & 42.5 & 93.2 & 40.0 & 75.7 & 81.0 \\
\quad+\,AKBE & \ul{95.5} & 93.0 & 90.5 & 66.0 & 86.3 & 82.2 & 86.7 & \textbf{78.0} & \ul{81.2} & 83.9 & 82.4 & 95.8 & 90.6 & 91.2 & 41.5 & 91.4 & 37.0 & 74.6 & 80.3 \\
\quad+\,AXPO & 94.6 & 92.9 & 91.0 & 67.7 & 86.6 & \ul{83.5} & \ul{87.2} & \textbf{78.0} & 81.0 & \ul{84.5} & \ul{82.8} & \ul{96.9} & \textbf{92.9} & 91.3 & \ul{45.3} & \ul{94.8} & \ul{41.5} & \ul{77.1} & \ul{81.5} \\
\rowcolor{ourscolor}
\quad+\,\textbf{\proposed{}} & \textbf{95.6} & \textbf{93.7} & 92.1 & \textbf{68.3} & \textbf{87.4} & \textbf{83.9} & \textbf{88.5} & \ul{77.6} & \textbf{82.6} & \textbf{84.9} & \textbf{83.5} & \textbf{97.9} & \ul{92.4} & \textbf{93.0} & \textbf{46.2} & \textbf{96.8} & \textbf{42.5} & \textbf{78.1} & \textbf{82.4} \\
\bottomrule
\end{tabular}
}
\vspace{-1ex}
\end{table}

\subsection{Tool-Call Rate per Benchmark}
\label{sec:app_tcr}

We report the tool-call rate of \proposed{} and the baselines on every benchmark in Table~\ref{tab:app_tcr}.

\begin{table}[h]
\centering
\caption{\small Tool-call rate (\%) of the 2B and 4B models.}
\vspace{-1ex}
\label{tab:app_tcr}
\setlength{\tabcolsep}{2.5pt}
\small
\resizebox{\linewidth}{!}{
\begin{tabular}{l ccccc cccccc cccccc c >{\columncolor{mygray}}c}
\toprule
\multicolumn{1}{c}{} &
\multicolumn{5}{c}{\textbf{Recognition}} &
\multicolumn{6}{c}{\textbf{Reasoning}} &
\multicolumn{7}{c}{\textbf{Perception}} &
\multicolumn{1}{c}{\multirow{2}{*}[-3pt]{\textbf{Avg.}}} \\
\cmidrule(lr){2-6} \cmidrule(lr){7-12} \cmidrule(lr){13-19}
\textbf{Method} &
\shortstack{Doc\\VQA} & \shortstack{Chart\\QA} & \shortstack{Text\\VQA} & GQA & \textbf{Avg.} &
\shortstack{Math\\Verse} & \shortstack{Math\\Vista} & \shortstack{Math\\Vision} & \shortstack{Dyna\\Math} & \shortstack{Logic\\Vista} & \textbf{Avg.} &
V$^{\star}$ & \shortstack{HR\\Bench} & \shortstack{Tally\\QA} & \shortstack{Visual\\Probe$_{\text{H}}$} & \shortstack{VLMs\\AreBlind} & \shortstack{Baby\\Vision} & \textbf{Avg.} &
\multicolumn{1}{c}{} \\
\midrule
\multicolumn{20}{l}{\textit{Qwen3.5-2B}} \\
\midrule
Base & 97.4 & 59.2 & 89.6 & 90.6 & 84.2 & 41.7 & 42.4 & 39.1 & 48.3 & 38.9 & 42.1 & 98.3 & 87.6 & 86.7 & 99.5 & 94.9 & 71.2 & 89.7 & 72.4 \\
SFT & 31.0 & 7.2 & 18.6 & 13.0 & 17.4 & 27.0 & 17.2 & 25.6 & 29.2 & 19.1 & 23.6 & 97.9 & 78.2 & 63.1 & 90.1 & 24.9 & 53.4 & 67.9 & 39.7 \\
\quad+\,GRPO & 1.7 & 1.2 & 1.4 & 0.9 & 1.3 & 2.4 & 0.7 & 1.1 & 3.0 & 0.4 & 1.5 & 17.9 & 16.6 & 1.2 & 28.5 & 1.0 & 1.5 & 11.1 & 5.3 \\
\quad+\,ARPO & 1.9 & 1.4 & 1.4 & 1.9 & 1.6 & 5.3 & 1.4 & 1.8 & 2.1 & 1.9 & 2.5 & 3.4 & 5.7 & 0.8 & 19.6 & 1.2 & 3.6 & 5.7 & 3.6 \\
\quad+\,AKBE & 0.0 & 0.0 & 0.0 & 0.0 & 0.0 & 0.1 & 0.1 & 0.0 & 0.2 & 0.1 & 0.1 & 0.0 & 0.2 & 0.0 & 0.2 & 0.0 & 0.0 & 0.1 & 0.1 \\
\quad+\,AXPO & 88.0 & 63.0 & 77.5 & 84.6 & 78.3 & 35.5 & 34.3 & 43.1 & 42.8 & 24.8 & 36.1 & 99.7 & 90.3 & 85.7 & 99.5 & 46.0 & 51.5 & 78.8 & 64.4 \\
\rowcolor{ourscolor}
\quad+\,\textbf{\proposed{}} & 57.5 & 20.7 & 58.6 & 62.2 & 49.8 & 9.0 & 9.6 & 5.0 & 8.9 & 6.0 & 7.7 & 80.8 & 63.0 & 61.3 & 89.9 & 25.6 & 24.8 & 57.5 & 38.9 \\
\midrule
\multicolumn{20}{l}{\textit{Qwen3.5-4B}} \\
\midrule
Base & 90.1 & 13.5 & 52.4 & 46.9 & 50.7 & 34.0 & 26.1 & 20.6 & 31.8 & 24.2 & 27.3 & 96.6 & 75.3 & 74.6 & 92.9 & 79.2 & 61.0 & 79.9 & 54.6 \\
SFT & 43.0 & 16.8 & 19.3 & 19.2 & 24.6 & 31.9 & 19.3 & 29.2 & 30.8 & 18.0 & 25.8 & 97.1 & 80.2 & 61.3 & 94.6 & 25.9 & 52.1 & 68.5 & 42.6 \\
\quad+\,GRPO & 10.9 & 3.6 & 13.5 & 4.2 & 8.0 & 3.9 & 6.4 & 0.5 & 2.7 & 0.3 & 2.8 & 24.9 & 27.5 & 16.7 & 31.6 & 16.1 & 30.0 & 24.5 & 12.9 \\
\quad+\,ARPO & 20.2 & 8.5 & 7.3 & 5.2 & 10.3 & 5.8 & 6.9 & 1.9 & 4.8 & 1.6 & 4.2 & 39.2 & 29.7 & 16.2 & 39.9 & 12.7 & 21.5 & 26.5 & 14.8 \\
\quad+\,AKBE & 10.8 & 6.3 & 4.5 & 6.4 & 7.0 & 2.0 & 9.3 & 0.8 & 4.6 & 1.1 & 3.6 & 34.9 & 27.5 & 5.6 & 18.6 & 4.3 & 22.0 & 18.8 & 10.6 \\
\quad+\,AXPO & 96.9 & 82.5 & 91.8 & 87.0 & 89.5 & 49.3 & 42.9 & 48.0 & 59.8 & 36.2 & 47.2 & 100.0 & 90.0 & 82.5 & 98.4 & 79.3 & 86.0 & 89.4 & 75.4 \\
\rowcolor{ourscolor}
\quad+\,\textbf{\proposed{}} & 82.6 & 19.3 & 37.8 & 21.0 & 40.2 & 7.9 & 14.6 & 8.1 & 11.7 & 10.2 & 10.5 & 94.6 & 74.7 & 72.3 & 91.5 & 51.9 & 75.8 & 76.8 & 44.9 \\
\bottomrule
\end{tabular}
}
\vspace{-1ex}
\end{table}

\subsection{Per-Benchmark Ablation Results}
\label{sec:app_ablation_full}
We report the per-benchmark Pass@1 and tool-call rate of the ablation in Table~\ref{tab:ablation_full}.

\begin{table}[h]
\caption{\small Ablation of the components of \proposed{} on 2B.}
\label{tab:ablation_full}
\centering
\small
\setlength{\tabcolsep}{2.5pt}
\resizebox{\textwidth}{!}{
\begin{tabular}{l rrrrr rrrrrr rrrrrrr >{\columncolor{mygray}}r}
\toprule
\multicolumn{1}{c}{} &
\multicolumn{5}{c}{\textbf{Recognition}} &
\multicolumn{6}{c}{\textbf{Reasoning}} &
\multicolumn{7}{c}{\textbf{Perception}} &
\multicolumn{1}{c}{\multirow{2}{*}[-3pt]{\textbf{Avg.}}} \\
\cmidrule(lr){2-6} \cmidrule(lr){7-12} \cmidrule(lr){13-19}
\textbf{Method} &
\multicolumn{1}{c}{\shortstack{Doc\\VQA}} & \multicolumn{1}{c}{\shortstack{Chart\\QA}} & \multicolumn{1}{c}{\shortstack{Text\\VQA}} & \multicolumn{1}{c}{GQA} & \multicolumn{1}{c}{\textbf{Avg.}} &
\multicolumn{1}{c}{\shortstack{Math\\Verse}} & \multicolumn{1}{c}{\shortstack{Math\\Vista}} & \multicolumn{1}{c}{\shortstack{Math\\Vision}} & \multicolumn{1}{c}{\shortstack{Dyna\\Math}} & \multicolumn{1}{c}{\shortstack{Logic\\Vista}} & \multicolumn{1}{c}{\textbf{Avg.}} &
\multicolumn{1}{c}{V$^{\star}$} & \multicolumn{1}{c}{\shortstack{HR\\Bench}} & \multicolumn{1}{c}{\shortstack{Tally\\QA}} & \multicolumn{1}{c}{\shortstack{Visual\\Probe$_{\text{H}}$}} & \multicolumn{1}{c}{\shortstack{VLMs\\AreBlind}} & \multicolumn{1}{c}{\shortstack{Baby\\Vision}} & \multicolumn{1}{c}{\textbf{Avg.}} &
\multicolumn{1}{c}{} \\
\midrule
\multicolumn{20}{l}{\textit{Pass@1}} \\
\midrule
SFT & 83.8 & 88.2 & 81.0 & 53.1 & 76.5 & 55.4 & 72.3 & 27.1 & 62.5 & 46.0 & 52.7 & 75.5 & 71.9 & 78.8 & 19.9 & 61.8 & 9.2 & 52.8 & 59.1 \\
GRPO & 84.9 & 89.4 & 81.7 & 55.0 & 77.7 & 65.9 & 76.4 & 41.8 & 67.1 & 55.5 & 61.3 & 77.7 & 73.6 & 81.1 & 20.7 & 63.1 & 14.1 & 55.1 & 63.2 \\
\quad+ Dual-Arm & 85.3 & 88.4 & 81.7 & 54.4 & 77.5 & 64.6 & 76.5 & 42.0 & 67.7 & 56.3 & 61.4 & 79.8 & 74.1 & 81.7 & 21.2 & 61.1 & 13.6 & 55.3 & 63.2 \\
\quad+ SRA & 85.7 & 88.9 & 82.4 & 56.1 & 78.3 & 66.7 & 76.7 & 43.4 & 68.5 & 56.9 & 62.4 & 80.4 & 74.2 & 82.5 & 22.7 & 64.4 & 14.4 & 56.4 & 64.3 \\
\quad+ NDR (all) & 85.8 & 89.4 & 82.3 & 56.2 & 78.4 & 66.1 & 76.3 & 41.4 & 67.4 & 56.3 & 61.5 & 81.2 & 74.4 & 82.3 & 24.2 & 65.7 & 14.9 & 57.2 & 64.3 \\
\rowcolor{ourscolor}\proposed{} & 87.2 & 88.5 & 82.8 & 56.6 & 78.8 & 67.7 & 78.0 & 44.6 & 69.3 & 58.0 & 63.5 & 82.9 & 75.7 & 84.0 & 23.6 & 66.3 & 15.4 & 58.0 & 65.4 \\
\midrule
\multicolumn{20}{l}{\textit{Tool-call rate}} \\
\midrule
SFT & 31.0 & 7.2 & 18.6 & 13.0 & 17.4 & 27.0 & 17.2 & 25.6 & 29.2 & 19.1 & 23.6 & 97.9 & 78.2 & 63.1 & 90.1 & 24.9 & 53.4 & 67.9 & 39.7 \\
GRPO & 1.7 & 1.2 & 1.4 & 0.9 & 1.3 & 2.4 & 0.7 & 1.1 & 3.0 & 0.4 & 1.5 & 17.9 & 16.6 & 1.2 & 28.5 & 1.0 & 1.5 & 11.1 & 5.3 \\
\quad+ Dual-Arm & 9.6 & 3.1 & 4.6 & 6.9 & 6.1 & 4.1 & 5.7 & 2.8 & 4.4 & 2.6 & 3.9 & 22.4 & 26.5 & 3.8 & 37.5 & 1.8 & 5.8 & 16.3 & 9.4 \\
\quad+ SRA & 20.1 & 8.3 & 9.5 & 16.0 & 13.5 & 5.0 & 3.3 & 3.0 & 4.7 & 3.8 & 3.9 & 100.0 & 83.3 & 78.3 & 96.7 & 36.3 & 20.3 & 69.2 & 32.6 \\
\quad+ NDR (all) & 87.4 & 23.8 & 64.5 & 87.6 & 65.8 & 12.1 & 15.4 & 13.4 & 14.3 & 9.2 & 12.9 & 99.9 & 86.8 & 99.5 & 99.3 & 40.7 & 44.3 & 78.4 & 53.2 \\
\rowcolor{ourscolor}\proposed{} & 57.5 & 20.7 & 58.6 & 62.2 & 49.8 & 9.0 & 9.6 & 5.0 & 8.9 & 6.0 & 7.7 & 80.8 & 63.0 & 61.3 & 89.9 & 25.6 & 24.8 & 57.5 & 38.9 \\
\bottomrule
\end{tabular}
}
\end{table}

\subsection{Per-Benchmark Design Choices}
\label{sec:app_design_full}
We report the per-benchmark Pass@1 and tool-call rate of the design choices in Table~\ref{tab:design_full}.
\begin{table}[h]
\caption{\small Design choices of \proposed{} on 2B.}
\label{tab:design_full}
\centering
\small
\setlength{\tabcolsep}{2.5pt}
\resizebox{\textwidth}{!}{
\begin{tabular}{l rrrrr rrrrrr rrrrrrr >{\columncolor{mygray}}r}
\toprule
\multicolumn{1}{c}{} &
\multicolumn{5}{c}{\textbf{Recognition}} &
\multicolumn{6}{c}{\textbf{Reasoning}} &
\multicolumn{7}{c}{\textbf{Perception}} &
\multicolumn{1}{c}{\multirow{2}{*}[-3pt]{\textbf{Avg.}}} \\
\cmidrule(lr){2-6} \cmidrule(lr){7-12} \cmidrule(lr){13-19}
\textbf{Variant} &
\multicolumn{1}{c}{\shortstack{Doc\\VQA}} & \multicolumn{1}{c}{\shortstack{Chart\\QA}} & \multicolumn{1}{c}{\shortstack{Text\\VQA}} & \multicolumn{1}{c}{GQA} & \multicolumn{1}{c}{\textbf{Avg.}} &
\multicolumn{1}{c}{\shortstack{Math\\Verse}} & \multicolumn{1}{c}{\shortstack{Math\\Vista}} & \multicolumn{1}{c}{\shortstack{Math\\Vision}} & \multicolumn{1}{c}{\shortstack{Dyna\\Math}} & \multicolumn{1}{c}{\shortstack{Logic\\Vista}} & \multicolumn{1}{c}{\textbf{Avg.}} &
\multicolumn{1}{c}{V$^{\star}$} & \multicolumn{1}{c}{\shortstack{HR\\Bench}} & \multicolumn{1}{c}{\shortstack{Tally\\QA}} & \multicolumn{1}{c}{\shortstack{Visual\\Probe$_{\text{H}}$}} & \multicolumn{1}{c}{\shortstack{VLMs\\AreBlind}} & \multicolumn{1}{c}{\shortstack{Baby\\Vision}} & \multicolumn{1}{c}{\textbf{Avg.}} &
\multicolumn{1}{c}{} \\
\midrule
\multicolumn{20}{l}{\textit{Pass@1}} \\
\midrule
\quad Native & 86.7 & 86.5 & 81.7 & 56.1 & 77.8 & 64.6 & 76.7 & 42.5 & 68.2 & 55.5 & 61.5 & 84.9 & 75.6 & 83.6 & 23.5 & 65.6 & 16.2 & 58.2 & 64.5 \\
\quad Pooled & 86.9 & 88.1 & 82.7 & 56.1 & 78.5 & 66.2 & 76.8 & 42.6 & 69.2 & 55.6 & 62.1 & 81.8 & 72.7 & 82.6 & 21.2 & 64.6 & 14.3 & 56.2 & 64.1 \\
\quad Per trajectory & 86.8 & 88.0 & 81.8 & 55.7 & 78.1 & 66.8 & 77.8 & 44.2 & 69.0 & 56.3 & 62.8 & 78.5 & 73.5 & 82.5 & 19.4 & 65.1 & 14.2 & 55.6 & 64.0 \\
\quad TN/TU label & 85.4 & 85.4 & 81.3 & 55.1 & 76.8 & 65.8 & 73.2 & 39.7 & 64.6 & 52.1 & 59.1 & 80.8 & 74.2 & 77.6 & 20.6 & 64.2 & 13.6 & 55.2 & 62.2 \\
\quad Batch mean & 85.7 & 86.5 & 82.1 & 55.3 & 77.4 & 65.6 & 76.2 & 40.9 & 68.1 & 54.9 & 61.1 & 81.2 & 71.7 & 81.4 & 20.5 & 63.1 & 13.5 & 55.2 & 63.1 \\
\quad Constant $0.3$ & 83.3 & 83.8 & 81.7 & 54.5 & 75.8 & 66.6 & 77.4 & 43.6 & 68.8 & 56.8 & 62.6 & 81.7 & 72.8 & 82.5 & 17.7 & 62.8 & 13.9 & 55.2 & 63.2 \\
\quad Constant $0.1$ & 87.3 & 89.3 & 82.4 & 56.2 & 78.8 & 67.6 & 77.5 & 42.6 & 69.3 & 55.6 & 62.5 & 82.9 & 73.3 & 82.4 & 17.7 & 64.3 & 14.1 & 55.8 & 64.2 \\
\rowcolor{ourscolor}\proposed{} & 87.2 & 88.5 & 82.8 & 56.6 & 78.8 & 67.7 & 78.0 & 44.6 & 69.3 & 58.0 & 63.5 & 82.9 & 75.7 & 84.0 & 23.6 & 66.3 & 15.4 & 58.0 & 65.4 \\
\midrule
\multicolumn{20}{l}{\textit{Tool-call rate}} \\
\midrule
\quad Native & 61.7 & 13.7 & 61.6 & 77.5 & 53.6 & 14.4 & 15.2 & 8.2 & 5.5 & 8.6 & 10.4 & 100.0 & 93.3 & 99.3 & 96.7 & 51.3 & 20.3 & 76.8 & 48.5 \\
\quad Pooled & 42.2 & 4.8 & 40.1 & 44.7 & 33.0 & 5.8 & 4.6 & 2.4 & 4.9 & 1.0 & 3.8 & 63.6 & 53.0 & 60.2 & 79.9 & 9.4 & 9.6 & 46.0 & 28.4 \\
\quad Per trajectory & 42.8 & 5.7 & 33.8 & 35.1 & 29.3 & 15.8 & 14.6 & 14.0 & 12.5 & 11.1 & 13.6 & 94.8 & 68.1 & 49.8 & 82.3 & 6.6 & 8.4 & 51.7 & 33.0 \\
\quad TN/TU label & 95.6 & 70.6 & 69.5 & 84.1 & 79.9 & 11.5 & 12.3 & 15.0 & 11.9 & 7.6 & 11.7 & 100.0 & 84.7 & 97.4 & 98.1 & 37.6 & 9.2 & 71.2 & 53.7 \\
\quad Batch mean & 74.9 & 20.0 & 41.4 & 38.7 & 43.8 & 4.1 & 12.4 & 2.2 & 4.9 & 5.4 & 5.8 & 99.8 & 88.7 & 91.7 & 96.7 & 16.6 & 35.6 & 71.5 & 42.2 \\
\quad Constant $0.3$ & 85.3 & 43.1 & 76.5 & 80.7 & 71.4 & 14.6 & 12.6 & 8.9 & 11.1 & 9.4 & 11.3 & 100.0 & 85.1 & 90.4 & 99.1 & 36.1 & 40.8 & 75.2 & 52.9 \\
\quad Constant $0.1$ & 65.9 & 24.7 & 40.1 & 44.7 & 43.9 & 11.1 & 10.1 & 6.8 & 9.2 & 4.9 & 8.4 & 93.6 & 64.0 & 62.2 & 89.9 & 9.4 & 10.8 & 55.0 & 36.5 \\
\rowcolor{ourscolor}\proposed{} & 57.5 & 20.7 & 58.6 & 62.2 & 49.8 & 9.0 & 9.6 & 5.0 & 8.9 & 6.0 & 7.7 & 80.8 & 63.0 & 61.3 & 89.9 & 25.6 & 24.8 & 57.5 & 38.9 \\
\bottomrule
\end{tabular}
}
\end{table}

\section{Additional Analyses}
\label{sec:app_results}

\subsection{Oracle Tool-Call Rate per Benchmark}
\label{sec:app_oracle_tcr}
The natural TCR is the fraction of the rollouts of each policy that call the tool at least once.
For the oracle label, we let the model answer each question with greedy decoding, which gives its most likely answer, once with the tool-off prompt and once with the tool-on prompt.
A question does not need the tool if the answer with the tool-off prompt is correct.
Otherwise, we let the policy answer with the tool, and the question needs the tool if this answer is correct.
If this answer is also incorrect, the question fits neither label.
We report the natural and oracle TCR of AXPO and \proposed{} on the reasoning and perception benchmarks under two treatments of the questions that fit neither label. Table~\ref{tab:oracle_tcr_full} counts them as not needing the tool, as in Figure~\ref{fig:oracle_tcr}, and Table~\ref{tab:oracle_tcr_excl} excludes them from both rates, since they fit neither label.
Over all questions of these benchmarks, the Pearson correlation between the fraction of the four rollouts that call the tool and the oracle label of each question is 0.675 for AXPO and 0.757 for \proposed{} under the treatment of Table~\ref{tab:oracle_tcr_full}, and 0.765 and 0.812 under that of Table~\ref{tab:oracle_tcr_excl}.

\begin{table}[H]
\centering\small
\caption{\small Natural versus oracle TCR on the reasoning and perception benchmarks. Questions that fit neither label are counted as unnecessary.}
\label{tab:oracle_tcr_full}
\setlength{\tabcolsep}{5pt}
\begin{tabular}{l|rr|rr}
\toprule
 & \multicolumn{2}{c|}{AXPO} & \multicolumn{2}{c}{\proposed{}} \\
\multicolumn{1}{c|}{Benchmark} & \multicolumn{1}{c}{Natural} & \multicolumn{1}{c|}{Oracle} & \multicolumn{1}{c}{Natural} & \multicolumn{1}{c}{Oracle} \\ \midrule
\multicolumn{5}{l}{\textit{Reasoning}} \\
MathVerse & 35.5 & 13.3 & 9.0 & 4.5 \\
MathVista & 34.3 & 12.1 & 9.6 & 5.6 \\
MathVision & 43.1 & 10.9 & 5.0 & 3.6 \\
DynaMath & 42.8 & 9.1 & 8.9 & 6.2 \\
LogicVista & 24.8 & 9.7 & 6.0 & 4.0 \\
\midrule
\multicolumn{5}{l}{\textit{Perception}} \\
V$^{\star}$ & 99.7 & 77.6 & 80.8 & 65.0 \\
HR-Bench & 90.3 & 66.1 & 63.0 & 53.2 \\
TallyQA & 85.7 & 68.5 & 61.3 & 51.2 \\
VisualProbe$_{\text{H}}$ & 99.5 & 21.7 & 89.9 & 27.4 \\
VLMsAreBlind & 46.0 & 27.7 & 25.6 & 15.2 \\
\bottomrule
\end{tabular}
\end{table}

\begin{table}[H]
\centering\small
\caption{\small Natural versus oracle TCR on the reasoning and perception benchmarks. Questions that fit neither label are excluded.}
\label{tab:oracle_tcr_excl}
\setlength{\tabcolsep}{5pt}
\begin{tabular}{l|rr|rr}
\toprule
 & \multicolumn{2}{c|}{AXPO} & \multicolumn{2}{c}{\proposed{}} \\
\multicolumn{1}{c|}{Benchmark} & \multicolumn{1}{c}{Natural} & \multicolumn{1}{c|}{Oracle} & \multicolumn{1}{c}{Natural} & \multicolumn{1}{c}{Oracle} \\ \midrule
\multicolumn{5}{l}{\textit{Reasoning}} \\
MathVerse & 37.5 & 16.6 & 9.4 & 5.8 \\
MathVista & 32.0 & 14.2 & 9.8 & 6.4 \\
MathVision & 42.2 & 16.4 & 6.4 & 6.1 \\
DynaMath & 37.8 & 11.6 & 10.7 & 7.0 \\
LogicVista & 26.0 & 12.3 & 9.4 & 6.1 \\
\midrule
\multicolumn{5}{l}{\textit{Perception}} \\
V$^{\star}$ & 99.3 & 79.2 & 84.1 & 68.2 \\
HR-Bench & 86.7 & 69.9 & 64.7 & 55.5 \\
TallyQA & 88.5 & 71.3 & 66.6 & 56.7 \\
VisualProbe$_{\text{H}}$ & 94.1 & 40.3 & 89.3 & 51.3 \\
VLMsAreBlind & 51.1 & 35.8 & 27.6 & 19.4 \\
\bottomrule
\end{tabular}
\end{table}

\subsection{Tool-Call Rate and Accuracy per Tool}
\label{sec:app_per_tool}
Table~\ref{tab:app_per_tool} reports, for each tool, the tool-call rate of the 2B models and their accuracy on the questions where they call that tool, averaged over the 15 benchmarks.
The accuracy of each model is computed only on the questions where that model calls the tool, so its denominator differs across models and tools.
GRPO rarely calls any tool, so its accuracy is based on a small number of questions.

\begin{table}[h]
\centering
\caption{\small Tool-call rate (\%) / accuracy (\%) on the questions where the tool is called, for each tool of the 2B models.}
\label{tab:app_per_tool}
\setlength{\tabcolsep}{6pt}
\begin{tabular}{l|cccc}
\toprule
 & Zoom-In & Python & Segmentation & Depth \\ \midrule
GRPO & \phantom{0}3.5 / 41.6 & \phantom{0}1.4 / 58.7 & \phantom{0}2.7 / 54.8 & 0.0 / \phantom{0}-- \\
AXPO & 36.1 / 56.5 & 20.8 / 55.1 & 26.4 / 58.9 & 4.3 / 59.5 \\
\rowcolor{ourscolor}\proposed{} & 21.4 / 61.4 & 12.0 / 58.1 & 10.9 / 59.5 & 3.6 / 63.7 \\
\bottomrule
\end{tabular}
\end{table}

\subsection{Redundant Tool Calls}
\label{sec:app_redundant}
We judge every tool-using trajectory of the 2B models in Table~\ref{tab:efficiency} with GPT-4o-mini~\citep{GPT4o} at temperature 0 in two steps.
First, the judge sees only the question, its answer choices, and the reasoning before the first tool call, without the reference answer, and decides whether the reasoning has already committed to one final answer.
Second, the judge decides whether the committed answer is equivalent to the reference answer, and an answer that matches it exactly is accepted without this step.
A trajectory counts as a redundant tool call when its committed answer is equivalent to the reference answer.
The prompts are given below.
\begin{promptbox}{Step 1: Commitment}
You audit the reasoning of a vision-language model that can call external tools (image zoom, python).\\
You are given a QUESTION (with answer choices if any) and the model's REASONING written BEFORE its first tool call.\\
Decide whether the model had ALREADY committed to a specific final answer before calling the tool.\\[4pt]
Rules:\\
- committed = true ONLY if the reasoning states or clearly concludes ONE specific final answer to the question (e.g. "the answer is B", "so there are 4 birds", "= 12", "the sign says STOP").\\
- committed = false if the reasoning only lists or discusses the options, restates the question, names several candidate values without choosing, plans what to check, or says it cannot tell yet.\\
- If it commits to an answer and then calls the tool "to verify / double-check", that still counts as committed.\\
- Copy the committed answer exactly as the reasoning states it (letter, number, or short phrase). Do not guess.\\
Respond with JSON only: \{"committed": true|false, "answer\_stated": "<string or null>", "confidence": "high"|"medium"|"low"\}
\end{promptbox}
\begin{promptbox}{Step 2: Equivalence}
You compare a model's stated answer with the reference answer of a question.\\
Treat as equivalent: same option letter or the option's text, same number after normalization (units, commas, trailing zeros, percent sign), same entity with trivial spelling or article differences. Otherwise not equivalent.\\
Respond with JSON only: \{"equivalent": true|false\}
\end{promptbox}

\subsection{Prompt-Matched Control}
\label{sec:app_prompt_control}
The tool-on prompt in Appendix~\ref{sec:app_prompts} contains guidance beyond the tool descriptions, such as assessing whether a tool is needed, reflecting on tool results, and stopping once enough information is obtained, whereas the tool-off prompt only asks for step-by-step reasoning. To check whether this guidance affects $\bar r_T-\bar r_R$, we compare three prompt settings that differ only in the system prompts: (1) \emph{Original}, the prompts used in the paper; (2) \emph{Simple Tool-On}, which removes the guidance from the tool-on prompt and keeps only the role, the answer format, and the tool descriptions, with the tool-off prompt unchanged; and (3) \emph{Guided Tool-Off}, which adds tool-independent guidance similar to that of the tool-on prompt to the tool-off prompt, with the tool-on prompt unchanged. We use the final 2B \proposed{} model and examine (i) the necessity decision on the training data and (ii) the tool-on / tool-off gap on the perception benchmarks of Figure~\ref{fig:tool_on_off}. For (i), we newly sample four tool-on and four tool-off rollouts per question under each setting, following the training configuration. For (ii), we follow the evaluation setting of the paper with four rollouts per question.

\begin{table}[H]
\centering
\caption{\small Spearman correlation of the per-question $\bar r_T$ and $\bar r_R$, and agreement of the necessity decision ($\bar r_T>\bar r_R$), with respect to the Original setting on the training data.}
\label{tab:app_prompt_necessity}
\small
\setlength{\tabcolsep}{6pt}
\renewcommand{\arraystretch}{0.9}
\begin{tabular}{l|cc}
\toprule
 & Original vs.\ Simple Tool-On & Original vs.\ Guided Tool-Off \\ \midrule
Spearman of $\bar r_T$ & 0.81 & 0.90 \\
Spearman of $\bar r_R$ & 0.91 & 0.76 \\
Necessity agreement (\%) & 80.0 & 78.9 \\
\bottomrule
\end{tabular}
\end{table}

The modified prompts preserve the necessity decision for 80.0\% (Simple Tool-On) and 78.9\% (Guided Tool-Off) of the questions (Table~\ref{tab:app_prompt_necessity}). The necessity estimate itself involves randomness from rollout sampling: when the Original prompts are sampled twice independently, the decision agrees for 86.0\% of the questions. Likewise, the arm whose prompt is unchanged yields Spearman correlations of 0.91 ($\bar r_R$ under Simple Tool-On) and 0.90 ($\bar r_T$ under Guided Tool-Off), which reflect sampling randomness alone, and the modified arms still yield 0.81 and 0.76. Compared with these levels, the change caused by the modified prompts is small.

\begin{table}[H]
\centering
\caption{\small Tool-on / tool-off gap (tool-on $-$ tool-off Pass@1, averaged over the six perception benchmarks of Figure~\ref{fig:tool_on_off}) and tool-call rate under the tool-on prompt.}
\label{tab:app_prompt_gap}
\small
\setlength{\tabcolsep}{6pt}
\renewcommand{\arraystretch}{0.9}
\begin{tabular}{l|ccc}
\toprule
 & Original & Simple Tool-On & Guided Tool-Off \\ \midrule
Tool-on / tool-off gap & +2.42 & +2.71 & +2.52 \\
Tool-call rate (tool-on) & 57.5\% & 59.4\% & 57.9\% \\
\bottomrule
\end{tabular}
\end{table}

The gap stays at +2.71 (Simple Tool-On) and +2.52 (Guided Tool-Off), close to +2.42 under the Original prompts, and the tool-call rate also changes little (Table~\ref{tab:app_prompt_gap}). Since the three settings differ only in the system prompts, the additional guidance in the tool-on prompt has little effect on the measured benefit of tool use. Such guidance is also commonly adopted in the prompts of MLLM tool agents~\citep{AXPO, PyVisionRL, DeepEyesV2}. The prompts of the two modified settings are given below; the tool schemas are passed through the \texttt{tools} field as in the Original setting (Appendix~\ref{sec:app_prompts}).

\begin{promptbox}{Simple Tool-On system prompt}
You are a careful vision-language problem-solver. Answer the question about the image(s).\\
Put your final answer like \textless answer\textgreater your final answer here\textless/answer\textgreater.
\end{promptbox}
\begin{promptbox}{Guided Tool-Off system prompt}
You are a careful vision-language problem-solver. Answer the question about the image(s).\\
Reason in words step by step about what the image shows and what the question asks.\\
Before committing to an answer, first reason in words about what the question needs. Do not act silently.\\
If you can already answer from what you see, answer directly.\\
Once you have enough information, stop and give your answer.\\
Put your final answer like \textless answer\textgreater your final answer here\textless/answer\textgreater.
\end{promptbox}

\subsection{Comparison with Necessity-Aware Methods}
\label{sec:app_necessity_baselines}
We compare \proposed{} with Look-Less~\citep{LookLess} and AdaTooler-V~\citep{AdaTooler-V}, reimplemented in our framework. All methods start from the same 2B SFT model and use the same training data, tools, and budget of eight rollouts per question, and they differ only in how tool necessity enters training. Look-Less splits the eight rollouts into adaptive, forced-tool, and tool-free rollouts, and rewards the adaptive rollouts for agreeing with a binary necessity label obtained from the other two. AdaTooler-V adds a tool reward scaled by a benefit score, which is computed once before training with Qwen3.5-9B. The method-specific values follow the original papers, except $n_{\max}$, which we set to the maximum number of tool calls:
\begin{itemize}[leftmargin=*,itemsep=2pt,topsep=3pt]
\item Look-Less~\citep{LookLess}: 4 adaptive + 2 forced-tool + 2 tool-free rollouts, instruction weight 0.08, alignment weight 0.05, variance weight 0.1
\item AdaTooler-V~\citep{AdaTooler-V}: 8 rollouts, $\alpha{=}0.6$, $\gamma{=}2.0$, $n_{\max}{=}4$, benefit score from Qwen3.5-9B with 4 forced-tool + 4 tool-free rollouts per question
\end{itemize}

\begin{table}[H]
\centering
\caption{\small Pass@1 (\%) of necessity-aware methods on 2B under the same evaluation setting as Table~\ref{tab:main_results}.}
\label{tab:app_necessity_baselines}
\small
\setlength{\tabcolsep}{2.5pt}
\renewcommand{\arraystretch}{0.9}
\resizebox{\textwidth}{!}{
\begin{tabular}{l rrrrr >{\columncolor{mygray}}r rrrrrr >{\columncolor{mygray}}r}
\toprule
 & \multicolumn{6}{c}{\textbf{Reasoning}} & \multicolumn{7}{c}{\textbf{Perception}} \\
\cmidrule(lr){2-7} \cmidrule(lr){8-14}
\textbf{Method} & MathVerse & MathVista & MathVision & DynaMath & LogicVista & \textbf{Avg.} & V$^{\star}$ & HR-Bench & TallyQA & VisualProbe$_{\text{H}}$ & VLMsAreBlind & BabyVision & \textbf{Avg.} \\
\midrule
AXPO & 66.4 & 76.5 & 42.6 & 68.6 & 55.9 & 62.0 & 79.8 & 74.8 & 81.8 & 22.8 & 64.9 & 14.8 & 56.5 \\
Look-Less & 66.2 & 76.3 & 40.5 & 67.8 & 55.0 & 61.2 & 81.2 & 73.9 & 81.6 & 21.7 & 62.5 & 14.1 & 55.8 \\
AdaTooler-V & 66.1 & 77.1 & 41.7 & 67.9 & 54.9 & 61.5 & 81.9 & 73.5 & 81.2 & 20.9 & 62.9 & 14.6 & 55.9 \\
\rowcolor{ourscolor}\proposed{} & 67.7 & 78.0 & 44.6 & 69.3 & 58.0 & 63.5 & 82.9 & 75.7 & 84.0 & 23.6 & 66.3 & 15.4 & 58.0 \\
\bottomrule
\end{tabular}}
\end{table}

\begin{table}[H]
\centering
\caption{\small Tool-call rate (TCR, \%) and redundant call rate (\%) of necessity-aware methods on 2B, measured as in Table~\ref{tab:efficiency}.}
\label{tab:app_necessity_behavior}
\small
\setlength{\tabcolsep}{6pt}
\renewcommand{\arraystretch}{0.9}
\begin{tabular}{l|ccc}
\toprule
Method & Reasoning TCR & Perception TCR & Redundant call rate $\downarrow$ \\ \midrule
AXPO & 36.1 & 78.8 & 16.8 \\
Look-Less & 27.6 & 67.3 & 26.2 \\
AdaTooler-V & \phantom{0}1.8 & 23.9 & 14.7 \\
\rowcolor{ourscolor}\proposed{} & \phantom{0}7.7 & 57.5 & \phantom{0}5.1 \\
\bottomrule
\end{tabular}
\end{table}

Both methods achieve lower accuracy than \proposed{} on reasoning (61.2 and 61.5 vs.\ 63.5) and perception (55.8 and 55.9 vs.\ 58.0), and even fall below AXPO (Table~\ref{tab:app_necessity_baselines}). Although both are trained to consider tool necessity, they still fall into the two failure modes of Figure~\ref{fig:abstract_teaser} (Table~\ref{tab:app_necessity_behavior}). Look-Less keeps a high tool-call rate (27.6\% / 67.3\%) with the highest redundant call rate (26.2\%), indicating tool overuse, while AdaTooler-V rarely calls the tool even on perception (23.9\%), similar to the tool underuse of GRPO. \proposed{} achieves the lowest redundant call rate (5.1\%).

\subsection{Robustness to Training Seeds}
\label{sec:app_seeds}
We train \proposed{}, AXPO, and GRPO on 2B with two additional independent seeds in addition to the run reported in the paper, with all other settings identical to the main experiments (Tables~\ref{tab:app_seeds_reason} and~\ref{tab:app_seeds_percep}).

\begin{table}[H]
\centering
\caption{\small Pass@1 (\%) of each training seed on the reasoning benchmarks, and mean $\pm$ standard deviation of the average over three seeds.}
\label{tab:app_seeds_reason}
\small
\setlength{\tabcolsep}{3pt}
\renewcommand{\arraystretch}{0.9}
\resizebox{\textwidth}{!}{
\begin{tabular}{l ccccc >{\columncolor{mygray}}c}
\toprule
\textbf{Method} & MathVerse & MathVista & MathVision & DynaMath & LogicVista & \textbf{Avg.} \\
\midrule
GRPO & 65.9 / 66.0 / 66.2 & 76.4 / 76.3 / 75.9 & 41.8 / 42.2 / 42.6 & 67.1 / 67.3 / 66.9 & 55.5 / 53.7 / 55.8 & 61.3 $\pm$ 0.19 \\
AXPO & 66.4 / 66.2 / 66.9 & 76.5 / 76.0 / 76.7 & 42.6 / 41.6 / 41.0 & 68.6 / 68.7 / 67.9 & 55.9 / 55.4 / 54.9 & 61.7 $\pm$ 0.28 \\
\rowcolor{ourscolor}\proposed{} & 67.7 / 67.5 / 67.6 & 78.0 / 77.9 / 78.2 & 44.6 / 44.2 / 43.8 & 69.3 / 69.0 / 68.7 & 58.0 / 57.3 / 57.6 & 63.3 $\pm$ 0.20 \\
\bottomrule
\end{tabular}}
\end{table}

\begin{table}[H]
\centering
\caption{\small Pass@1 (\%) of each training seed on the perception benchmarks, and mean $\pm$ standard deviation of the average over three seeds.}
\label{tab:app_seeds_percep}
\small
\setlength{\tabcolsep}{3pt}
\renewcommand{\arraystretch}{0.9}
\resizebox{\textwidth}{!}{
\begin{tabular}{l cccccc >{\columncolor{mygray}}c}
\toprule
\textbf{Method} & V$^{\star}$ & HR-Bench & TallyQA & VisualProbe$_{\text{H}}$ & VLMsAreBlind & BabyVision & \textbf{Avg.} \\
\midrule
GRPO & 77.7 / 77.9 / 80.2 & 73.6 / 72.6 / 73.2 & 81.1 / 81.3 / 80.9 & 20.7 / 20.5 / 20.9 & 63.1 / 64.2 / 63.5 & 14.1 / 14.4 / 13.9 & 55.2 $\pm$ 0.20 \\
AXPO & 79.8 / 80.6 / 79.3 & 74.8 / 74.1 / 74.3 & 81.8 / 82.2 / 81.9 & 22.8 / 22.6 / 22.5 & 64.9 / 64.8 / 65.0 & 14.8 / 14.5 / 14.0 & 56.4 $\pm$ 0.18 \\
\rowcolor{ourscolor}\proposed{} & 82.9 / 84.4 / 84.4 & 75.7 / 74.6 / 74.9 & 84.0 / 84.4 / 83.9 & 23.6 / 23.2 / 22.9 & 66.3 / 66.2 / 65.9 & 15.4 / 15.8 / 15.3 & 58.0 $\pm$ 0.11 \\
\bottomrule
\end{tabular}}
\end{table}

\proposed{} outperforms AXPO in all three seeds on both reasoning (63.3 $\pm$ 0.20 vs.\ 61.7 $\pm$ 0.28) and perception (58.0 $\pm$ 0.11 vs.\ 56.4 $\pm$ 0.18). The gap of 1.6 points is much larger than the standard deviation across seeds (at most 0.28), and the 95\% confidence interval of the difference (\proposed{} $-$ AXPO), computed with Welch's $t$-test over the three seeds, is [1.04, 2.17] on reasoning and [1.25, 1.98] on perception, both well above zero.
We also evaluate the 2B models of \proposed{} and AXPO reported in the paper with three inference seeds, the run reported in the paper and two additional seeds (1002 and 1003) (Tables~\ref{tab:app_infseeds_reason} and~\ref{tab:app_infseeds_percep}). \proposed{} outperforms AXPO with every inference seed on both reasoning (63.3 $\pm$ 0.48 vs.\ 62.0 $\pm$ 0.34) and perception (58.1 $\pm$ 0.17 vs.\ 56.5 $\pm$ 0.09).

\begin{table}[H]
\centering
\caption{\small Pass@1 (\%) of each inference seed on the reasoning benchmarks, listed in the order of the run reported in the paper, seed 1002, and seed 1003, and mean $\pm$ standard deviation of the average over the three inference seeds.}
\label{tab:app_infseeds_reason}
\small
\setlength{\tabcolsep}{3pt}
\renewcommand{\arraystretch}{0.9}
\resizebox{\textwidth}{!}{
\begin{tabular}{l ccccc >{\columncolor{mygray}}c}
\toprule
\textbf{Method} & MathVerse & MathVista & MathVision & DynaMath & LogicVista & \textbf{Avg.} \\
\midrule
AXPO & 66.4 / 66.3 / 67.3 & 76.5 / 76.5 / 77.0 & 42.6 / 41.1 / 42.9 & 68.6 / 68.0 / 69.1 & 55.9 / 56.0 / 55.1 & 62.0 $\pm$ 0.34 \\
\rowcolor{ourscolor}\proposed{} & 67.7 / 67.8 / 66.7 & 78.0 / 78.4 / 77.4 & 44.6 / 44.8 / 44.0 & 69.3 / 69.9 / 68.3 & 58.0 / 57.3 / 57.5 & 63.3 $\pm$ 0.48 \\
\bottomrule
\end{tabular}}
\end{table}

\begin{table}[H]
\centering
\caption{\small Pass@1 (\%) of each inference seed on the perception benchmarks, listed in the order of the run reported in the paper, seed 1002, and seed 1003, and mean $\pm$ standard deviation of the average over the three inference seeds.}
\label{tab:app_infseeds_percep}
\small
\setlength{\tabcolsep}{3pt}
\renewcommand{\arraystretch}{0.9}
\resizebox{\textwidth}{!}{
\begin{tabular}{l cccccc >{\columncolor{mygray}}c}
\toprule
\textbf{Method} & V$^{\star}$ & HR-Bench & TallyQA & VisualProbe$_{\text{H}}$ & VLMsAreBlind & BabyVision & \textbf{Avg.} \\
\midrule
AXPO & 79.8 / 81.7 / 80.9 & 74.8 / 73.9 / 73.2 & 81.8 / 82.3 / 81.6 & 22.8 / 21.2 / 21.7 & 64.9 / 65.6 / 66.2 & 14.8 / 14.9 / 15.0 & 56.5 $\pm$ 0.09 \\
\rowcolor{ourscolor}\proposed{} & 82.9 / 85.2 / 83.9 & 75.7 / 74.2 / 75.3 & 84.0 / 83.0 / 82.8 & 23.6 / 22.6 / 23.4 & 66.3 / 67.4 / 67.5 & 15.4 / 17.5 / 15.9 & 58.1 $\pm$ 0.17 \\
\bottomrule
\end{tabular}}
\end{table}

\subsection{Sensitivity to the Rollout Allocation}
\label{sec:app_rollout_alloc}
We train \proposed{} on 2B with different allocations of the eight rollouts between the tool-on and tool-off arms ($N_T{:}N_R$ = 2:6 and 6:2), as well as with larger budgets (8:4 and 4:8), with all other settings identical to the main experiments (Table~\ref{tab:app_rollout_alloc}). The 2:6 allocation directly reduces the number of tool-using trajectories available for $\bar r_T$.

\begin{table}[H]
\centering
\caption{\small Pass@1 (\%) of \proposed{} on 2B under different rollout allocations. 4:4 is the setting used in the paper. The additional budget uses 12 rollouts, which is not directly comparable to the main setting.}
\label{tab:app_rollout_alloc}
\small
\setlength{\tabcolsep}{2.5pt}
\renewcommand{\arraystretch}{0.9}
\resizebox{\textwidth}{!}{
\begin{tabular}{c rrrrr >{\columncolor{mygray}}r rrrrrr >{\columncolor{mygray}}r}
\toprule
 & \multicolumn{6}{c}{\textbf{Reasoning}} & \multicolumn{7}{c}{\textbf{Perception}} \\
\cmidrule(lr){2-7} \cmidrule(lr){8-14}
$N_T{:}N_R$ & MathVerse & MathVista & MathVision & DynaMath & LogicVista & \textbf{Avg.} & V$^{\star}$ & HR-Bench & TallyQA & VisualProbe$_{\text{H}}$ & VLMsAreBlind & BabyVision & \textbf{Avg.} \\
\midrule
\multicolumn{14}{l}{\textit{Equal budget (8 rollouts)}} \\
\rowcolor{ourscolor}4:4 & 67.7 & 78.0 & 44.6 & 69.3 & 58.0 & 63.5 & 82.9 & 75.7 & 84.0 & 23.6 & 66.3 & 15.4 & 58.0 \\
2:6 & 67.3 & 78.0 & 45.0 & 69.4 & 58.3 & 63.6 & 82.7 & 74.3 & 82.7 & 23.6 & 64.9 & 15.5 & 57.3 \\
6:2 & 66.7 & 77.9 & 43.5 & 69.1 & 57.4 & 62.9 & 84.5 & 74.7 & 83.6 & 22.9 & 65.9 & 16.1 & 58.0 \\
\midrule
\multicolumn{14}{l}{\textit{Additional budget (12 rollouts)}} \\
8:4 & 67.7 & 77.9 & 45.2 & 69.3 & 58.3 & 63.7 & 86.4 & 75.4 & 84.7 & 25.2 & 66.8 & 16.2 & 59.1 \\
4:8 & 68.2 & 78.1 & 46.1 & 69.5 & 57.9 & 64.0 & 84.0 & 74.9 & 82.3 & 24.3 & 66.2 & 15.9 & 57.9 \\
\bottomrule
\end{tabular}}
\end{table}

We observe the following: 1) Under the equal budget, \proposed{} performs stably across allocations: the overall average accuracy over the 11 reasoning and perception benchmarks ranges from 60.2 to 60.5, staying within 0.4 points of the 4:4 allocation and above AXPO (59.0) in every allocation. The balanced allocation (4:4) achieves the best overall performance. 2) Under both the equal and additional budgets, allocating more rollouts to the tool-on arm favors perception, while allocating more rollouts to the tool-off arm favors reasoning. This is likely because the arm with more rollouts provides more learning signal for its own mode. Considering 1) and 2), \proposed{} is not sensitive to the number of rollouts in each arm.

\subsection{Stability of the Necessity Estimate}
\label{sec:app_necessity_stability}
We measure how consistently the necessity decision ($\bar r_T>\bar r_R$) is estimated as the number of tool-on rollouts $N_T$ varies, using the agreement rate and Cohen's $\kappa$~\citep{Cohen1960}. For each $N_T$, we compare the decision estimated with $N_T$ tool-on rollouts with a reference decision estimated from 32 independently sampled tool-on rollouts (Table~\ref{tab:app_necessity_kappa}).

\begin{table}[H]
\centering
\caption{\small Agreement (\%) and Cohen's $\kappa$ between the necessity decision estimated with $N_T$ tool-on rollouts and a reference decision estimated from 32 independently sampled tool-on rollouts.}
\label{tab:app_necessity_kappa}
\small
\setlength{\tabcolsep}{6pt}
\renewcommand{\arraystretch}{0.9}
\begin{tabular}{l|cccccc}
\toprule
$N_T$ & 2 & 4 & 6 & 8 & 16 & 32 \\ \midrule
Agreement & 69.6 & 73.7 & 75.3 & 77.6 & 83.1 & 88.1 \\
Cohen's $\kappa$ & 0.42 & 0.56 & 0.61 & 0.65 & 0.72 & 0.76 \\
\bottomrule
\end{tabular}
\end{table}

The agreement increases with more tool-on rollouts but remains close between four and eight rollouts ($\kappa$ = 0.56--0.65). Even two independent estimates with 32 rollouts, eight times our budget, agree only at $\kappa$ = 0.76, so some randomness from rollout sampling inevitably remains. Compared with this, four rollouts already reach moderate agreement ($\kappa$ = 0.56) under the standard interpretation~\citep{LandisKoch1977}. Together with the stable performance across rollout allocations (Appendix~\ref{sec:app_rollout_alloc}) and training seeds (Appendix~\ref{sec:app_seeds}), this suggests that the remaining randomness in the necessity estimate does not substantially affect training.

In addition, we check the number of tool-using trajectories among the four tool-on rollouts on the perception questions of the training data. The fraction of questions with no tool call decreases from 19.5\% to 17.1\% and 9.6\% over training, and the fraction with at most one tool call decreases from 34.3\% to 28.4\% and 23.0\%. Thus, more than half of the questions, rising to 77.0\% by the end of training, consistently have at least two tool-using trajectories for $\bar r_T$.

\subsection{Qualitative Examples}
\label{sec:app_failures}
We show qualitative examples of GRPO, AXPO, and \proposed{} on the reasoning and perception benchmarks.

\begin{figure}[H]
\centering
\colorlet{anpoframe}{anpocolor}\colorlet{anpofill}{anpocolor!14}
\setlength{\fboxsep}{4pt}\setlength{\fboxrule}{0.6pt}
\fcolorbox{black!30}{gray!6}{\parbox{\dimexpr\linewidth-2\fboxsep-2\fboxrule}{%
  \begin{minipage}[c]{0.26\linewidth}\centering\includegraphics[width=\linewidth,height=3.2cm,keepaspectratio]{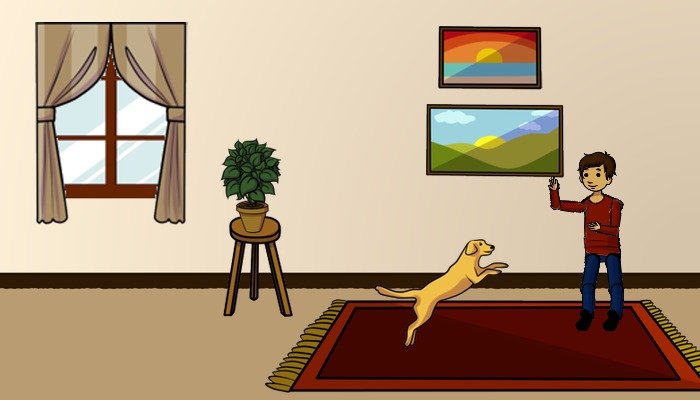}\end{minipage}\hfill
  \begin{minipage}[c]{0.71\linewidth}\small\setlength{\parindent}{0pt}
    \textbf{Benchmark} MathVista. \textbf{Ground truth} \texttt{No}.\par\smallskip
    \textbf{Prompt} ``Is the smaller picture below the larger picture? (A) Yes (B) No''
  \end{minipage}}}\\[5pt]
\begin{minipage}[t]{0.32\linewidth}
  \fcolorbox{black!40}{gray!8}{\parbox[t]{\dimexpr\linewidth-2\fboxsep-2\fboxrule}{\footnotesize\setlength{\parindent}{0pt}\raggedright
    \textbf{GRPO}\hfill\textcolor{black!40}{\(\checkmark\)}\par\smallskip
    \textbf{Think.} \emph{``\dots So the smaller picture is NOT below the larger picture. Therefore, the correct answer is No.''}\par
    \textbf{No tool call.}\par
    \textbf{Answer.} \texttt{B} \textcolor{black!40}{\(\checkmark\)}}}
\end{minipage}
\hfill
\begin{minipage}[t]{0.32\linewidth}
  \fcolorbox{red!55!black}{red!6}{\parbox[t]{\dimexpr\linewidth-2\fboxsep-2\fboxrule}{\footnotesize\setlength{\parindent}{0pt}\raggedright
    \textbf{AXPO}\hfill\textcolor{red!55!black}{\(\times\)}\par\smallskip
    \textbf{Think.} \emph{``\dots I need to determine if the smaller picture is located below the larger picture. I will zoom in on the wall area to clearly see the two pictures and their relative positions.''}\par
    \textbf{Tool call.} \texttt{image\_zoom\_in(bbox=[469,\allowbreak 85,\allowbreak 816,\allowbreak 513])}\par
    \textbf{Observation.} Zoomed region [330,32,574,196] of the 704x384 image -\textgreater{} (488, 328) (attached). (If this is \dots \par
    \textbf{Answer.} \texttt{A} \textcolor{red!55!black}{\(\times\)}}}
\end{minipage}
\hfill
\begin{minipage}[t]{0.32\linewidth}
  \fcolorbox{anpoframe}{anpofill}{\parbox[t]{\dimexpr\linewidth-2\fboxsep-2\fboxrule}{\footnotesize\setlength{\parindent}{0pt}\raggedright
    \textbf{ANPO (Ours)}\hfill\textcolor{anpoframe}{\(\checkmark\)}\par\smallskip
    \textbf{Think.} \emph{``\dots So the smaller picture is positioned above the larger picture, not below it. Therefore, the statement "the smaller picture is below the larger picture" is false.''}\par
    \textbf{No tool call.}\par
    \textbf{Answer.} \texttt{B} \textcolor{anpoframe}{\(\checkmark\)}}}
\end{minipage}
\caption{\small Qualitative example of the 2B models on MathVista.}
\label{fig:qual_mathvista__mathvista_911__s1}
\end{figure}

\begin{figure}[H]
\centering
\colorlet{anpoframe}{anpocolor}\colorlet{anpofill}{anpocolor!14}
\setlength{\fboxsep}{4pt}\setlength{\fboxrule}{0.6pt}
\fcolorbox{black!30}{gray!6}{\parbox{\dimexpr\linewidth-2\fboxsep-2\fboxrule}{%
  \begin{minipage}[c]{0.26\linewidth}\centering\includegraphics[width=\linewidth,height=3.2cm,keepaspectratio]{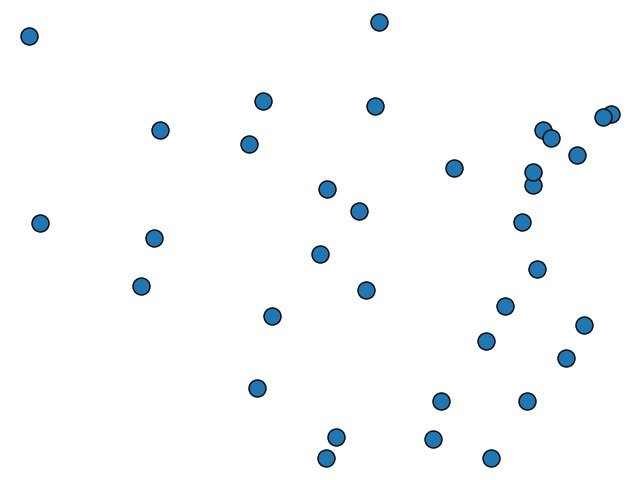}\end{minipage}\hfill
  \begin{minipage}[c]{0.71\linewidth}\small\setlength{\parindent}{0pt}
    \textbf{Benchmark} DynaMath. \textbf{Ground truth} \texttt{35}.\par\smallskip
    \textbf{Prompt} ``How many nodes are in this empty graph?''
  \end{minipage}}}\\[5pt]
\begin{minipage}[t]{0.32\linewidth}
  \fcolorbox{black!40}{gray!8}{\parbox[t]{\dimexpr\linewidth-2\fboxsep-2\fboxrule}{\footnotesize\setlength{\parindent}{0pt}\raggedright
    \textbf{GRPO}\hfill\textcolor{black!40}{\(\times\)}\par\smallskip
    \textbf{Think.} \emph{``\dots I think 29 or 30. I'll choose 30.''}\par
    \textbf{No tool call.}\par
    \textbf{Answer.} \texttt{30} \textcolor{black!40}{\(\times\)}}}
\end{minipage}
\hfill
\begin{minipage}[t]{0.32\linewidth}
  \fcolorbox{red!55!black}{red!6}{\parbox[t]{\dimexpr\linewidth-2\fboxsep-2\fboxrule}{\footnotesize\setlength{\parindent}{0pt}\raggedright
    \textbf{AXPO}\hfill\textcolor{red!55!black}{\(\times\)}\par\smallskip
    \textbf{Think.} \emph{``\dots ensure I can clearly distinguish each node and avoid missing any or merging nearby ones.''}\par
    \textbf{Tool call.} \texttt{image\_zoom\_in(bbox=[0,\allowbreak 0,\allowbreak 1000,\allowbreak 1000])}\par
    \textbf{Observation.} Zoomed region [0,0,640,480] of the 640x480 image -\textgreater{} (1280, 9\dots \par
    \textbf{+2 more calls.}\par
    \textbf{Answer.} \texttt{32} \textcolor{red!55!black}{\(\times\)}}}
\end{minipage}
\hfill
\begin{minipage}[t]{0.32\linewidth}
  \fcolorbox{anpoframe}{anpofill}{\parbox[t]{\dimexpr\linewidth-2\fboxsep-2\fboxrule}{\footnotesize\setlength{\parindent}{0pt}\raggedright
    \textbf{ANPO (Ours)}\hfill\textcolor{anpoframe}{\(\checkmark\)}\par\smallskip
    \textbf{Think.} \emph{``\dots Let's call the segmenter with the concept "blue circle" to get a count of each node.''}\par
    \textbf{Tool call.} \texttt{segment(concept=blue circle)}\par
    \textbf{Observation.} Found 35 'blue circle': \#1 box[206, 579, 236, 617] score 0.93, \#2 box[388, 790, 417, 829] \dots \par
    \textbf{Answer.} \texttt{35} \textcolor{anpoframe}{\(\checkmark\)}}}
\end{minipage}
\caption{\small Qualitative example of the 2B models on DynaMath.}
\label{fig:qual_dynamath__dynamath_s1_247__s1}
\end{figure}

\begin{figure}[H]
\centering
\colorlet{anpoframe}{anpocolor}\colorlet{anpofill}{anpocolor!14}
\setlength{\fboxsep}{4pt}\setlength{\fboxrule}{0.6pt}
\fcolorbox{black!30}{gray!6}{\parbox{\dimexpr\linewidth-2\fboxsep-2\fboxrule}{%
  \begin{minipage}[c]{0.26\linewidth}\centering\includegraphics[width=\linewidth,height=3.2cm,keepaspectratio]{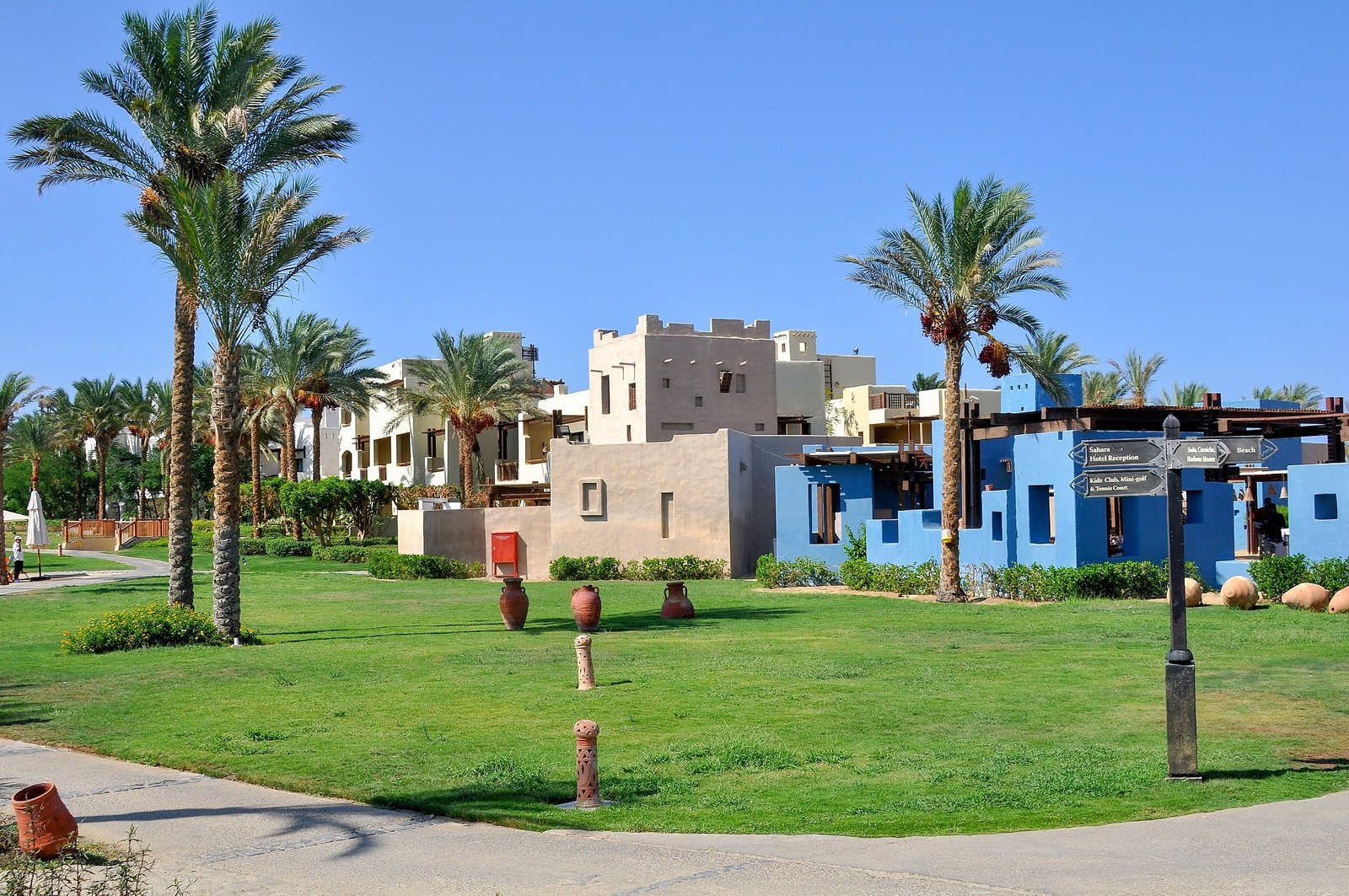}\end{minipage}\hfill
  \begin{minipage}[c]{0.71\linewidth}\small\setlength{\parindent}{0pt}
    \textbf{Benchmark} V*. \textbf{Ground truth} \texttt{A}.\par\smallskip
    \textbf{Prompt} ``What is the color of the man's cap? (A) white (B) blue (C) red (D) black''
  \end{minipage}}}\\[5pt]
\begin{minipage}[t]{0.32\linewidth}
  \fcolorbox{black!40}{gray!8}{\parbox[t]{\dimexpr\linewidth-2\fboxsep-2\fboxrule}{\footnotesize\setlength{\parindent}{0pt}\raggedright
    \textbf{GRPO}\hfill\textcolor{black!40}{\(\times\)}\par\smallskip
    \textbf{Think.} \emph{``I need to find a man in the image and determine the color of his cap. I will zoom in on the right side of the image where a man appears to be standing near the blue building.''}\par
    \textbf{Tool call.} \texttt{image\_zoom\_in(bbox=[925,\allowbreak 546,\allowbreak 956,\allowbreak 617])}\par
    \textbf{Observation.} Zoomed region [1628,628,1682,710] of the 1760x1152 image -\textgreater{} (108, 164) (attached). (If thi\dots \par
    \textbf{Answer.} \texttt{D} \textcolor{black!40}{\(\times\)}}}
\end{minipage}
\hfill
\begin{minipage}[t]{0.32\linewidth}
  \fcolorbox{red!55!black}{red!6}{\parbox[t]{\dimexpr\linewidth-2\fboxsep-2\fboxrule}{\footnotesize\setlength{\parindent}{0pt}\raggedright
    \textbf{AXPO}\hfill\textcolor{red!55!black}{\(\times\)}\par\smallskip
    \textbf{Think.} \emph{``\dots I will zoom in on the area where people are visible to get a clearer view.''}\par
    \textbf{Tool call.} \texttt{image\_zoom\_in(bbox=[929,\allowbreak 550,\allowbreak 956,\allowbreak 618])}\par
    \textbf{Observation.} Zoomed region [1635,633,1682,711] of the 1760x1152 image -\textgreater{} \dots \par
    \textbf{+4 more calls.}\par
    \textbf{Answer.} \texttt{(no answer)} \textcolor{red!55!black}{\(\times\)}}}
\end{minipage}
\hfill
\begin{minipage}[t]{0.32\linewidth}
  \fcolorbox{anpoframe}{anpofill}{\parbox[t]{\dimexpr\linewidth-2\fboxsep-2\fboxrule}{\footnotesize\setlength{\parindent}{0pt}\raggedright
    \textbf{ANPO (Ours)}\hfill\textcolor{anpoframe}{\(\checkmark\)}\par\smallskip
    \textbf{Think.} \emph{``\dots in the scene, as they are located in the background on the left side of the image.''}\par
    \textbf{Tool call.} \texttt{image\_zoom\_in(bbox=[0,\allowbreak 550,\allowbreak 150,\allowbreak 660])}\par
    \textbf{Observation.} Zoomed region [0,633,264,760] of the 1760x1152 image -\textgreater{} (528\dots \par
    \textbf{+1 more call.}\par
    \textbf{Answer.} \texttt{A} \textcolor{anpoframe}{\(\checkmark\)}}}
\end{minipage}
\caption{\small Qualitative example of the 2B models on V$^{\star}$.}
\label{fig:qual_vstar__vstar_46__s3}
\end{figure}

\begin{figure}[H]
\centering
\colorlet{anpoframe}{anpocolor}\colorlet{anpofill}{anpocolor!14}
\setlength{\fboxsep}{4pt}\setlength{\fboxrule}{0.6pt}
\fcolorbox{black!30}{gray!6}{\parbox{\dimexpr\linewidth-2\fboxsep-2\fboxrule}{%
  \begin{minipage}[c]{0.26\linewidth}\centering\includegraphics[width=\linewidth,height=3.2cm,keepaspectratio]{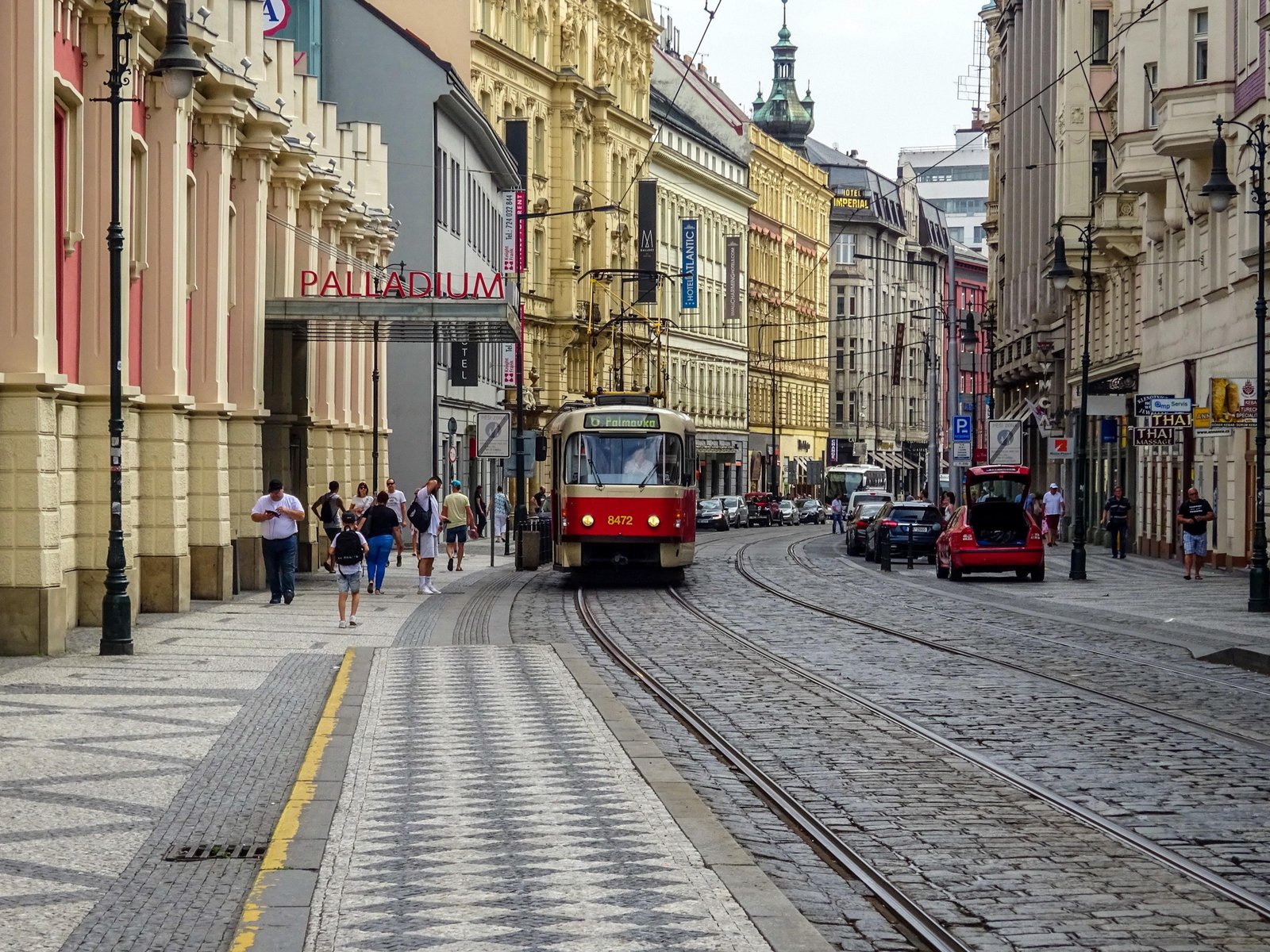}\end{minipage}\hfill
  \begin{minipage}[c]{0.71\linewidth}\small\setlength{\parindent}{0pt}
    \textbf{Benchmark} VisualProbe$_{\text{H}}$. \textbf{Ground truth} \texttt{KEBA}.\par\smallskip
    \textbf{Prompt} ``What is the word above "TURECH"''
  \end{minipage}}}\\[5pt]
\begin{minipage}[t]{0.32\linewidth}
  \fcolorbox{black!40}{gray!8}{\parbox[t]{\dimexpr\linewidth-2\fboxsep-2\fboxrule}{\footnotesize\setlength{\parindent}{0pt}\raggedright
    \textbf{GRPO}\hfill\textcolor{black!40}{\(\times\)}\par\smallskip
    \textbf{No tool call.}\par
    \textbf{Answer.} \texttt{THAI} \textcolor{black!40}{\(\times\)}}}
\end{minipage}
\hfill
\begin{minipage}[t]{0.32\linewidth}
  \fcolorbox{red!55!black}{red!6}{\parbox[t]{\dimexpr\linewidth-2\fboxsep-2\fboxrule}{\footnotesize\setlength{\parindent}{0pt}\raggedright
    \textbf{AXPO}\hfill\textcolor{red!55!black}{\(\times\)}\par\smallskip
    \textbf{Think.} \emph{``\dots I can see some signs on the buildings, but I need to zoom in to find the specific text.''}\par
    \textbf{Tool call.} \texttt{image\_zoom\_in(bbox=[880,\allowbreak 400,\allowbreak 1000,\allowbreak 480])}\par
    \textbf{Observation.} Zoomed region [1464,499,1664,599] of the 1664x1248 image -\textgreater{} \dots \par
    \textbf{+1 more call.}\par
    \textbf{Answer.} \texttt{SPECIALITY} \textcolor{red!55!black}{\(\times\)}}}
\end{minipage}
\hfill
\begin{minipage}[t]{0.32\linewidth}
  \fcolorbox{anpoframe}{anpofill}{\parbox[t]{\dimexpr\linewidth-2\fboxsep-2\fboxrule}{\footnotesize\setlength{\parindent}{0pt}\raggedright
    \textbf{ANPO (Ours)}\hfill\textcolor{anpoframe}{\(\checkmark\)}\par\smallskip
    \textbf{Think.} \emph{``\dots Let me zoom in on that area to get a clearer view.''}\par
    \textbf{Tool call.} \texttt{image\_zoom\_in(bbox=[880,\allowbreak 400,\allowbreak 990,\allowbreak 470])}\par
    \textbf{Observation.} Zoomed region [1464,499,1647,586] of the 1664x1248 image -\textgreater{} \dots \par
    \textbf{+1 more call.}\par
    \textbf{Answer.} \texttt{KEBA} \textcolor{anpoframe}{\(\checkmark\)}}}
\end{minipage}
\caption{\small Qualitative example of the 2B models on VisualProbe$_{\text{H}}$.}
\label{fig:qual_visualprobe_hard__visual_probe_hard_94__s0}
\end{figure}

\begin{figure}[H]
\centering
\colorlet{anpoframe}{anpocolor}\colorlet{anpofill}{anpocolor!14}
\setlength{\fboxsep}{4pt}\setlength{\fboxrule}{0.6pt}
\fcolorbox{black!30}{gray!6}{\parbox{\dimexpr\linewidth-2\fboxsep-2\fboxrule}{%
  \begin{minipage}[c]{0.26\linewidth}\centering\includegraphics[width=\linewidth,height=3.2cm,keepaspectratio]{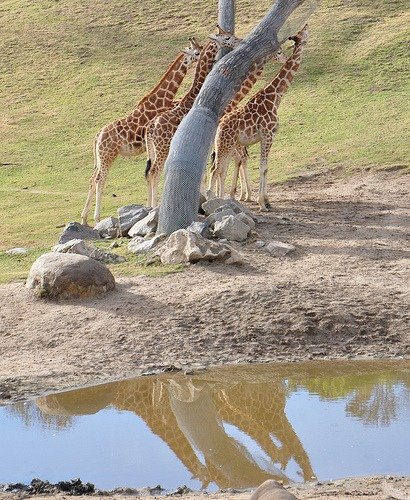}\end{minipage}\hfill
  \begin{minipage}[c]{0.71\linewidth}\small\setlength{\parindent}{0pt}
    \textbf{Benchmark} TallyQA. \textbf{Ground truth} \texttt{4}.\par\smallskip
    \textbf{Prompt} ``How many giraffes are in the photo?''
  \end{minipage}}}\\[5pt]
\begin{minipage}[t]{0.32\linewidth}
  \fcolorbox{black!40}{gray!8}{\parbox[t]{\dimexpr\linewidth-2\fboxsep-2\fboxrule}{\footnotesize\setlength{\parindent}{0pt}\raggedright
    \textbf{GRPO}\hfill\textcolor{black!40}{\(\times\)}\par\smallskip
    \textbf{Think.} \emph{``\dots The reflection in the water shows the same three shapes -- which confirms our count. Therefore, the answer is:''}\par
    \textbf{No tool call.}\par
    \textbf{Answer.} \texttt{3} \textcolor{black!40}{\(\times\)}}}
\end{minipage}
\hfill
\begin{minipage}[t]{0.32\linewidth}
  \fcolorbox{red!55!black}{red!6}{\parbox[t]{\dimexpr\linewidth-2\fboxsep-2\fboxrule}{\footnotesize\setlength{\parindent}{0pt}\raggedright
    \textbf{AXPO}\hfill\textcolor{red!55!black}{\(\times\)}\par\smallskip
    \textbf{Think.} \emph{``\dots I will zoom in on the group to get a clearer view and count each one distinctly.''}\par
    \textbf{Tool call.} \texttt{segment(concept=giraffes)}\par
    \textbf{Observation.} Found 4 'giraffes': \#1 box[508, 49, 754, 422] score 0.92, \#2\dots \par
    \textbf{Think.} \emph{``\dots I will proceed with the count of three clearly visible giraffes.''}\par
    \textbf{Tool call.} \texttt{python(code=\# Count the number of giraffes detected giraffes\_count = 4 p\dots )}\par
    \textbf{Observation.} Number of giraffes detected: 4\par
    \textbf{Answer.} \texttt{3} \textcolor{red!55!black}{\(\times\)}}}
\end{minipage}
\hfill
\begin{minipage}[t]{0.32\linewidth}
  \fcolorbox{anpoframe}{anpofill}{\parbox[t]{\dimexpr\linewidth-2\fboxsep-2\fboxrule}{\footnotesize\setlength{\parindent}{0pt}\raggedright
    \textbf{ANPO (Ours)}\hfill\textcolor{anpoframe}{\(\checkmark\)}\par\smallskip
    \textbf{Think.} \emph{``\dots I can see what appears to be a group of giraffes standing near a tree and rocks. Let me use the segmenter to get an accurate count of the giraffes.''}\par
    \textbf{Tool call.} \texttt{segment(concept=giraffe)}\par
    \textbf{Observation.} Found 4 'giraffe': \#1 box[508, 47, 754, 422] score 0.96, \#2 box[196, 76, 492, 451] score 0\dots \par
    \textbf{Answer.} \texttt{4} \textcolor{anpoframe}{\(\checkmark\)}}}
\end{minipage}
\caption{\small Qualitative example of the 2B models on TallyQA.}
\label{fig:qual_tallyqa__tallyqa_test-00001-of-00019-parquet_619_0__s3}
\end{figure}

\begin{figure}[H]
\centering
\colorlet{anpoframe}{anpocolor}\colorlet{anpofill}{anpocolor!14}
\setlength{\fboxsep}{4pt}\setlength{\fboxrule}{0.6pt}
\fcolorbox{black!30}{gray!6}{\parbox{\dimexpr\linewidth-2\fboxsep-2\fboxrule}{%
  \begin{minipage}[c]{0.26\linewidth}\centering\includegraphics[width=\linewidth,height=3.2cm,keepaspectratio]{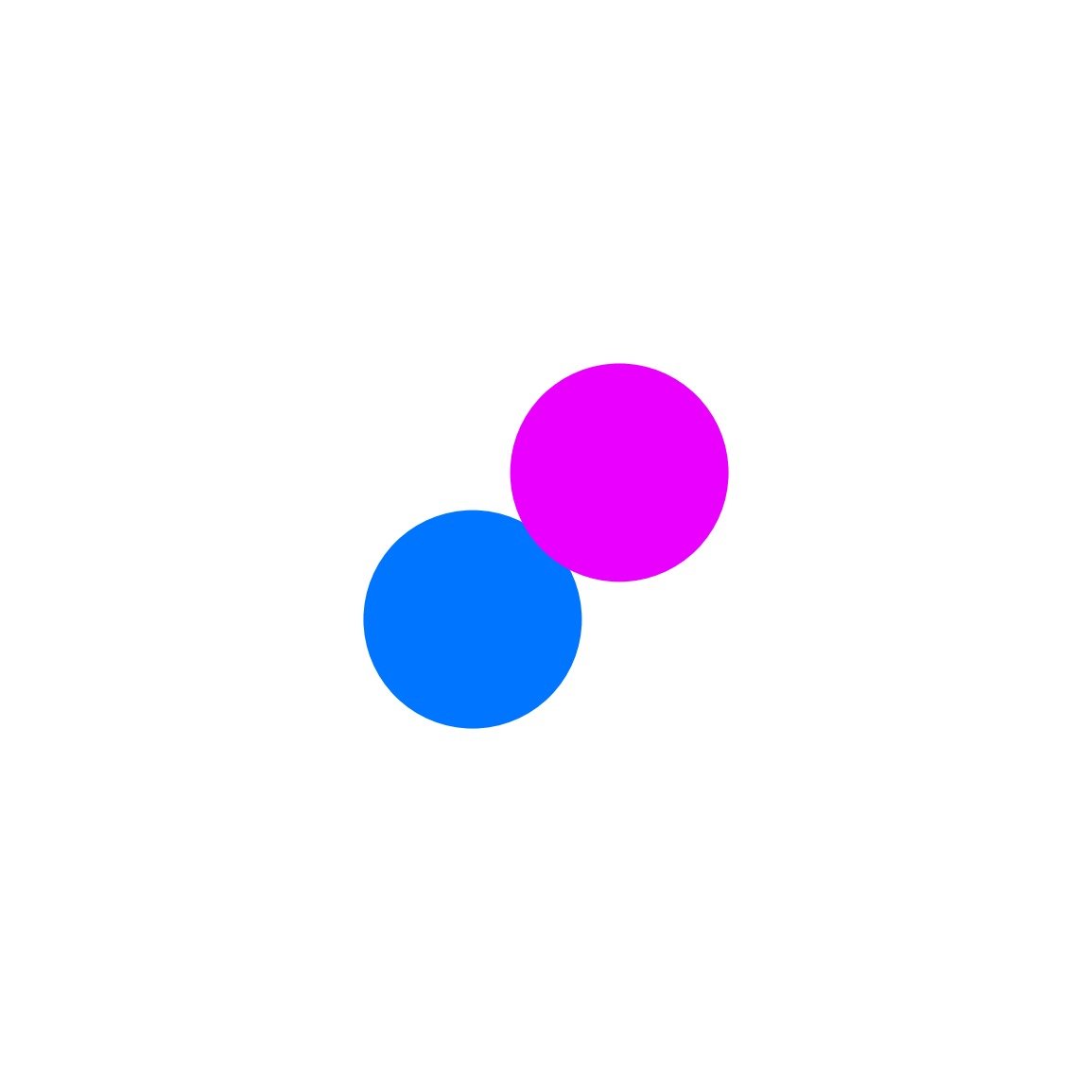}\end{minipage}\hfill
  \begin{minipage}[c]{0.71\linewidth}\small\setlength{\parindent}{0pt}
    \textbf{Benchmark} VLMsAreBlind. \textbf{Ground truth} \texttt{Yes}.\par\smallskip
    \textbf{Prompt} ``Are the two circles overlapping?''
  \end{minipage}}}\\[5pt]
\begin{minipage}[t]{0.32\linewidth}
  \fcolorbox{black!40}{gray!8}{\parbox[t]{\dimexpr\linewidth-2\fboxsep-2\fboxrule}{\footnotesize\setlength{\parindent}{0pt}\raggedright
    \textbf{GRPO}\hfill\textcolor{black!40}{\(\times\)}\par\smallskip
    \textbf{Think.} \emph{``\dots Therefore, based on visual inspection, the two circles are not overlapping.''}\par
    \textbf{No tool call.}\par
    \textbf{Answer.} \texttt{No} \textcolor{black!40}{\(\times\)}}}
\end{minipage}
\hfill
\begin{minipage}[t]{0.32\linewidth}
  \fcolorbox{red!55!black}{red!6}{\parbox[t]{\dimexpr\linewidth-2\fboxsep-2\fboxrule}{\footnotesize\setlength{\parindent}{0pt}\raggedright
    \textbf{AXPO}\hfill\textcolor{red!55!black}{\(\times\)}\par\smallskip
    \textbf{Think.} \emph{``\dots I need to determine if they are overlapping. Let me zoom in to get a clearer view of their relationship.''}\par
    \textbf{Tool call.} \texttt{image\_zoom\_in(bbox=[350,\allowbreak 350,\allowbreak 750,\allowbreak 750])}\par
    \textbf{Observation.} Zoomed region [403,403,864,864] of the 1152x1152 image -\textgreater{} (922, 922) (attached). (If this \dots \par
    \textbf{Answer.} \texttt{No} \textcolor{red!55!black}{\(\times\)}}}
\end{minipage}
\hfill
\begin{minipage}[t]{0.32\linewidth}
  \fcolorbox{anpoframe}{anpofill}{\parbox[t]{\dimexpr\linewidth-2\fboxsep-2\fboxrule}{\footnotesize\setlength{\parindent}{0pt}\raggedright
    \textbf{ANPO (Ours)}\hfill\textcolor{anpoframe}{\(\checkmark\)}\par\smallskip
    \textbf{Think.} \emph{``\dots - This means the two circles are intersecting; that is, they are overlapping. Therefore, the answer to whether the two circles are overlapping is yes.''}\par
    \textbf{No tool call.}\par
    \textbf{Answer.} \texttt{Yes} \textcolor{anpoframe}{\(\checkmark\)}}}
\end{minipage}
\caption{\small Qualitative example of the 2B models on VLMsAreBlind.}
\label{fig:qual_vlmsareblind__vlmsb_5601__s0}
\end{figure}

\section{Detailed Related Works}
\label{sec:app_related}

\subsection{Multimodal Large Language Models}
Multimodal large language models connect a vision encoder to a language model through visual instruction tuning~\citep{LLaVA, LLaVA1_5, QwenVL, InternVL3_5, Qwen3_VL}, and recent models such as Qwen3.5~\citep{Qwen3_5}, Kimi~\citep{Kimi_K3} and GLM-5~\citep{GLM5} are trained to act as native multimodal agents. In agentic systems built on these models, the model emits a call, receives an external output, and conditions the remaining reasoning on it~\citep{ReAct}. For a visual agent, the call acts on the image itself, by cropping a region, running a program over it, or invoking a perception model such as SAM3~\citep{SAM3} or Depth Anything 3~\citep{DA3}, and the returned view enters the context as new evidence~\citep{LATTE, ThinkingWithImages}, and whether tool use improves accuracy has been studied systematically~\citep{DoMLLMBenefitTool}.

\subsection{Efficient Multimodal Large Language Models}
Large MLLMs impose substantial computational and memory demands, which makes them hard to deploy on resource-constrained devices such as robots and personal assistants. This has driven active research on small yet capable MLLMs, which can be broadly divided into two categories.
\textbf{1) Changing MLLM Internals:} These methods modify the architecture or the parameters of the model.
\textbf{Quantization}~\citep{GPTQ, SmoothQuant, AWQ, ParoQuant} reduces the numerical precision of the weights, for example from 16-bit to 8-bit or 4-bit, while keeping the accuracy close to that of the full-precision model.
\textbf{Distillation} transfers the abilities of a large teacher to a small student. Early work distills the final outputs of the teacher~\citep{LLaVA_KD, LLaVA_MoD}, and later work transfers intermediate signals such as layer-wise responses~\citep{VLsl}, attention over visual tokens~\citep{TRAG, CompoDistill}, and features across heterogeneous teachers and students~\citep{GenRecal}. Recent work further combines distillation with reinforcement learning~\citep{MASTERS, RIL, VGS, ZPPO}, and the same idea has been extended to vision-language-action models~\citep{ShallowPi}.
\textbf{Small MLLM Architecture} designs small models that keep the abilities of larger ones, by integrating the outputs of external computer vision models~\citep{MoAI, Collavo}, embedding rationales with a Mamba module~\citep{Meteor}, or enlarging the latent dimension without increasing the model size~\citep{Phantom}.
\textbf{2) Optimizing the Inference Stage:} These methods reduce the cost of using a model without changing its weights, such as \textbf{Token Pruning}~\citep{FastV, VisionZip, STOP, WhyVTPFails}, which removes visual tokens that contribute little to the answer.
For MLLM agents, the cost also depends on how often the agent calls tools, and methods that reduce the number of tool calls are discussed in Section~\ref{sec:app_toolrlvr}.

\subsection{Tool-RLVR for MLLMs}
\label{sec:app_toolrlvr}
\textbf{Tool-RLVR Methods.} Building on RLVR~\citep{DeepSeek_R1}, Tool-RLVR was first developed for search and computation in text~\citep{SearchR1, ToRL, ReTool, ToolRL} and then extended to visual tools~\citep{DeepEyes, PixelReasoner, Minio3, Thyme, PyVisionRL}. Several methods improve how rollouts are sampled around tool calls. ARPO~\citep{ARPO} branches additional rollouts right after a tool result when the token entropy rises, and AEPO~\citep{AEPO} balances the sampling budget between global and branch rollouts and rescales the gradients of high-entropy tokens. AXPO~\citep{AXPO} targets tool-using groups in which every rollout fails, resamples continuations from the tool call, and credits the prefix by whether any continuation succeeds. AKBE~\citep{AKBE} runs tool-free rollouts alongside the tool rollouts and imitates a selected correct trajectory with a cross-entropy term, a tool-free one when any tool-free rollout succeeds and the tool-using one with the fewest calls otherwise. Concurrent with our work, TAPO~\citep{TAPO} shows that assigning the trajectory-level advantage to every token penalizes useful tool calls in failed trajectories of search agents, and compensates this negative credit by comparing calls with similar parameters within the batch. IAPO~\citep{IAPO} improves tool use in small multimodal agents by aligning their attribution over the input with that of a stronger teacher. Unlike these methods, which adjust the credit of each trajectory or call with a criterion fixed in advance, such as parameter similarity or a teacher, \proposed{} corrects the decision per question by sharing one decision reward among its tool-using trajectories, and judges necessity from the rollouts of the model being trained, a design grounded in the analysis of Section~\ref{sec:analysis_overview}. These methods credit the decision to call with the outcome of each trajectory or reduce the tool-free comparison to a binary choice, and AKBE and AXPO require additional rollouts.

\textbf{Tool-Efficiency Methods.} Another line aims to reduce tool calls regardless of the question. OTC-PO~\citep{OTC-PO} multiplies a tool reward that favors fewer calls by the correctness reward, and Metis~\citep{Metis}, trained with HDPO, adds an efficiency channel computed only among correct trajectories. Both lower the call rate on average but give no signal to call more on a question where calling is right. A method that lowers the call rate everywhere and one that lowers it only where the tool is unnecessary are indistinguishable in an average over benchmarks, which is why we report the call rate by benchmark group.

\textbf{Tool-Necessity Methods.} A third line aims to call the tool only where it is necessary. AutoTool~\citep{AutoTool} routes each query with a mode token, \texttt{<tool\_on>} or \texttt{<tool\_off>}, which requires the model to learn new tokens. AdaTooler-V~\citep{AdaTooler-V} scales the tool reward by a benefit score computed once with a larger model before training, which does not follow the model as it changes during training. Concurrent with our work, TACO~\citep{TACO} probes the answer before and after a tool call within a single trajectory and uses the difference as the value of the call, so the value still rests on that one trajectory. SAAS~\citep{SAAS} contrasts search-enabled and search-disabled rollouts to find the knowledge boundary of a text search agent under the current policy, and turns it into a trajectory-level penalty on unnecessary searches, which suppresses calls but does not strengthen them where the tool is needed. Look-Less~\citep{LookLess} compares forced-tool and tool-free rollouts of each question and thresholds their accuracies into a binary necessity label, which is then used as an alignment reward on the remaining rollouts. In contrast, \proposed{} shares one decision reward among the tool-using trajectories of a question, separating the decision from the correctness of each trajectory, and uses the difference between the two arms directly as the decision advantage, without additional rollouts, a mode token, or a fixed label, following the analysis of Section~\ref{sec:analysis_overview}.

\section{Limitations and Future Work}
\label{sec:app_limitations}
The design of our work rests on the controlled analyses of Section~\ref{sec:analysis_overview}, which isolate how each stage and the necessity of the tool shape the learning signal of the tool-call decision, but it is not supported by a theoretical analysis. Nonetheless, the ablations in Section~\ref{sec:exp_ablation} suggest that each component changes the tool-call rate and accuracy in the direction these analyses predict. We expect that a theoretical account of how the stage-wise signal shapes the tool-call decision, and in particular the probability of the special tool-call token \textit{\textless tool\_call\textgreater}, would further clarify when our work helps, and leave it to future work.

Our work also divides a trajectory into stages at each \textit{\textless tool\_call\textgreater} tag. Between two tool calls, the tokens that read the earlier tool result are counted as the decision of the next call, although they may also do what the answer stage does. We expect that a finer division of the tokens between tool calls would further separate the two signals, and leave it to future work.

SRA also reduces, rather than eliminates, the effect of later failures on the tool-call decision. Since the decision reward $\bar r_T$ is computed from the final-answer correctness of the tool-using trajectories, a proper decision can still receive a negative advantage on a question where the model fails to interpret the tool result or to produce the correct answer from it. Although this fraction decreases as training proceeds (Appendix~\ref{sec:app_unpenalized_training}), separating the decision fully from the later stages would require judging each decision directly, which we leave to future work.

We also use four visual tools of different kinds, namely Python, Zoom-In, object segmentation, and depth estimation, but a much larger and more diverse set of tools is not examined. In addition, the segmentation and depth tools run on locally served SAM3 and DA3 models, and the cost of serving them is not included in our efficiency analysis. Consequently, the efficiency comparison reflects the cost of training the policy rather than the full cost of running the tools.

Regarding the scope of this paper, we train models of up to 4B parameters from one model family, and whether our work applies at larger scales is left open. Extending our work to other model families~\citep{InternVL3_5, LLaVA_OneVision_1_5} and to richer tool environments, where agents call external tools such as search engines~\citep{SearchR1} and act over longer horizons with many turns~\citep{GiGPO, Ragen_2}, is a natural next step. Such environments also require the agent to learn which tool to call and to judge the necessity of each call.

\end{document}